\documentclass[10pt,twocolumn,letterpaper]{article}

\usepackage[pagenumbers]{cvpr} 

\usepackage{url}
\usepackage{xcolor}         

\usepackage[dvipsnames,svgnames,x11names]{xcolor}
\usepackage{tikz}
\usetikzlibrary{arrows.meta,shapes,calc,matrix,fit,positioning,backgrounds,decorations.markings}
\usepackage{pgfplots}
\usepackage{pgfplotstable}
\pgfplotsset{compat=1.9}
\usepackage{xstring}

\usepgfplotslibrary{external}

\IfBeginWith*{\jobname}{fig/extern/}{\finalcopy}{}

\tikzstyle{every picture}+=[
	remember picture,
	every text node part/.style={align=center},
	every matrix/.append style={ampersand replacement=\&},
]
\tikzstyle{tight} = [inner sep=0pt,outer sep=0pt]
\tikzstyle{node}  = [draw,circle,tight,minimum size=12pt,anchor=center]
\tikzstyle{op}    = [draw,circle,tight]
\tikzstyle{dot}   = [fill,draw,circle,inner sep=1pt,outer sep=0]
\tikzstyle{pt}    = [fill,draw,circle,inner sep=1.5pt,outer sep=.2pt]
\tikzstyle{box}   = [draw,rectangle,inner sep=3pt]
\tikzstyle{high}  = [black!60]
\tikzstyle{group} = [high,box,opacity=.5]
\tikzstyle{dim1}  = [fill opacity=.3,text opacity=1]
\tikzstyle{dim2}  = [fill opacity=.5,text opacity=1]
\tikzstyle{dim3}  = [fill opacity=.7,text opacity=1]
\tikzstyle{rectc} = [tight,transform shape]
\tikzstyle{rect}  = [rectc,anchor=south west]

\tikzset{every mark/.append style={solid}}
\pgfplotsset{
	grid=both, width=\columnwidth, try min ticks=5,
	every axis/.append style={font=\small},
	every axis plot/.append style={thick,mark=none,mark size=1.8,tension=0.18},
	legend cell align=left, legend style={fill opacity=0.8},
	xticklabel={\pgfmathprintnumber[assume math mode=true]{\tick}},
	yticklabel={\pgfmathprintnumber[assume math mode=true]{\tick}},
	nodes near coords math/.style={
		nodes near coords={\pgfmathprintnumber[assume math mode=true]{\pgfplotspointmeta}},
	},
}

\pgfplotsset{
	dash/.style={mark=o,dashed,opacity=0.6},
	dott/.style={mark=o,dotted,opacity=0.6},
	nolim/.style={enlargelimits=false},
	plain/.style={every axis plot/.append style={},nolim,grid=none},
}

\pgfdeclarelayer{bg4}
\pgfdeclarelayer{bg3}
\pgfdeclarelayer{bg2}
\pgfdeclarelayer{bg1}
\pgfdeclarelayer{fg1}
\pgfdeclarelayer{fg2}
\pgfdeclarelayer{fg3}
\pgfdeclarelayer{fg4}
\pgfsetlayers{bg4,bg3,bg2,bg1,main,fg1,fg2,fg3,fg4}

\pgfkeys{/tikz/.cd, aspect/.store in=\aspect, aspect=1}
\pgfkeys{/tikz/.cd, depth/.store in=\depth, depth=.5}
\pgfkeys{/tikz/.cd, stepx/.store in=\step, stepx=1}

\tikzstyle{geom} = [line join=bevel,aspect=1,depth=.5,z={(\depth*\aspect,\depth)}]
\tikzstyle{wire} = [geom,draw,thick]

\def\cx[#1,#2,#3]{#1}
\def\cy[#1,#2,#3]{#2}
\def\cz[#1,#2,#3]{#3}
\def\ex[#1,#2,#3]{#1,0,0}
\def\ey[#1,#2,#3]{0,#2,0}
\def\ez[#1,#2,#3]{0,0,#3}

\usepackage[export]{adjustbox}

\newcommand{\Th}[1]{\textsc{#1}}

\newcommand{\red}[1]{{\textcolor{red}{#1}}}

\newcommand{\citeme}[1]{\red{[XX]}}
\newcommand{\refme}[1]{\red{(XX)}}

\newcommand{\decoder}{\Th{Decoder}\xspace}
\newcommand{\encoder}{\Th{Slot Attention}\xspace}

\makeatletter
\newcommand*\bdot{\mathpalette\bdot@{.7}}
\newcommand*\bdot@[2]{\mathbin{\vcenter{\hbox{\scalebox{#2}{$\m@th#1\bullet$}}}}}
\makeatother

\makeatletter
\DeclareRobustCommand\onedot{\futurelet\@let@token\@onedot}
\def\@onedot{\ifx\@let@token.\else.\null\fi\xspace}

\def\eg{\emph{e.g}\onedot} 
\def\ie{\emph{i.e}\onedot} 
 
 \def\vs{\emph{vs}\onedot}

\makeatother
\newcommand{\Col}[2]{{#2}}

\newcommand{\spyros}[1]{\Col{olive}{#1}}

\newcommand{\ours}{\texttt{LaDrive}\xspace}
\newcommand{\oursplus}{\texttt{LaDrive$^+$}\xspace}

\newcommand{\parag}[1]{\par\noindent\textbf{#1}\hspace{0.5em}}

\definecolor{ForestGreen}{RGB}{34,139,34}
\definecolor{Orange}{RGB}{1.0, 0.55, 0.0}
\definecolor{Purple}{RGB}{0.58, 0.44, 0.86}
\definecolor{VibrantMagenta}{RGB}{255,0,197}
\definecolor{DarkenedMagenta}{RGB}{225,0,167}

\definecolor{TableColor}{rgb}{0.882, 0.945, 0.882}

\newcolumntype{C}[1]{>{\centering\arraybackslash}p{#1}}

\def\addlegendimage{\csname pgfplots@addlegendimage\endcsname}

\newcommand{\supplautoref}[1]{\hyperref[#1]{Suppl.~\autoref{#1}}}

\newlength{\lfblockw}
\newlength{\lfgtw}
\newlength{\lfmw}

\usepackage{multirow}
\usepackage{enumitem}
\usepackage[normalem]{ulem}
\usepackage{xspace}
\usepackage{amsmath}

\usepackage{stfloats} 
\usepackage{tikz}
\usepackage{pgfplots}
\usepackage{xspace}
\usepackage{amsmath}
\usepackage{colortbl}
\usepackage{enumitem}
\usepackage[normalem]{ulem}
\usepackage{wrapfig}
\usepackage{caption} 
\usepackage{graphicx}
\usepackage{multirow}
\usepackage{etoc}
\usepackage{booktabs}

\usepackage{array}     
\usepackage{tabularx}  

\usepackage{makecell}
\usepackage{pifont}%
\usepackage{fontawesome5}%
\newcommand{\cmark}{\ding{51}}%

\definecolor{ourscolor}{HTML}{EB6834} 
\colorlet{baselinecolor}{ourscolor!15!white} 
\definecolor{othercolor}{gray}{0.94} 

\definecolor{cvprblue}{rgb}{0.21,0.49,0.74}
\usepackage[pagebackref,breaklinks,colorlinks,allcolors=cvprblue]{hyperref}
\AtBeginDocument{%
}

\def\confName{CVPR}
\def\confYear{2027}

\title{\ours: End-to-End Driving Can Be Simpler Than You Think\\ with World-Action Models}

\author{Efstathios Karypidis$^{1,2,3}$\thanks{Work was done during an internship at valeo.ai. Corresponding author: e.karypidis@athenarc.gr.} \hspace{0.5em}
Éloi~Zablocki$^{2}$ \hspace{0.5em} Alexandre~Boulch$^{2}$ \hspace{0.5em} Andrei~Bursuc$^{2}$ \\[3pt]
Nikos~Komodakis$^{1,4,5}$ \hspace{0.5em} Matthieu~Cord$^{2,6}$ \hspace{0.5em} Spyros~Gidaris$^{2}$ \vspace{0.5em}
\\
$^1$Archimedes, Athena Research Center, Greece \hspace{1.0em} $^2$valeo.ai \hspace{1.0em} $^3$National Technical University of Athens \\
$^4$University of Crete \hspace{1.0em} $^5$IACM-Forth \hspace{1.0em} $^6$Sorbonne Université, CNRS, ISIR, Paris, France
}

\usepackage{etoolbox}
\usetikzlibrary{calc}

\makeatletter
\apptocmd{\@maketitle}{%
  \par\vspace{-18pt}
  \begin{center}
    \begin{minipage}{\textwidth}
      \centering
\begingroup
\providecommand{\ours}{LaDrive}
\definecolor{ladOrange}{HTML}{E0712F}
\definecolor{ladLightOrange}{HTML}{F3B9A1}
\definecolor{ladHug}{HTML}{A23B72}
\colorlet{ladHugLight}{ladHug!40!white}
\definecolor{ladScoreBlue}{HTML}{2A78D6}
\definecolor{ladLightBlue}{HTML}{A8CAF2}
\definecolor{ladPrior}{HTML}{B7C0C7}
\definecolor{ladInk}{HTML}{2A3038}
\definecolor{ladGrid}{HTML}{E7EAED}
\definecolor{ladBlue}{HTML}{2A78D6}
\definecolor{ladBluePale}{HTML}{E6EFFB}
\definecolor{ladFrozen}{HTML}{7D8FA6}
\definecolor{ladFrozenPale}{HTML}{EEF2F7}
\definecolor{ladLoss}{HTML}{4A9D63}
\definecolor{ladPredFill}{HTML}{F2F1EC}
\definecolor{ladSnow}{HTML}{3B82F6}
\definecolor{ladSnowTint}{HTML}{DBEAFE}
\definecolor{ladFire}{HTML}{F97316}
\definecolor{ladFireTint}{HTML}{FFEDD5}
\begin{tikzpicture}[x=1pt,y=1pt,
  every node/.style={font=\sffamily\scriptsize,text=ladInk},
  conceptbox/.style={rounded corners=2pt,align=center,inner xsep=2pt,
    inner ysep=2pt,minimum width=68pt,minimum height=20pt,line width=.6pt},
  convfm/.style={conceptbox,draw=ladBlue,fill=ladBluePale},
  confrozen/.style={conceptbox,draw=ladFrozen,fill=ladFrozenPale},
  contok/.style={conceptbox,draw=ladBlue,fill=ladBluePale},
  conspace/.style={conceptbox,draw=ladBlue,densely dashed,fill=white},
  conpred/.style={conceptbox,draw=ladInk!55,fill=ladPredFill},
  conout/.style={conceptbox,draw=ladInk!35,fill=white},
  connect/.style={-{Stealth[length=3pt]},draw=ladInk!48,line width=.65pt},
  training/.style={-{Stealth[length=3.5pt]},draw=ladLoss,densely dashed,line width=.85pt},
  badge/.style={circle,draw=white,line width=.7pt,inner sep=0pt,minimum size=9pt,font=\tiny}
]
\def\Cleft{37}
\def\Cright{119}
\fill[ladOrange!7,rounded corners=4pt] (79,18) rectangle (158,177);
\node[anchor=center,font=\sffamily\scriptsize\bfseries] at (\Cleft,170) {Adapted VFM};
\node[anchor=center,font=\sffamily\tiny,text=black!55] at (\Cleft,161) {(e.g., WA-JEPA, Drive-JEPA)};
\node[anchor=center,font=\sffamily\normalsize\bfseries,text=ladOrange] at (\Cright,169.5) {\ours};

\node[convfm] (cvfmL) at (\Cleft,142) {VFM\\[-2pt]{\tiny fine-tuned}};
\node[confrozen] (cvfmR) at (\Cright,142) {VFM\\[-2pt]{\tiny frozen}};
\node[contok,minimum height=16pt] (ctokR) at (\Cright,117) {Joint tokenizer};
\node[conspace] (cspaceL) at (\Cleft,94) {VFM feature\\space};
\node[conspace,draw=ladBlue,line width=.8pt] (cspaceR) at (\Cright,94) {Jointly-learned\\latent space};
\node[conpred] (cpredL) at (\Cleft,65) {World-action\\predictor};
\node[conpred] (cpredR) at (\Cright,65) {World-action\\predictor};
\node[conout] (coutL) at (\Cleft,35) {Future scene\\+ actions};
\node[conout] (coutR) at (\Cright,35) {Future scene\\+ actions};
\draw[connect] (cvfmL.south) -- (cspaceL.north);
\draw[connect] (cvfmR.south) -- (ctokR.north);
\draw[connect] (ctokR.south) -- (cspaceR.north);
\draw[connect] (cspaceL.south) -- (cpredL.north);
\draw[connect] (cspaceR.south) -- (cpredR.north);
\draw[connect] (cpredL.south) -- (coutL.north);
\draw[connect] (cpredR.south) -- (coutR.north);
\node[badge,fill=ladFireTint,text=ladFire] at (cvfmL.north east) {\faFire};
\node[badge,fill=ladSnowTint,text=ladSnow] at (cvfmR.north east) {\faSnowflake};
\node[badge,fill=ladFireTint,text=ladFire] at (ctokR.north east) {\faFire};
\node[badge,fill=ladFireTint,text=ladFire] at (cpredL.north east) {\faFire};
\node[badge,fill=ladFireTint,text=ladFire] at (cpredR.north east) {\faFire};
\draw[training] (coutR.east) .. controls (163,35) and (163,114) .. (ctokR.east);
\node[anchor=center,font=\sffamily\scriptsize,text=ladLoss] at (119,11) {scene + action losses};
\node[anchor=west,font=\sffamily\bfseries\scriptsize] at (0,-4)
  {(a) Learn the prediction space};

\def\Bx{172}
\def\Bw{145}
\def\Amin{85}
\def\Amax{96}
\node[anchor=west,font=\sffamily\scriptsize\bfseries,text=ladScoreBlue]
  at (169,175) {AlpaSim (nuPlan) scene score $\uparrow$};
\draw[ladScoreBlue!70,line width=.45pt] (\Bx,159)--({\Bx+\Bw},159);
\foreach \v in {85,88,90,92,94,96}{
  \pgfmathsetmacro{\xx}{\Bx+\Bw*(\v-\Amin)/(\Amax-\Amin)}
  \draw[ladScoreBlue!70,line width=.4pt] (\xx,159)--(\xx,161.5);
  \node[anchor=south,font=\sffamily\scriptsize,text=ladScoreBlue] at (\xx,162) {\v};
}
\draw[ladScoreBlue,line width=.6pt]
  ({\Bx-2.5},156)--({\Bx+1.0},162)
  ({\Bx+1},156)--({\Bx+4.5},162);
\foreach \v in {25,30,35,40,45,50}{
  \pgfmathsetmacro{\xx}{\Bx+\Bw*(\v-25)/25}
  \draw[ladGrid,line width=.4pt] (\xx,25)--(\xx,154);
  \node[anchor=north,font=\sffamily\scriptsize,text=ladHug,inner sep=1pt] at (\xx,22) {\v};
}
\draw[ladHug!75,line width=.45pt] (\Bx,25)--({\Bx+\Bw},25);
\draw[ladHug,line width=.6pt]
  ({\Bx-2.5},22)--({\Bx+1.0},28)
  ({\Bx+1},22)--({\Bx+4.5},28);
\node[anchor=west,font=\sffamily\scriptsize\bfseries,text=ladHug] at (\Bx,6.5) {HUGSIM HD-Score $\uparrow$};
\def\LaAb#1#2#3#4#5{%
  \ifnum#5=1
    \def\hcol{ladHug}\def\acol{ladScoreBlue}%
    \node[anchor=west,font=\sffamily\scriptsize\bfseries]
      at (169,{#4+10}) {#1};%
  \else
    \def\hcol{ladHugLight}\def\acol{ladLightBlue}%
    \node[anchor=west,font=\sffamily\scriptsize]
      at (169,{#4+10}) {#1};%
  \fi
  \pgfmathsetmacro{\hw}{\Bw*(#2-25)/25}%
  \pgfmathsetmacro{\aw}{\Bw*(#3-\Amin)/(\Amax-\Amin)}%
  \fill[\acol,rounded corners=.5pt] (\Bx,{#4-1}) rectangle ++(\aw,6.1);%
  \fill[\hcol,rounded corners=.5pt] (\Bx,{#4-10}) rectangle ++(\hw,6.1);%
  \ifnum#5=1
    \node[anchor=west,font=\sffamily\tiny\bfseries,text=ladScoreBlue]
      at ({\Bx+\aw+3},{#4+2.2}) {#3};%
    \node[anchor=west,font=\sffamily\tiny\bfseries,text=ladHug]
      at ({\Bx+\hw+3},{#4-6.8}) {#2};%
  \else
    \node[anchor=west,font=\sffamily\tiny,text=ladScoreBlue!80!black]
      at ({\Bx+\aw+3},{#4+2.2}) {#3};%
    \node[anchor=west,font=\sffamily\tiny,text=ladHug!80!black]
      at ({\Bx+\hw+3},{#4-6.8}) {#2};%
  \fi
}
\LaAb{Raw features}{41.6}{92.1}{132}{0}
\LaAb{Reconstruction-only tokenizer}{40.1}{92.9}{103}{0}
\LaAb{Scene-only tokenizer}{36.6}{92.1}{74}{0}
\LaAb{Joint scene + action (ours)}{45.7}{93.4}{45}{1}
\node[anchor=west,font=\sffamily\bfseries\scriptsize] at (169,-4)
  {(b) Latent-space ablations};

\def\Rx{347}
\def\Rw{126}
\fill[ladPrior] (348,174.5) rectangle ++(8,4.5);
\node[anchor=west,font=\sffamily\scriptsize,text=black!55] at (358,176.8) {Prior};
\fill[ladLightOrange] (383,174.5) rectangle ++(8,4.5);
\node[anchor=west,font=\sffamily\scriptsize,text=ladInk] at (393,176.8) {\ours};
\fill[ladOrange] (431,174.5) rectangle ++(8,4.5);
\node[anchor=west,font=\sffamily\scriptsize,text=ladInk] at (441,176.8) {\oursplus};
\foreach \v in {0,25,50,75,100}{
  \pgfmathsetmacro{\xx}{\Rx+\Rw*\v/100}
  \draw[ladGrid,line width=.4pt] (\xx,25)--(\xx,170);
  \node[anchor=north,font=\sffamily\scriptsize,text=black!55,inner sep=1pt]
    at (\xx,22) {\v};
}
\def\BarH{4.4}
\def\LaBar#1#2#3#4#5{%
  \pgfmathsetmacro{\bw}{\Rw*(#2)/100}%
  \fill[#3,rounded corners=.5pt] (\Rx,{#1-\BarH/2}) rectangle ++(\bw,\BarH);%
}
\def\LaRow#1#2#3#4#5#6#7#8#9{%
  \node[anchor=west,font=\sffamily\scriptsize\bfseries,inner sep=0pt] at (348,#7) {#1};%
  \pgfmathsetmacro{\ya}{#7-7.4}\pgfmathsetmacro{\yb}{#7-12.8}\pgfmathsetmacro{\yc}{#7-18.2}%
  \LaBar{\ya}{#3}{ladPrior}{}{}%
  \pgfmathsetmacro{\pw}{\Rw*(#3)/100}%
  \node[anchor=east,font=\fontsize{4.4}{4.4}\sffamily\selectfont,text=ladInk,inner sep=0pt] at ({\Rx+\pw-1.5},\ya) {#3};%
  \node[anchor=west,font=\fontsize{4.8}{4.8}\sffamily\selectfont,text=black!55,inner sep=0pt] at ({\Rx+\pw+1.5},\ya) {#2};%
  \ifdim #4pt>0pt
    \LaBar{\yb}{#4}{ladLightOrange}{}{}%
    \pgfmathsetmacro{\mw}{\Rw*(#4)/100}\pgfmathsetmacro{\sw}{\Rw*(#5)/100}%
    \draw[line width=.35pt,ladInk] ({\Rx+\mw-\sw},\yb)--({\Rx+\mw+\sw},\yb);%
    \draw[line width=.35pt,ladInk] ({\Rx+\mw-\sw},{\yb-1.1})--({\Rx+\mw-\sw},{\yb+1.1});%
    \draw[line width=.35pt,ladInk] ({\Rx+\mw+\sw},{\yb-1.1})--({\Rx+\mw+\sw},{\yb+1.1});%
    \node[anchor=east,font=\fontsize{4.4}{4.4}\sffamily\selectfont,text=ladInk,inner sep=0pt] at ({\Rx+\mw-\sw-1.5},\yb) {#4};%
    \node[anchor=west,font=\fontsize{4.8}{4.8}\sffamily\selectfont,text=black!55,inner sep=0pt] at ({\Rx+\mw+\sw+1.5},\yb) {#8};%
    \pgfmathsetmacro{\yp}{\yc}%
  \else
    \pgfmathsetmacro{\yp}{\yb}%
  \fi
  \LaBar{\yp}{#6}{ladOrange}{}{}%
  \pgfmathsetmacro{\ow}{\Rw*(#6)/100}%
  \node[anchor=east,font=\fontsize{4.4}{4.4}\bfseries\sffamily\selectfont,text=white,inner sep=0pt] at ({\Rx+\ow-1.5},\yp) {#6};%
  \node[anchor=west,font=\fontsize{4.8}{4.8}\sffamily\selectfont,text=black!55,inner sep=0pt] at ({\Rx+\ow+1.5},\yp) {#9};%
}
\def\LaMetric#1{\ {\mdseries\color{black!60}#1}}
\LaRow{NAVSIM v1\LaMetric{PDMS}}{RAP$^\ast$}{93.8}{91.1}{0.1}{91.3}{168.5}{}{}
\LaRow{HUGSIM\LaMetric{HD-Score}}{WA-JEPA}{44.7}{48.6}{1.2}{54.3}{143.3}{}{}
\LaRow{Odyssey (reactive), command only\LaMetric{RouteDS}}{WA-JEPA}{35.6}{40.7}{2.8}{42.1}{118.1}{}{}
\LaRow{Odyssey (reactive), SD route\LaMetric{RouteDS}}{SafeDrive$^\ast$}{48.9}{0}{0}{50.1}{92.9}{}{(preliminary)}
\LaRow{AlpaSim (nuPlan)\LaMetric{scene score}}{DrivoR$^\ast$}{91.0}{94.4}{0.2}{94.5}{73.1}{}{}
\LaRow{AlpaSim (Physical AI)\LaMetric{scene score}}{Alpamayo 1$^\ast$}{56.0}{52.4}{1.0}{61.8}{47.9}{(zero-shot)}{}
\node[anchor=west,font=\sffamily\bfseries\scriptsize] at (348,-4)
  {(c) Driving benchmarks};
\end{tikzpicture}
\endgroup

      \vspace{-20pt}     
\captionof{figure}{
\textbf{Learning the prediction space enables strong driving.}
\textbf{(a)} Rather than adapting the visual backbone to driving,
\ours\ keeps it frozen and jointly learns a compact latent
prediction space shaped by scene forecasting and action supervision.
\textbf{(b)} Joint scene-action training improves planning over
alternative representation-learning strategies (DINOv2-B).
\textbf{(c)} Learning from driving demonstrations alone, without perception or planning-score supervision, \ours\ achieves
competitive results on NAVSIM and strong closed-loop performance
across HUGSIM, Odyssey, and AlpaSim, compared with prior methods
that mostly rely on such supervision ($^\ast$).
\ours\ and \oursplus\ use V-JEPA 2.1-L, trained on
navtrain only (mean over three seeds; thin bars: std)
and with PhysicalAI-AV, respectively.
}
      \label{fig:teaser}
    \end{minipage}
  \end{center}
  \vspace{-3pt}
}{}{}
\makeatother

\begin{document}
\maketitle
\etocdepthtag.toc{mtmain} 
\begin{abstract}
Planning a safe trajectory requires anticipating how the driving scene will evolve. World-action models (WAMs) predict the future scene together with the ego actions, so that the future itself supervises planning. A central choice is the space in which the future is predicted, since it determines what the model learns to anticipate and, in turn, what the plan can rely on. Many recent WAMs predict in the latent space of a video generator, learned to reconstruct pixels. Vision Foundation Model (VFM) features provide a more semantic representation, but are likewise learned without planning in mind.
We therefore propose \ours, which learns a compact prediction space on top of frozen, general-purpose VFM features, shaped jointly by forecasting and planning.
A tokenizer and a single transformer are trained end-to-end to predict future scene latents and ego actions, while a reconstruction loss preserves information from the VFM features. \ours\ learns from driving demonstrations alone, using a single front camera.
Experiments show that the learned latent space is key to strong planning, outperforming raw VFM features and representations learned for reconstruction or forecasting alone.
Despite its simplicity, \ours\ achieves strong performance on NAVSIM, generalizes zero-shot to HUGSIM, and drives well in closed loop on Odyssey and AlpaSim, often outperforming substantially more complex models. We provide the implementation code and model weights at \href{https://github.com/Sta8is/LaDrive}{https://github.com/Sta8is/LaDrive}.

\end{abstract}

\section{Introduction}
\label{sec:intro}

Planning a safe trajectory requires anticipating how the driving scene will evolve.
End-to-end driving models learn to plan directly from sensor observations~\citep{Chitta_2023, Liao_2025, feng2026rap}, and many of the strongest ones rely on privileged supervision, either scene annotations or trajectory scores computed by a simulator~\citep{Hu_2023, Jiang_2023, Sun_2025, kirby2026driving}.
World-action models (WAMs)~\citep{bartoccioni2025vavim,Zhang_2025, li2026drivevla, xia2026drivelaw,shi2026drivewam, liu2026universe, xia2026reworld, yuan2026suv} offer an alternative: they predict the future scene together with ego actions, so the future itself provides dense supervision, and they can learn from driving demonstrations alone.
A central design choice in such models is the space in which the future is predicted (the \emph{prediction space}).
It determines what the model learns to anticipate and how useful this is for planning.

Most WAMs predict the future in the latent space of a large pretrained video generator~\citep{xia2026drivelaw, shi2026drivewam, liu2026universe, xia2026reworld, yuan2026suv, zhao2026simwam}.
This space is learned to reconstruct pixels, so much of its capacity goes to appearance details, such as textures and lighting, that matter little for driving.
An alternative is to predict the features of a Vision Foundation Model (VFM), such as DINO~\citep{oquab2024dinov, simeoni2025dinov3} and V-JEPA~\citep{bardes2024revisiting,assran2025v,murlabadia2026vjepa21}, whose feature spaces already encode the objects and layout of the scene.

Concurrent work WA-JEPA~\citep{wang2026wa} demonstrates the promise of this direction, but relies on fine-tuning the V-JEPA visual backbone on driving data and reports substantially weaker planning performance with frozen, general-purpose image VFMs.
This raises a broader question: \emph{How can we turn frozen, general-purpose visual features into a space suited to world-action prediction?}

We propose a simple answer: keep the visual backbone frozen, and learn the prediction space instead (\autoref{fig:teaser}a).
This prediction space is a new, compact latent space on top of the VFM features.
A VFM feature space is general, but it is not shaped for forecasting the scene or, more importantly, for planning.
We therefore learn this latent space jointly with the world-action predictor: the forecasting and planning objectives shape it, while a reconstruction loss preserves the information of the VFM.
Keeping the VFM frozen also preserves the generality of its features, which likely matters when driving in environments unlike those seen in training.

Based on this idea, we introduce \ours (Latent world-action Driving), 
a simple WAM built on top of frozen image or video VFMs, such as DINOv2~\citep{oquab2024dinov} and V-JEPA~2.1~\citep{murlabadia2026vjepa21}.
Inspired by Latent-Foresight~\citep{karypidis2026latent}, a latent world model for scene forecasting, \ours\ compresses the VFM features into a compact latent representation with a tokenizer trained jointly with a world-action predictor, so that the ego actions also shape this representation.
The predictor, a single spatiotemporal transformer, generates future scene latents and ego actions together through flow matching.
The entire planning horizon is generated in a single forward pass, without autoregressive rollout or iterative denoising.
\ours\ learns from driving demonstrations without requiring perception annotations or privileged planning-score supervision.

Our experiments support the importance of learning the prediction space jointly with the world-action model (\autoref{fig:teaser}b).
Directly predicting raw VFM features, or using a tokenizer trained separately for reconstruction or solely through scene forecasting, leads to worse planning performance.
In particular, a tokenizer jointly trained with scene and action prediction outperforms one learned solely through scene forecasting by 8--9 HUGSIM HD-Score points.
Our experiments with image and video VFMs show that jointly learned tokenization improves planning, while driving-specific backbone adaptation offers no consistent advantage.
Interestingly, such adaptation reduces performance on HUGSIM, suggesting a possible trade-off with generalization to unseen driving environments.
Together, these findings suggest that learning the prediction space can be more effective than specializing the visual backbone.

Despite its simplicity, \ours\ achieves strong planning performance on NAVSIM and, more importantly, across several closed-loop driving benchmarks, which better capture the sequential nature of real-world driving (\autoref{fig:teaser}c).
On NAVSIM, it achieves the best navtest results among annotation-free single-camera methods and is on par with them on navhard, and it is competitive with annotation-free multi-camera methods; the remaining gap is to approaches that use annotations or planning-score supervision.
On HUGSIM, which includes driving environments unseen during training, \ours\ demonstrates strong zero-shot generalization: it reaches a 48.5\% (DINOv2-B) and 48.6\% (V-JEPA 2.1-L) HD-Score, averaged over three training seeds, compared with 44.7\% for our reproduced WA-JEPA baseline, which uses four cameras instead of one.
\ours\ also achieves state-of-the-art results among the compared
methods on Odyssey (with and without route input) and on the
nuPlan track of AlpaSim, and is competitive on its
Physical AI track, without closed-loop fine-tuning or privileged
teacher supervision~\citep{da2026opted,he2026drivezero}.

Our contributions are as follows:
\textbf{(1)} We show that frozen, general-purpose VFMs can support strong world-action modeling when the latent prediction space is learned jointly with the predictor, without requiring driving-specific backbone adaptation.
\textbf{(2)} We introduce \ours, a simple, annotation-free WAM that jointly generates future scene latents and ego actions with a single transformer and plans in a single forward pass, using about 0.4B trainable parameters.
\textbf{(3)} Through controlled ablations, we demonstrate the importance of jointly shaping the latent space with scene forecasting and action supervision, and of allowing actions to attend to the predicted future scene.
Even compressing four layers of V-JEPA~2.1-L features from 4096 to 256 dimensions (16$\times$) remains effective.
\textbf{(4)} \ours\ achieves competitive results on NAVSIM, state-of-the-art closed-loop results among the compared methods on HUGSIM, Odyssey, and the nuPlan track of AlpaSim, and competitive results on the AlpaSim Physical AI track, often outperforming more complex models.
\section{Related Work}
\label{sec:related}

\begin{figure*}[t]
\centering
\definecolor{ladInk}{HTML}{2A3038}
\definecolor{ladMuted}{HTML}{6B7280}
\definecolor{ladBlue}{HTML}{2A78D6}
\definecolor{ladBluePale}{HTML}{E6EFFB}
\definecolor{ladLightBlue}{HTML}{A8CAF2}
\definecolor{ladOrange}{HTML}{E0712F}
\definecolor{ladLightOrange}{HTML}{F3B9A1}
\definecolor{ladFrozen}{HTML}{7D8FA6}
\definecolor{ladFrozenPale}{HTML}{EEF2F7}
\definecolor{ladLoss}{HTML}{4A9D63}
\definecolor{ladLossPale}{HTML}{EEF6F0}
\definecolor{ladPredFill}{HTML}{F2F1EC}
\definecolor{ladGrid}{HTML}{E7EAED}
\definecolor{ladPrior}{HTML}{B7C0C7}
\newcommand{\ladGridTok}[3]{%
  \foreach \ladi in {0,1,2}{\foreach \ladj in {0,1,2}{%
    \ifnum#3=1 \pgfmathtruncatemacro{\ladR}{12+55*rnd}\colorlet{ladCell}{ladFrozen!\ladR!white}\else\colorlet{ladCell}{ladLightBlue}\fi
    \fill[ladCell, rounded corners=1pt] ({#1+\ladi*0.2},{#2+\ladj*0.2}) rectangle ++(0.18,0.18);}}}
\newcommand{\ladActTok}[3]{%
  \ifnum#3=1
    \begin{scope}
      \clip[rounded corners=1.6pt] ({#1},{#2}) rectangle ++(0.26,0.26);
      \foreach \ladi in {0,1,2}{\foreach \ladj in {0,1,2}{%
        \pgfmathtruncatemacro{\ladR}{12+55*rnd}%
        \fill[ladFrozen!\ladR!white] ({#1+\ladi*0.0867},{#2+\ladj*0.0867}) rectangle ++(0.0867,0.0867);}}
    \end{scope}
  \else
    \fill[ladLightOrange, rounded corners=1.6pt] ({#1},{#2}) rectangle ++(0.26,0.26);
  \fi}
\newcommand{\ladFrame}[4]{%
  \begin{scope}
    \clip[rounded corners=2pt] ({#1},{#2}) rectangle ++(1.3,0.731);
    \node[inner sep=0pt, anchor=south west] at ({#1},{#2}) {\includegraphics[width=1.3cm]{figs/overview_assets/#3.jpg}};
    \ifnum#4=1 \fill[white, opacity=0.5] ({#1},{#2}) rectangle ++(1.3,0.731);\fi
  \end{scope}
  \ifnum#4=1
    \draw[ladBlue, train, line width=0.6pt, rounded corners=2pt] ({#1},{#2}) rectangle ++(1.3,0.731);
  \else
    \draw[white, line width=0.8pt, rounded corners=2pt] ({#1},{#2}) rectangle ++(1.3,0.731);
  \fi}
\newcommand{\ladBEV}[3]{%
  \begin{scope}[shift={({#1},{#2})}]
    \begin{scope}
      \clip[rounded corners=3pt] (-0.7,-0.7) rectangle (0.7,0.7);
      \fill[ladGrid] (-0.7,-0.7) rectangle (0.7,0.7);
      \fill[white] (-0.15,-0.7) rectangle (0.15,0.5) (-0.7,0.2) rectangle (0.7,0.5);
      \draw[ladPrior, line width=0.4pt, dash pattern=on 1.5pt off 1.2pt]
        (0,-0.7) -- (0,0.2) (-0.7,0.35) -- (-0.15,0.35) (0.15,0.35) -- (0.7,0.35);
      \fill[ladPrior, rounded corners=0.5pt] (0.3,0.23) rectangle ++(0.17,0.09) (-0.12,-0.62) rectangle ++(0.09,0.17);
    \end{scope}
    \ifnum#3=0
      \draw[ladOrange, line width=0.7pt, line cap=round] (0.075,-0.62) -- (0.075,-0.385);
      \foreach \ladp in {-0.62,-0.5}{\fill[ladOrange] (0.075,\ladp) circle (0.032);}
      \draw[ladOrange, line width=0.7pt, dash pattern=on 1.5pt off 1pt]
        (0.075,-0.215) -- (0.075,0.1) arc[start angle=0, end angle=90, radius=0.325] -- (-0.6,0.425);
      \foreach \ladp in {(0.075,-0.068),(0.075,0.079),(0.051,0.223),(-0.033,0.342),(-0.161,0.412),(-0.307,0.425),(-0.454,0.425),(-0.6,0.425)}
        {\draw[ladOrange, fill=white, line width=0.45pt] \ladp circle (0.032);}
    \else
      \draw[ladOrange, line width=0.7pt, line cap=round]
        (0.075,-0.215) -- (0.075,0.1) arc[start angle=0, end angle=90, radius=0.325] -- (-0.6,0.425);
      \foreach \ladp in {(0.075,-0.068),(0.075,0.079),(0.051,0.223),(-0.033,0.342),(-0.161,0.412),(-0.307,0.425),(-0.454,0.425),(-0.6,0.425)}
        {\fill[ladOrange] \ladp circle (0.032);}
    \fi
    \draw[white, fill=ladOrange, line width=0.4pt, rounded corners=0.6pt] (0.03,-0.385) rectangle (0.12,-0.215);
  \end{scope}}
\newcommand{\ladBadge}[3]{\node[circle, fill=white, draw=ladInk!22, line width=0.5pt, inner sep=0pt, minimum size=0.36cm, font=\tiny] at (#1) {\color{#2}#3};}
\def\yV{2.9}\def\yA{0.4}\def\yK{-1.05}
\begin{tikzpicture}[x=1cm, y=1cm, font=\sffamily\scriptsize, text=ladInk,
    box/.style={rounded corners=2pt, align=center, minimum height=0.72cm, inner xsep=3pt, inner ysep=2pt, line width=0.6pt},
    train/.style={dash pattern=on 2pt off 1.5pt},
    lossbox/.style={rounded corners=2pt, align=center, inner xsep=3.5pt, inner ysep=2.5pt, line width=0.6pt,
      draw=ladLoss, fill=ladLossPale, train},
    lbl/.style={font=\sffamily\scriptsize, text=ladInk, inner sep=1pt},
    mut/.style={font=\sffamily\scriptsize, text=ladMuted, inner sep=1pt, align=center},
    bar/.style={line width=1.1pt, line cap=round, draw=ladGrid!80!ladPrior},
    tip/.style={-{Stealth[length=1.9mm, width=1.7mm, round]}, line cap=round},
    varr/.style={tip, draw=ladBlue, line width=0.75pt},
    aarr/.style={tip, draw=ladOrange, line width=0.75pt},
    narr/.style={tip, draw=ladInk!48, line width=0.6pt},
    larr/.style={-{Stealth[length=1.5mm, width=1.4mm, round]}, line cap=round, line width=0.7pt},
    garr/.style={-{Stealth[length=1.6mm, width=1.5mm, round]}, rounded corners=2pt, draw=ladLoss,
      line width=0.75pt, densely dashed},
]
\pgfmathsetseed{7}
\foreach \k/\f in {0/frame1, 1/frame2}{\ladFrame{0.05+0.1*\k}{\yV-0.32-0.1*\k}{\f}{0}}
\foreach \k/\f in {0/frame3, 1/frame4}{\ladFrame{1.62+0.1*\k}{\yV-0.32-0.1*\k}{\f}{1}}
\node[mut] at (0.75,{\yV+0.56}) {context};
\node[mut] at (2.32,{\yV+0.56}) {future};
\node[box, draw=ladFrozen, fill=ladFrozenPale, minimum width=1.45cm] (vfm) at (4.1,\yV) {VFM feature\\extractor};
\node[box, draw=ladBlue, fill=ladBluePale, minimum width=1.4cm] (enc) at (5.84,\yV) {Tokenizer\\encoder {\color{ladBlue}$\mathcal{E}_\phi$}};
\draw[varr] (3.1,\yV) -- (vfm.west);
\draw[varr] (vfm.east) -- (enc.west);
\draw[varr] (enc.east) -- (6.85,\yV);
\foreach \x in {6.90,7.54}{\ladGridTok{\x}{\yV-0.29}{0}}
\foreach \x in {8.24,8.88}{\ladGridTok{\x}{\yV-0.29}{1}}
\node[mut] at (7.51,{\yV+0.63}) {context\\{\color{ladBlue}$\mathbf{z}_c$}};
\node[mut] at (8.85,{\yV+0.63}) {noised\\future {\color{ladBlue}$\mathbf{z}_f^{\,t}$}};
\draw[varr] (9.52,\yV) -- (9.8,\yV);
\ladBEV{0.75}{\yA}{0}
\node[mut] at (0.75,{\yA-0.88}) {ego trajectory};
\draw[aarr] (1.5,\yA) -- (7.14,\yA);
\node[mut, anchor=south] at (4.2,{\yA+0.05}) {per-step deltas {\color{ladOrange}$(\Delta x,\Delta y,\Delta\theta)$}};
\foreach \x in {7.20,7.56}{\ladActTok{\x}{\yA-0.13}{0}}
\foreach \x in {8.54,8.90}{\ladActTok{\x}{\yA-0.13}{1}}
\node[mut] at (7.51,{\yA-0.52}) {context\\{\color{ladOrange}$\mathbf{a}_c$}};
\node[mut] at (8.85,{\yA-0.52}) {noised\\future {\color{ladOrange}$\mathbf{a}_f^{\,t}$}};
\draw[aarr] (9.22,\yA) -- (9.8,\yA);
\node[rounded corners=4pt, draw=ladInk!55, fill=ladPredFill, line width=0.6pt, minimum width=1.8cm, minimum height=3.35cm]
    (pred) at (10.7,1.625) {};
\node[lbl, align=center] at (pred.center) {\textbf{Joint}\\\textbf{World-Action}\\\textbf{DiT}\\[3pt]{\normalsize$\mathcal{P}_\theta$}};
\node[lbl, anchor=east] (cond) at (4.3,\yK) {ego status $\mathbf{s}$, noise level $t$};
\draw[narr] (4.4,\yK) -- (10.7,\yK) -- (pred.south);
\node[mut, anchor=south] at (7.55,{\yK+0.02}) {AdaLN conditioning};
\draw[varr] (pred.east |- 0,\yV) -- (11.97,\yV);
\foreach \x in {12.02,12.66}{\ladGridTok{\x}{\yV-0.29}{0}}
\node[mut] at (12.63,{\yV+0.63}) {denoised\\future {\color{ladBlue}$\hat{\mathbf{z}}_f$}};
\draw[aarr] (pred.east |- 0,\yA) -- (12.27,\yA);
\foreach \x in {12.32,12.68}{\ladActTok{\x}{\yA-0.13}{0}}
\node[mut] at (12.63,{\yA-0.52}) {denoised\\future {\color{ladOrange}$\hat{\mathbf{a}}_f$}};
\node[lossbox, anchor=west] (lfmz) at (12.02,1.98) {Latent FM loss $\mathcal{L}_{\mathrm{fm}}^{z}$};
\node[lossbox, anchor=west] (lfma) at (12.02,1.24) {Action FM loss $\mathcal{L}_{\mathrm{fm}}^{a}$};
\draw[larr, draw=ladBlue] (12.56,{\yV-0.33}) -- (12.56,0 |- lfmz.north);
\draw[larr, draw=ladOrange] (12.56,{\yA+0.18}) -- (12.56,0 |- lfma.south);
\node[box, draw=ladBlue, fill=ladBluePale, train, minimum width=1.4cm] (dec) at (14.4,\yV) {Tokenizer\\decoder {\color{ladBlue}$\mathcal{D}_\psi$}};
\draw[varr] (13.31,\yV) -- (dec.west);
\node[lossbox, anchor=west] (lrec) at ([xshift=0.22cm]dec.east) {VFM feature\\reconstruction\\loss $\mathcal{L}_{\mathrm{rec}}$};
\draw[larr, draw=ladBlue] (dec.east) -- (lrec.west);
\draw[garr] (12.70,0 |- lfmz.north) -- (12.70,{\yV-0.33});
\draw[garr] (12.70,0 |- lfma.south) -- (12.70,{\yA+0.18});
\draw[garr] (lrec.west |- 0,{\yV-0.12}) -- (dec.east |- 0,{\yV-0.12});
\draw[garr] (dec.west |- 0,{\yV-0.12}) -- (13.28,{\yV-0.12});
\draw[garr] (11.97,{\yV-0.12}) -- (pred.east |- 0,{\yV-0.12});
\draw[garr] (12.27,{\yA+0.12}) -- (pred.east |- 0,{\yA+0.12});
\draw[garr] (pred.west |- 0,{\yV-0.4}) -- (enc.east |- 0,{\yV-0.4});
\node[mut, text=ladLoss!85!black, anchor=north] at (8.0,{\yV-0.52}) {gradients of the latent FM,\\action FM and reconstruction\\losses shape the latent space};
\draw[aarr] (13.01,\yA) -- (15.58,\yA);
\node[mut, anchor=south] at (14.3,{\yA+0.05}) {accumulate deltas};
\ladBEV{16.33}{\yA}{1}
\node[mut] at (16.33,{\yA-0.88}) {predicted trajectory};
\ladBadge{vfm.north east}{ladBlue}{\faSnowflake}
\ladBadge{enc.north east}{ladOrange}{\faFire}
\ladBadge{$(pred.north east)+(-0.16,0)$}{ladOrange}{\faFire}
\ladBadge{dec.north east}{ladOrange}{\faFire}
\node[mut, anchor=east] (k3) at (lrec.east |- 0,\yK) {training only};
\draw[ladMuted, line width=0.6pt, train, rounded corners=1.5pt] ($(k3.west)+(-0.08,-0.1)$) rectangle ++(-0.34,0.2);
\node[mut, anchor=east] (k2) at ($(k3.west)+(-0.7,0)$) {backward};
\draw[garr] ($(k2.west)+(-0.6,0)$) -- ++(0.5,0);
\node[mut, anchor=east] (k1) at ($(k2.west)+(-0.95,0)$) {forward};
\draw[narr] ($(k1.west)+(-0.6,0)$) -- ++(0.5,0);
\end{tikzpicture}
\vspace{-15pt}
\caption{\textbf{\ours keeps the VFM frozen and learns the prediction space.} A frozen VFM (DINOv2 or V-JEPA~2.1) extracts features from the front-camera frames, and the tokenizer encoder $\mathcal{E}_\phi$ compresses them into compact latents. A single Joint World-Action DiT $\mathcal{P}_\theta$, conditioned on the ego status, denoises the future latents and ego actions together by flow matching. The tokenizer is trained jointly with $\mathcal{P}_\theta$, and the gradients of all losses (dashed arrows) reach it: the flow-matching losses shape the latent space for forecasting and planning, while the reconstruction loss through the decoder $\mathcal{D}_\psi$ preserves the information of the VFM features. Dashed boxes are used only for training. At test time, the future starts from pure noise, and one forward pass gives the trajectory. 
}

\vspace{-10pt}
\label{fig:overview}
\end{figure*}
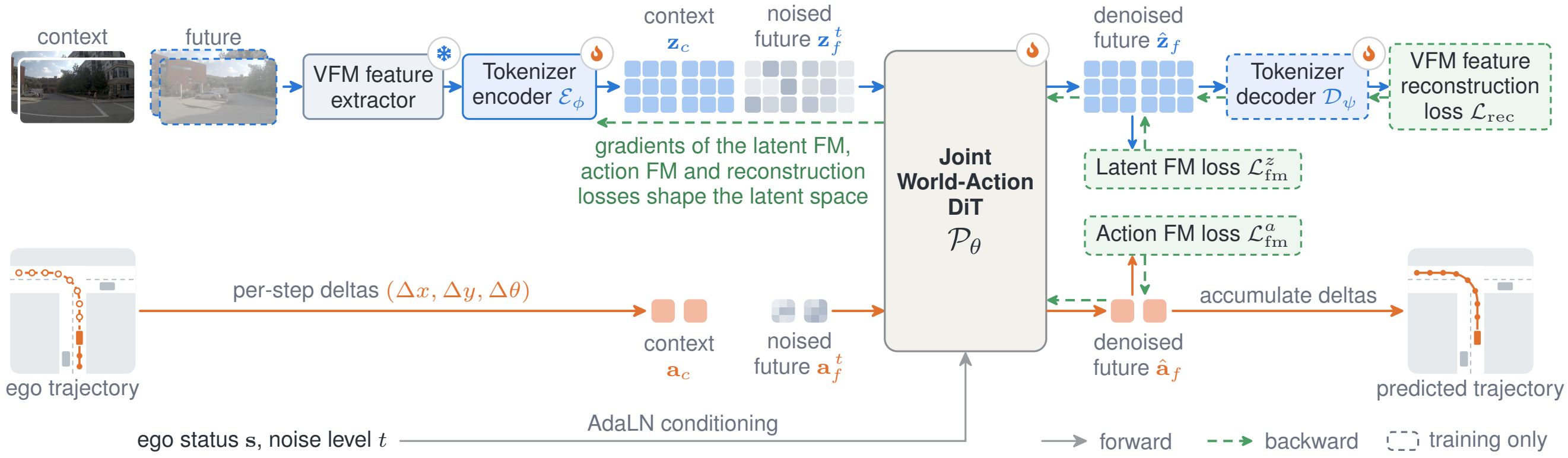

\parag{End-to-end driving.}
End-to-end driving models map sensor observations directly to ego trajectories. Transformer-based planners fuse camera and LiDAR features~\citep{Chitta_2023}, diffusion-based planners model the multimodal distribution of trajectories~\citep{Liao_2025}, and vision-language-action models plan with the knowledge of large vision-language models, often fine-tuned with reinforcement learning~\citep{xiong2026recogdrive, zhou2026autovla, wang2025alpamayo, renz2025simlingo}. Another line selects among candidate trajectories with a learned scorer, supervised by the sub-metrics of the benchmark~\citep{kirby2026driving, yang2026autojepa}. 
Many of these models rely on privileged supervision, either scene annotations or trajectory scores computed from privileged scene information. \ours\ learns from driving demonstrations alone.

\parag{World-action models.}
Driving world models learn how scenes evolve from large-scale video~\citep{hu2023gaia}, and world-action models (WAMs) couple this prediction with action generation~\citep{ye2026world, zheng2025world4drive}. Most driving WAMs predict the future in the latent space of an image or video autoencoder learned for pixel reconstruction, either with autoregressive models~\citep{bartoccioni2025vavim, chen2025drivinggpt, zhao2025pwm} or with diffusion transformers~\citep{Zhang_2025}. Recent WAMs build on large pretrained video generators~\citep{xia2026drivelaw, shi2026drivewam, xia2026reworld, liu2026driveva, liu2026universe, zhao2026simwam}; UNIVERSE~\citep{liu2026universe}, for example, builds on one with 5B parameters. Since these latent spaces are learned for reconstruction, several methods add depth and semantic predictions~\citep{yuan2026suv}, representation-learning objectives~\citep{xia2026reworld}, or a language model~\citep{shi2026drivewam, li2026drivevla}. Several WAMs also use the future only as a training signal: LAW~\citep{li2025enhancing} and Latent-WAM~\citep{wang2026latent} plan from the observed frames only, and, following Fast-WAM~\citep{yuan2026fast} in robotics, UNIVERSE skips the future video at test time. \ours\ needs no video generator, no additional depth or semantic predictions, and no language model, and has about 0.4B trainable parameters. Its action tokens attend to the predicted future scene in the same forward pass, and blocking this attention lowers planning performance (\autoref{tab:ablation_mask}).

\parag{World models on VFM features.}
Predicting the future in the feature space of a VFM avoids modeling appearance. FUTURIST~\citep{karypidis2025advancing} forecasts directly in semantic space. DINO-Foresight~\citep{karypidis2025dinoforesight} and DINO-world~\citep{baldassarre2025back} forecast frozen DINOv2 features, and other methods forecast frozen features with latent diffusion or flow matching~\citep{walker2025generalist, porcher2026flow}. Re2Pix~\citep{karypidis2026re2pix} forecasts in a frozen VFM's feature space, then conditions a latent diffusion model on the predicted representations. VFMF~\citep{boduljak2025vfm} first trains an autoencoder that compresses VFM features and then performs flow matching in its fixed latent space, whereas Latent-Foresight~\citep{karypidis2026latent} learns the autoencoder jointly with the predictor, as REPA-E~\citep{leng2025repa} and Duggal~et~al.~\citep{duggal2026end} do for image generation. These models forecast the scene but do not act. DINO-WM~\citep{zhou2025dinowm} and V-JEPA~2~\citep{assran2025v} condition the predictor on actions and plan by searching over action sequences. \ours\ turns such a world model into a driving policy, much as driving WAMs turn video generators into policies: like Latent-Foresight, it learns the latent space jointly with the predictor, but it also generates the ego actions, which also shape this space.

\parag{World-action models on VFM features.}
WA-JEPA~\citep{wang2026wa} adapts a V-JEPA encoder by pretraining it on driving video, as does the planner Drive-JEPA~\citep{wang2026drivejepa}, and turns it into a WAM that generates latent futures and driving actions by flow matching. EponaV2~\citep{xu2026eponav2} and DeepSight~\citep{zhang2026deepsight} forecast DINO features with a vision-language backbone of billions of parameters and additional semantic or geometric targets. Auto-JEPA~\citep{yang2026autojepa} keeps V-JEPA~2 frozen, but predicts an embedding of the future trajectory instead of the future scene, uses it to retrieve trajectories from a memory of training trajectories, and ranks them with a scorer supervised by planning scores. \ours\ keeps a general-purpose VFM frozen, generates the future scene and the actions without planning-score supervision, and learns a compact latent space on top of the VFM: the forecasting and action losses shape this space, while a reconstruction loss preserves the information of the VFM features.

\section{Methodology}
\label{sec:method}

\spyros{\ours is a world-action model for driving built on a frozen VFM (\autoref{fig:overview}). It has three components: the frozen VFM, a tokenizer that compresses VFM features into a compact latent space, and a world-action predictor, a single transformer that generates future latents and ego actions together by flow matching. The key design choice is the prediction space: instead of fine-tuning the VFM, we learn the tokenizer's latent space jointly with the predictor, so that both forecasting and planning shape it.}

\subsection{Semantic Latent Representations}
\label{sec:representations}

\parag{Frozen VFM Features.}
Given a sequence of front-camera images, we extract dense
representations using a frozen VFM, which can be either an image
encoder (e.g., DINOv2~\citep{oquab2024dinov}) or a video encoder
(e.g., V-JEPA 2.1~\citep{murlabadia2026vjepa21}).
Following~\citep{karypidis2026latent}, we concatenate features
from multiple intermediate layers along the channel dimension,
obtaining $\mathbf{F}_i \in \mathbb{R}^{H \times W \times D_f}$
at each temporal feature step $i$.
For image encoders, each step corresponds to one input frame,
whereas video encoders may temporally downsample the input;
V-JEPA 2.1, for example, uses two-frame tubelets, producing
one feature step per two consecutive frames.
\spyros{The VFM stays frozen throughout training: all adaptation to
driving takes place in the latent space learned on top of it.}

\parag{Learned Feature Tokenizer.}
Directly forecasting high-dimensional VFM features is computationally expensive and may preserve information unnecessary for predicting the future. 
We therefore employ a lightweight encoder $\mathcal{E}_\phi$ and decoder $\mathcal{D}_\psi$ to compress the features into a lower-dimensional representation,
\begin{equation}
    \mathbf{z}_i = \mathcal{E}_\phi(\mathbf{F}_i)
    \in \mathbb{R}^{H \times W \times C},
    \qquad C \ll D_f.
\end{equation}
\spyros{Unlike a standard autoencoder, the tokenizer is not trained for reconstruction alone; it is optimized jointly with the predictor (\autoref{sec:training_planning}).}

\subsection{Joint World-Action Modeling}
\label{sec:world_action}

\parag{Problem Formulation.}
Given $N_c$ context feature steps and their associated ego actions,
our goal is to predict the future scene and ego trajectory over
$N_p$ future steps.
The model receives the context latents
$\mathbf{z}_c=\{\mathbf{z}_1,\ldots,\mathbf{z}_{N_c}\}$,
past actions
$\mathbf{a}_c=\{\mathbf{a}_1,\ldots,\mathbf{a}_{N_c}\}$,
and the current ego status $\mathbf{s}$, which includes the
driving command (i.e., the navigation goal), velocity, and
acceleration.
It jointly predicts the future latents
$\mathbf{z}_f=\{\mathbf{z}_{N_c+1},\ldots,\mathbf{z}_{N}\}$
and actions
$\mathbf{a}_f=\{\mathbf{a}_{N_c+1},\ldots,\mathbf{a}_{N}\}$,
where $N=N_c+N_p$.

Each elementary ego action
$(\Delta x_i,\Delta y_i,\Delta\theta_i)$ is the difference
between the ego poses $(x,y,\theta)$ at two consecutive frames,
both expressed in the coordinate frame of the last context frame.
For image encoders, each action token contains one such action.
For temporally downsampled video encoders such as V-JEPA 2.1,
we concatenate the two consecutive actions corresponding to
each feature step into a single action token.
The predicted trajectory is recovered by accumulating the
individual relative motions.
By default, we observe 2 seconds of context and predict
a 4-second future at 0.5-second action intervals, corresponding
to $N_c=4$, $N_p=8$ for image encoders and $N_c=2$, $N_p=4$
for V-JEPA 2.1.

\parag{Unified Scene-Action Representation.}
Each feature step contains visual latents $\mathbf{z}_i$ and
one ego-action token, representing either a single action or
a group of consecutive actions according to the VFM's temporal
resolution.
Visual latents are projected to the transformer's hidden dimension
with a linear layer, while ego actions are normalized to zero
mean and unit standard deviation using training-set statistics
and embedded with an MLP.
Correspondingly, a linear prediction head maps visual tokens
back to the latent feature space, and an MLP predicts the
normalized ego actions.

The resulting sequence is processed by \spyros{the world-action predictor $\mathcal{P}_\theta$, a single spatiotemporal diffusion transformer (DiT)} with factorized attention. Spatial attention operates over the visual and action tokens within each frame, while temporal attention connects visual tokens at corresponding spatial positions across frames, and action tokens across time. The predictor is additionally conditioned on the current ego status $\mathbf{s}$ and the noise level through adaptive layer normalization (AdaLN). This architecture jointly models future scene representations and actions while exploiting spatial and temporal interactions.

\parag{Joint Flow Matching.}
We model future scene latents and ego actions in a single conditional flow-matching process, analogous to joint
image-feature synthesis~\citep{kouzelis2025redi,kouzelis2026coevolving}. For each modality \spyros{$m\in\{z,a\}$, with clean target $\mathbf{u}_z=\mathbf{z}_f$ or $\mathbf{u}_a=\mathbf{a}_f$, we interpolate between the target} and Gaussian noise $\boldsymbol{\varepsilon}\sim\mathcal{N}(0,I)$:
\begin{equation}
\label{eq:interpolation}
    \mathbf{u}_m^{\,t}
    = t\,\mathbf{u}_m+(1-t)\boldsymbol{\varepsilon},
    \qquad t\in[0,1].
\end{equation}
A single noise level $t$ is shared across both modalities and all future frames.

We adopt the $\mathbf{x}$-prediction parameterization~\citep{li2025back},
according to which the predictor estimates the clean targets conditioned
on $\mathbf{c}=(\mathbf{z}_c,\mathbf{a}_c,\mathbf{s})$:
\begin{equation}
\label{eq:predictor}
    (\hat{\mathbf{z}}_f,\hat{\mathbf{a}}_f)
    = \mathcal{P}_\theta(
        \mathbf{z}_f^{\,t},\mathbf{a}_f^{\,t},t;\mathbf{c}
    ).
\end{equation}
\spyros{For each modality,} the flow-matching loss is defined as
\begin{equation}
\begin{aligned}
    \mathcal{L}_{\mathrm{fm}}^{m}
    &=
    \mathbb{E}_{t\sim p(t),\,\boldsymbol{\varepsilon}}
    \left[
        \frac{1}{N_p D_m}
        \left\|\hat{\mathbf{v}}_m-\mathbf{v}_m\right\|_2^2
    \right],\\
    \mathbf{v}_m
    &= \frac{\mathbf{u}_m-\mathbf{u}_m^{\,t}}{1-t},
    \qquad
    \hat{\mathbf{v}}_m
    = \frac{\hat{\mathbf{u}}_m-\mathbf{u}_m^{\,t}}{1-t}.
\end{aligned}
\end{equation}
\spyros{Here, $D_z=HWC$ and $D_a=3r$ denote} the number of predicted elements per
feature step for each modality, where $r$ is the temporal
downsampling factor of the VFM ($r=1$ for DINOv2 and
$r=2$ for V-JEPA 2.1).

\parag{Scene-Action Interactions.}
In spatial attention, we use an asymmetric readout mask: action tokens attend to all visual tokens of their frame, whereas visual tokens do not attend to action tokens.
Visual forecasting thus does not depend on the actions, while each future action token, denoised in the same pass as the future scene, reads the predicted scene at its own time step.
Removing this mask has little effect on planning, whereas blocking the attention from future actions to the predicted scene degrades it (\autoref{tab:ablation_mask}).

\subsection{End-to-End Training and Planning}
\label{sec:training_planning}

\parag{Joint Tokenizer-Predictor Optimization.}
The tokenizer is optimized end to end with the predictor~\citep{karypidis2026latent}, so that it learns representations suited to future prediction rather than reconstruction alone.
The encoder output is normalized using Batch Normalization without affine parameters, keeping the latent scale compatible with the Gaussian noise used by flow matching.
Stop-gradient operations are applied to the future visual latents and their noisy counterparts,
$\mathbf{z}_f\rightarrow\mathrm{sg}(\mathbf{z}_f)$ and
$\mathbf{z}_f^{\,t}\rightarrow\mathrm{sg}(\mathbf{z}_f^{\,t})$,
respectively, so that predictive gradients reach the tokenizer only through the context visual latents\spyros{, which prevents the encoder from making its own targets trivially predictable}.
\spyros{Since action tokens read the visual tokens (\autoref{sec:world_action}), the action loss also reaches $\mathcal{E}_\phi$ along this path: planning, and not only forecasting, shapes the latent space.
The latent space is thus encouraged to retain what matters for the ego's decisions, not only what is predictable.
}

To preserve the information of the frozen VFM, we apply a reconstruction loss to both the encoded latents and the predicted future latents:
\begin{equation}
\label{eq:recon}
\begin{aligned}
    \mathcal{L}_{\mathrm{rec}}
    ={}& \frac{1}{N}\sum_{i=1}^{N}
    d\left(\mathcal{D}_\psi(\mathbf{z}_i),\mathbf{F}_i\right)\\
    &+ \frac{1}{N_p}\sum_{i=N_c+1}^{N}
    d\left(\mathcal{D}_\psi(\hat{\mathbf{z}}_i),\mathbf{F}_i\right),
\end{aligned}
\end{equation}
where $d(\mathbf{x},\mathbf{y}) =
\frac{1}{D_f}\|\mathbf{x}-\mathbf{y}\|_2^2
+ 1-\cos(\mathbf{x},\mathbf{y})$
combines mean squared error and cosine distance,
both with unit weight and averaged over spatial locations.

The training objective combines reconstruction with the flow-matching losses for future scene latents and actions:
\begin{equation}
\label{eq:total_loss}
    \mathcal{L}
    = \mathcal{L}_{\mathrm{rec}}
    + \mathcal{L}_{\mathrm{fm}}^z
    + \mathcal{L}_{\mathrm{fm}}^a.
\end{equation}
All components are optimized jointly over the tokenizer
$(\mathcal{E}_\phi,\mathcal{D}_\psi)$ and predictor
$\mathcal{P}_\theta$\spyros{, while the VFM remains frozen}. \spyros{At inference, the future latents and actions are initialized with Gaussian noise ($t{=}0$), and a single forward pass of $\mathcal{P}_\theta$ predicts them jointly. The trajectory is the cumulative sum of the predicted pose differences.}

\section{Experiments}
\label{sec:exp}

\subsection{Experimental Setup}
\label{sec:setup}

\parag{Data and benchmarks.}
\ours is trained on the navtrain split of NAVSIM~\citep{dauner2024navsim} and evaluated on navtest and \spyros{navhard~\citep{cao2025pseudosim}}. For closed-loop evaluation, we use HUGSIM~\citep{zhou2025hugsim} (436 scenarios from nuScenes, KITTI-360, Waymo, and PandaSet), AlpaSim~\citep{alpasim_2025} (1,485 reconstructed nuPlan scenes, and the 441 scenes of its Physical AI track), and Odyssey~\citep{kim2026odyssey} (100 nuPlan scenes with long routes).
\spyros{HUGSIM and the Physical AI track contain scenes from other datasets, so the results of the models trained on navtrain only are zero-shot there;} Odyssey and the nuPlan track of AlpaSim are built from nuPlan, the source of NAVSIM. WA-JEPA~\citep{wang2026wa} is reproduced on all closed-loop benchmarks with its released checkpoint and four sampling steps.

\parag{Metrics.}
On NAVSIM, we report the PDMS (v1) \spyros{on navtest, and the EPDMS (v2) on navtest and, in its two-stage form, on navhard}. In closed loop, we report the HD-Score and route completion on HUGSIM, the scene score and the distance driven per at-fault incident on AlpaSim, and the RouteDS on Odyssey. \spyros{Benchmark protocols and metric definitions are in {\color{blue}\hyperref[sec:suppl:bench]{Appendix Sec.~\ref*{sec:suppl:bench}}}.} 

\parag{Implementation details.}
By default, \ours uses a frozen DINOv2-B encoder (four intermediate layers, $3072$-d features) on $224\times448$ front-camera frames, a tokenizer with a $256$-d bottleneck, and a $12$-block spatio-temporal transformer predictor, with about $0.4$B trainable parameters. The model takes $4$ context frames, predicts $8$ future frames and actions at $0.5$\,s intervals (a $4$\,s horizon) in a single forward pass, and is trained for $20$ epochs on navtrain ($26{,}600$ optimizer steps, batch size $64$, \spyros{16 GPUs}). \spyros{With V-JEPA 2.1, whose features are at 1\,Hz, the same horizon spans 4 steps.} \spyros{Architecture and optimization details are in {\color{blue}\hyperref[sec:suppl:impl]{Appendix Sec.~\ref*{sec:suppl:impl}}}.}
\oursplus uses the V-JEPA 2.1-L encoder and is trained on navtrain and a random 25\% \spyros{of the clips of PhysicalAI-AV (PAI)}~\citep{nvidia_physical_ai_av_2025}, excluding the \spyros{validation scenes of the AlpaSim Physical AI track}. Batches mix \spyros{PAI} and NAVSIM samples at a ratio of 25/75, with \spyros{both action sets} normalized by the navtrain statistics, and training lasts 60k steps on \spyros{32 GPUs}.

\subsection{NAVSIM Open-Loop Evaluation}
\label{sec:exp:nav}

\autoref{tab:navsim} compares \ours\ with prior methods on
NAVSIM; we focus on annotation-free single-camera
methods and show the others in gray.
On navtest, \ours\ obtains 91.1 PDMS and 91.3 EPDMS with
both VFM encoders,
on par with or better than all compared
annotation-free single-camera methods, and \oursplus{}
reaches 91.3 and 91.4.
In particular, \ours\ scores slightly higher than
UNIVERSE~\citep{liu2026universe},
which builds on a 5B-parameter pretrained video generator,
while using no video generator, training only about
0.4B parameters, and planning in a single forward pass.
WA-JEPA, which uses four cameras and an encoder adapted
on nuPlan videos, achieves slightly better open-loop results on navtest
but falls behind \ours\ on all closed-loop benchmarks
(\cref{sec:exp:closed}).
On navhard, the strongest annotation-free single-camera
methods, including \ours, lie within 1.6 EPDMS of each
other, close to the standard deviation across our
V-JEPA 2.1-L seeds (1.5).
Several of the strongest results rely on additional supervision:
DrivoR and Drive-JEPA are trained with planning scores,
SimWAM is fine-tuned with reinforcement learning on a
driving reward, and RAP uses perception labels, four cameras,
and ten times as much training data; \ours\ uses none of these.

\begin{table*}[t]
\scriptsize
\centering
\setlength{\tabcolsep}{3pt}

\caption{\textbf{Comparison on NAVSIM.} PDMS and sub-scores on navtest (v1), EPDMS on navtest (v2), and two-stage EPDMS on navhard (v2). Annot.: perception labels (\cmark) or planning-score supervision ($\dagger$). Input: cameras and LiDAR (L). Gray rows: methods that use annotations or several cameras. \ours: mean $\pm$ sample std over three training seeds; on navhard, each seed is first averaged over three evaluation repeats. \oursplus{} (\cref{sec:setup}): single training run; on navhard, std over three evaluation repeats. Prior results are from the original papers and~\citep{xu2026eponav2}; $^\ddagger$: reproduced with the released checkpoint under our protocol (on navhard, mean $\pm$ std over three sampling seeds). $^\S$: from py123d\_garage~\citep{dauner2026123d}, mean $\pm$ std over three training seeds. 
Best among annotation-free single-camera methods in bold.}
\vspace{-8pt}
\resizebox{\ifdim\width>\textwidth\textwidth\else\width\fi}{!}{%
\begin{tabular}{l c l C{1.0cm} C{1.0cm} C{1.0cm} C{1.0cm} C{0.9cm} C{1.1cm} C{1.15cm} C{1.35cm}}
\toprule
\multirow{2}{*}{\Th{Method}} & \multirow{2}{*}{\Th{Annot.}} & \multirow{2}{*}{\Th{Input}} & \multicolumn{6}{c}{NAVSIM v1 (navtest)} & \multicolumn{1}{c}{v2 navtest} & \multicolumn{1}{c}{v2 navhard} \\
\cmidrule(lr){4-9}\cmidrule(lr){10-10}\cmidrule(lr){11-11}
 & & & NC & DAC & EP & TTC & C & PDMS & EPDMS & EPDMS \\
\midrule
\multicolumn{11}{l}{\textit{Methods that use annotations}} \\
\rowcolor{othercolor} TransFuser-K1$^\S$ & \cmark & 1xCam & 98.3 & 96.6 & 81.2 & 95.2 & 100 & 87.9 &  & 34.9$\pm$0.4 \\
\rowcolor{othercolor} DiffusionDrive~\citep{Liao_2025} & \cmark & 3xCam + L & 98.2 & 96.2 & 82.2 & 94.7 & 100 & 88.1 & 88.2 &  \\

\rowcolor{othercolor} SimWAM + RL~\citep{zhao2026simwam} & $\dagger$ & 1xCam & 98.5 & 99.1 & 86.5 & 96.1 & 99.8 & 91.9 &  &  \\
\rowcolor{othercolor} DrivoR~\citep{kirby2026driving} & $\dagger$ & 4xCam & 98.9 & 98.3 & 89.1 & 96.2 & 100 & 93.1 &  & 48.3 \\
\rowcolor{othercolor} Drive-JEPA (ViT-L)~\citep{wang2026drivejepa} & $\dagger$ & 1xCam & 99.1 & 98.2 & 91.4 & 96.2 & 99.9 & 93.7 & 87.8 &  \\
\rowcolor{othercolor} RAP~\citep{feng2026rap} & \cmark & 4xCam & 99.1 & 98.9 & 90.3 & 96.7 & 100 & 93.8 &  & 36.9 \\

\midrule
\multicolumn{11}{l}{\textit{Annotation-free methods with several cameras}} \\

\rowcolor{othercolor} WA-JEPA~\citep{wang2026wa} &  & 4xCam & 99.5 & 98.3 & 85.0 & 97.7 & 100 & 91.8 & 91.7 & 36.2$\pm$2.6$^\ddagger$ \\
\midrule
\multicolumn{11}{l}{\textit{Annotation-free single-camera methods}} \\

Drive-JEPA (perception-free)~\citep{wang2026drivejepa} & & 1xCam & 98.7 & 96.2 & 82.9 & 95.5 & \textbf{100} & 89.0 & & \\
DriveLaW~\citep{xia2026drivelaw} & & 1xCam & 99.0 & 97.1 & 81.3 & 96.7 & \textbf{100} & 89.1 & 88.6 & 30.6 \\

SimWAM~\citep{zhao2026simwam} & & 1xCam & 98.6 & 98.0 & 84.0 & 95.8 & - & 90.3 & 90.2 & \textbf{37.6} \\
ReWorld~\citep{xia2026reworld} & & 1xCam & 99.1 & \textbf{98.2} & 82.0 & \textbf{97.7} & 99.8 & 90.4 & & \\
EponaV2~\citep{xu2026eponav2} & & 1xCam & 98.6 & 97.9 & \textbf{84.8} & 95.7 & \textbf{100} & 90.4 & 88.9 & 36.1 \\
SUV~\citep{yuan2026suv} & & 1xCam & 99.1 & 97.8 & 84.6 & 96.7 & \textbf{100} & 90.8 & 91.0 & 36.9 \\
UNIVERSE~\citep{liu2026universe} & & 1xCam & - & - & - & - & - & 91.0 & & \\
\rowcolor{baselinecolor} \ours (DINOv2-B) & & 1xCam & 99.2$\pm$0.1 & 98.0$\pm$0.1 & 84.4$\pm$0.2 & 97.2$\pm$0.1 & \textbf{100} & 91.1$\pm$0.1 & 91.3$\pm$0.1 & 37.4$\pm$0.3 \\
\rowcolor{baselinecolor} \ours (V-JEPA 2.1-L) & & 1xCam & \textbf{99.3$\pm$0.0} & 98.0$\pm$0.1 & 84.6$\pm$0.2 & 97.0$\pm$0.1 & \textbf{100} & 91.1$\pm$0.1 & 91.3$\pm$0.1 & 37.0$\pm$1.5 \\
\rowcolor{baselinecolor} \oursplus (V-JEPA 2.1-L) & & 1xCam & \textbf{99.3} & 98.1 & 84.6 & 97.4 & \textbf{100} & \textbf{91.3} & \textbf{91.4} & 36.0$\pm$0.2 \\
\bottomrule
\end{tabular}}
\label{tab:navsim}
\vspace{-8pt}
\end{table*}

\begin{table*}[t]
\scriptsize
\centering
\setlength{\tabcolsep}{3pt}
\caption{\textbf{Closed-loop evaluation.} HUGSIM (HD-Score and route completion RC, in \%), Odyssey (RouteDS with non-reactive nr and reactive r traffic; x/y: without/with the SD route as input, when evaluated), and AlpaSim on the nuPlan and Physical AI (PAI) tracks (scene score, km per at-fault incident). $\uparrow$: higher is better. Annot.: perception labels (\cmark) or planning-score supervision ($\dagger$). Gray rows: methods that use annotations or several cameras. Prior results are from~\citep{wang2026wa} (HUGSIM, rescored under a common protocol) and~\citep{kim2026odyssey} (Odyssey); $^\ddagger$: reproduced with the released checkpoint under our protocol; $^\S$: from py123d\_garage~\citep{dauner2026123d}, mean over three training seeds, with a different AlpaSim version and controller. \ours: mean $\pm$ sample std over three seeds; \oursplus: single run, trained on PhysicalAI-AV (in-domain on PAI). Empty: not reported.}
\vspace{-6pt}
\resizebox{\ifdim\width>\textwidth\textwidth\else\width\fi}{!}{%
\begin{tabular}{l c c C{1.15cm} C{1.15cm} C{1.6cm} C{1.6cm} C{1.15cm} C{1.15cm} C{1.15cm} C{1.15cm}}
\toprule
\multirow{2}{*}{\Th{Method}} & \multirow{2}{*}{\Th{Annot.}} & \multirow{2}{*}{\Th{Cams}} & \multicolumn{2}{c}{HUGSIM} & \multicolumn{2}{c}{Odyssey RouteDS} & \multicolumn{2}{c}{AlpaSim nuPlan} & \multicolumn{2}{c}{AlpaSim PAI} \\
\cmidrule(lr){4-5} \cmidrule(lr){6-7} \cmidrule(lr){8-9} \cmidrule(lr){10-11}
 & & & HD $\uparrow$ & RC $\uparrow$ & nr $\uparrow$ & r $\uparrow$ & Score $\uparrow$ & km/infr. $\uparrow$ & Score $\uparrow$ & km/infr. $\uparrow$ \\
\midrule
\multicolumn{11}{l}{\textit{Methods that use annotations}} \\
\rowcolor{othercolor} LTF~\citep{Chitta_2023} & \cmark & 3xCam & 23.1 & 38.0 & 16.2 / 20.1 & 16.3 / 23.0 & 88.4$^\ddagger$ & 0.43$^\ddagger$ & 38.8$^\ddagger$ & 0.41$^\ddagger$  \\
\rowcolor{othercolor} UniAD~\citep{Hu_2023} & \cmark & 4xCam & 31.2 & 43.8 &  &  &  &  &  &  \\
\rowcolor{othercolor} DrivoR~\citep{kirby2026driving} & $\dagger$ & 4xCam & 32.5 & 47.2 & 20.6 / 36.5 & 25.5 / 41.4 & 91.0$^\ddagger$ & 0.63$^\ddagger$ & 50.4$^\ddagger$ & 0.68$^\ddagger$  \\

\rowcolor{othercolor} DiffusionDrive~\citep{Liao_2025} & \cmark & 3xCam &  &  & 25.6 / 35.9 & 24.2 / 41.0 & 87.8$^\ddagger$ & 0.43$^\ddagger$ & 40.3$^\ddagger$ & 0.49$^\ddagger$  \\

\rowcolor{othercolor} SafeDrive~\citep{Kim_2026_CVPR} & \cmark & - &  &  & 27.5 / 44.4 & 30.4 / 48.9 &  &  &  &  \\

\rowcolor{othercolor} ReCogDrive~\citep{xiong2026recogdrive} & \cmark & 3xCam &  &  & 15.4 / 21.5 & 20.3 / 26.3 &  &  &  &  \\

\rowcolor{othercolor} SimScale LTF$^\S$ & \cmark & - &  &  &  &  & 86.3 & 0.32 &  &  \\
\rowcolor{othercolor} SimScale GTRS-Dense$^\S$ & $\dagger$ & - &  &  &  &  & 88.5 & 0.35 & 52.9$^\ddagger$ & 0.66$^\ddagger$  \\
\rowcolor{othercolor} SimScale DiffusionDrive$^\S$ & \cmark & - &  &  &  &  & 83.4 & 0.25 &  &  \\
\rowcolor{othercolor} Alpamayo 1$^\S$ & \cmark & 4xCam &  &  &  &  &  &  & 56.0 & 0.96 \\
\rowcolor{othercolor} Alpamayo 1.5$^\S$ & \cmark & 4xCam &  &  &  &  &  &  & 55.3 & 0.94 \\
\rowcolor{othercolor} TransFuser-K1$^\S$ & \cmark & 1xCam &  &  & - / 43.3 & - / 43.3 & 89.6 & 0.63 & 64.2 & 1.28 \\

\midrule
\multicolumn{11}{l}{\textit{Annotation-free methods with several cameras}} \\
\rowcolor{othercolor} WA-JEPA~\citep{wang2026wa} &  & 4xCam & 44.6 & 56.9 &  &  &  &  &  &  \\
\rowcolor{othercolor} WA-JEPA$^\ddagger$, 4 steps &  & 4xCam & 44.7 & 56.1 & 30.9 & 35.6 & 89.7 & 0.50 & 34.4 & 0.31 \\
\midrule
\multicolumn{11}{l}{\textit{Annotation-free single-camera methods}} \\
\rowcolor{baselinecolor} \ours (DINOv2-B) &  & 1xCam & 48.5$\pm$0.9 & 58.3$\pm$1.1 & 36.2$\pm$2.7 & 40.0$\pm$1.8 & 92.7$\pm$0.3 & 0.56$\pm$.02 & 47.8$\pm$1.8 & 0.67$\pm$.04 \\

\rowcolor{baselinecolor} \ours (V-JEPA 2.1-L) &  & 1xCam & 48.6$\pm$1.2 & 58.0$\pm$1.0 & 38.9$\pm$1.4 & 40.7$\pm$2.8 & 94.4$\pm$0.2 & 0.85$\pm$.11 & 52.4$\pm$1.0 & 0.62$\pm$.05 \\
\rowcolor{baselinecolor} \oursplus (V-JEPA 2.1-L) &  & 1xCam & 54.3 & 63.1 & 39.8 / 50.1 & 42.1 / 50.1 & 94.5 & 0.71 & 61.8 & 0.71 \\
\bottomrule
\end{tabular}}
\label{tab:closed_loop}
\vspace{-8pt}
\end{table*}

\subsection{Closed-Loop Evaluation}
\label{sec:exp:closed}

\autoref{tab:closed_loop} summarizes the closed-loop results;
the complete metrics are in
\hyperref[sec:suppl:full]{Appendix Sec.~\ref*{sec:suppl:full}}.
Most prior methods rely on perception labels, planning scores,
closed-loop training, or SD route input.
Nevertheless, our models achieve the highest
scores among the compared methods on HUGSIM, the nuPlan track
of AlpaSim, and Odyssey (with and without route input).
\ours\ also outperforms WA-JEPA, the closest annotation-free
WAM, on every benchmark.

\parag{HUGSIM.}
HUGSIM tests generalization at four difficulty levels:
none of its four source datasets is used for training,
and three of them (KITTI-360, Waymo, and PandaSet) are
recorded in cities outside nuPlan.
With one camera, \ours\ achieves similar HD-Scores with
both VFMs (48.6 with V-JEPA 2.1-L), above WA-JEPA with
four cameras (44.7) and well above prior methods trained
with perception labels or planning scores.
Adding PAI data (\oursplus) further raises the HD-Score
to 54.3, surpassing all compared methods by a wide margin.
Although obtained from a single run, the gain over the
base model is nearly five times its standard deviation
across seeds.

\parag{AlpaSim.}
AlpaSim replays the navtest scenes in closed loop (nuPlan track),
and its Physical AI track adds scenes from PAI, \spyros{recorded with}
a different camera rig.
On the nuPlan track, \ours\ outperforms all compared
methods with either VFM, reaching a scene score of 94.4 with
V-JEPA 2.1-L, against 89.7 for WA-JEPA.
On the Physical AI track, which is zero-shot for the models trained
on NAVSIM only, \ours\ reaches 52.4 with V-JEPA 2.1-L,
well above WA-JEPA, whose four input cameras must be synthesized
from the PAI rig, potentially complicating transfer.
Training on PAI (\oursplus) further raises the score
to 61.8, surpassing both Alpamayo~1 and~1.5~\citep{wang2025alpamayo},
vision-language-action models with 10B parameters trained on
80{,}000 hours of driving with reasoning annotations and
reinforcement learning.
It also comes close to the concurrent TransFuser-K1,
which is pretrained with perception labels and trained mostly
on PAI data; \oursplus\ outperforms it on
NAVSIM, the nuPlan track, and Odyssey with route input.

\parag{Odyssey.}
Odyssey evaluates long-route driving with rollouts
of up to 200\,s, and its RouteDS is zero 
if the vehicle deviates too far from the SD route,
\ie, the road-level path from a standard-definition map.
As for \ours, the first value of each Odyssey entry in
\autoref{tab:closed_loop} is obtained with only a driving command;
the second value, when available, is obtained with the SD route
as input (all metrics in
\hyperref[tab:odyssey]{Appendix Table~\ref*{tab:odyssey}}).
Without route input, \ours\ outperforms all
compared methods with either VFM and under both traffic settings,
reaching 40.7 RouteDS with reactive traffic, well above WA-JEPA (35.6).
In a preliminary experiment, conditioning \oursplus\ on the
SD route further raises the RouteDS to 50.1 under both traffic
settings, surpassing all compared route-conditioned methods
(details in
\hyperref[sec:suppl:full:odyssey]{Appendix Sec.~\ref*{sec:suppl:full:odyssey}}).

\subsection{Experimental Analysis}
\label{sec:analysis}

\begin{table}[t]
\scriptsize
\centering
\setlength{\tabcolsep}{2pt}
\caption{\textbf{Representation adaptation and joint supervision.}
Ablations using frozen DINOv2-B features at 2 Hz and V-JEPA 2.1-L features at 1 Hz.
We compare raw features, separately and jointly trained
tokenizers, and the contributions of scene and action
supervision. Dim: feature dimension. We report navtest
PDMS, HUGSIM HD-Score, and AlpaSim scene score.
Ablations use single runs of an earlier configuration; final models in Tab. 2.
}
\vspace{-7pt}
\resizebox{\ifdim\width>\columnwidth\columnwidth\else\width\fi}{!}{%
\begin{tabular}{ll C{0.7cm} C{1.0cm} C{1.0cm} C{1.1cm}}
\toprule
\Th{Backbone} &
\Th{Representation / Training} &
\Th{Dim} &
\makecell{Navtest\\PDMS} &
\makecell{HUGSIM\\HD} &
\makecell{AlpaSim\\Score} \\
\midrule
\multicolumn{6}{c}{\textit{Without tokenizer}} \\
\multirow{2}{*}{DINOv2-B}
& Raw (1 layer) & 768 & 89.4 & 37.1 & 92.7 \\
& Raw (4 layers) & 3072 & 89.8 & 41.6 & 92.1 \\
V-JEPA 2.1-L
& Raw (4 layers) & 4096 & 89.8 & 39.7 & 90.9 \\
\midrule
\multicolumn{6}{c}{\textit{With tokenizer (4 layers)}} \\
\multirow{4}{*}{DINOv2-B}
& Recon.-only & 256 & 90.0 & 40.1 & 92.9 \\
& Scene-only tok. & 256 & 89.5 & 36.6 & 92.1 \\
& No scene loss & 256 & 87.8 & 29.2 & 87.7 \\
\rowcolor{baselinecolor}
& Joint training (ours) & 256 & 91.0 & 45.7 & 93.4 \\
\midrule
\multirow{3}{*}{V-JEPA 2.1-L}
& Recon.-only & 256 & 90.6 & 42.7 & 94.5 \\
& Scene-only tok. & 256 & 90.1 & 39.1 & 92.4 \\
\rowcolor{baselinecolor}
& Joint training (ours) & 256 & 91.0 & 47.4 & 94.6 \\
\bottomrule
\end{tabular}}
\label{tab:ablation_repr}
\vspace{-8pt}
\end{table}
\spyros{Ablations are single training runs of an earlier configuration.} For reference, the standard deviation across seeds is 0.1 PDMS, 0.9 HD-Score, and \spyros{0.3 AlpaSim score with DINOv2-B (0.1, 1.2, and 0.2 with V-JEPA 2.1-L)}.

\parag{\spyros{Which prediction space works best?}}
\autoref{tab:ablation_repr} compares ways of turning frozen \spyros{VFM} features into a prediction space.
A tokenizer trained separately for reconstruction (``Recon.-only'') offers little improvement over raw features, whereas training it jointly with the world-action predictor gives the best planning on all three benchmarks, with both encoders.
In {\color{blue}\hyperref[tab:supp_latent_probes]{Appendix Table~\ref*{tab:supp_latent_probes}}}, we measure how well each latent space reconstructs and forecasts the VFM features: 
the Recon.-only tokenizer reconstructs them best but
forecasts them worse than even raw features,
while the jointly trained tokenizer forecasts best despite
slightly lower reconstruction accuracy.
Predictability thus matters more than reconstruction fidelity.

\parag{What does joint world-action supervision contribute?}
Removing the scene loss (``No scene loss'';
future tokens are retained but receive no loss)
reduces planning performance substantially, by 3.2 PDMS,
16.5 HD-Score, and 5.7 AlpaSim points.
To isolate the contribution of action supervision to the representation, we \spyros{train the tokenizer with a scene predictor using only the scene loss}, then freeze the tokenizer and train a new world-action predictor from scratch.
The resulting model (``Scene-only tok.'') forecasts almost as well as joint training ({\color{blue}\hyperref[tab:supp_latent_probes]{Appendix Table~\ref*{tab:supp_latent_probes}}}) but plans clearly worse, \eg, by 9.1 HD-Score points with DINOv2-B, showing that action supervision shapes the representation beyond what scene forecasting provides.
\vspace{-1pt}

\begin{table}[t]
\scriptsize
\centering
\setlength{\tabcolsep}{2pt}
\caption{\textbf{Visual backbone.} Frozen image and video encoders with and without a jointly trained tokenizer (four feature layers). Rate: latent token steps per second. $^\dagger$: V-JEPA 2.1-L adapted to driving by WA-JEPA~\citep{wang2026wa}. We report navtest PDMS, HUGSIM HD-Score, and AlpaSim scene score.}
\vspace{-7pt}
\resizebox{\ifdim\width>\columnwidth\columnwidth\else\width\fi}{!}{%
\begin{tabular}{l C{0.75cm} C{1.0cm} C{1.0cm} C{1.1cm}}
\toprule
\Th{Encoder} &
\Th{Rate} &
\makecell{Navtest\\PDMS} &
\makecell{HUGSIM\\HD} &
\makecell{AlpaSim\\Score} \\
\midrule
\multicolumn{5}{c}{\textit{Without tokenizer}} \\
DINOv2-B & 2 Hz & 89.8 & 41.6 & 92.1 \\
V-JEPA 2.1-L & 1 Hz & 89.8 & 39.7 & 90.9 \\
V-JEPA 2.1-L$^\dagger$ & 1 Hz & 90.4 & 39.2 & 92.8 \\
\midrule
\multicolumn{5}{c}{\textit{With joint tokenizer}} \\
DINOv2-B & 2 Hz & 91.0 & 45.7 & 93.4 \\
DINOv2-L & 2 Hz & 90.9 & 47.0 & 92.1 \\
DINOv3-B & 2 Hz & 90.7 & 45.9 & 92.2 \\
DINOv3-L & 2 Hz & 91.0 & 47.8 & 92.2 \\
DINOv2-B (last fr.) & 1 Hz & 90.6 & 44.1 & 93.2 \\
V-JEPA 2.1-B & 1 Hz & 90.9 & 48.8 & 94.1 \\
\rowcolor{baselinecolor} V-JEPA 2.1-L (ours) & 1 Hz & 91.0 & 47.4 & 94.6 \\
V-JEPA 2.1-L$^\dagger$ & 1 Hz & 90.6 & 41.5 & 94.4 \\
\bottomrule
\end{tabular}}
\label{tab:ablation_backbone}
\vspace{-8pt}
\end{table}

\parag{Does the choice of visual backbone matter?}
We evaluate frozen image and video encoders, with and without
joint tokenizer training (\autoref{tab:ablation_backbone}).
Joint tokenization improves planning across backbones, with
particularly clear gains for V-JEPA 2.1 (+7.7 HD-Score and
+3.7 AlpaSim points).
Without a tokenizer, driving-specific adaptation of V-JEPA
provides some benefits on navtest and AlpaSim.
With joint tokenization, however, the adapted
encoder performs worse on all three benchmarks, substantially
so on HUGSIM (41.5 \vs 47.4), potentially indicating reduced
generalization to driving environments outside the nuPlan
data used for its adaptation.
V-JEPA 2.1-L also achieves stronger closed-loop results than
DINOv2-B, including at the matched 1\,Hz temporal rate.
The advantage remains clear on AlpaSim over
three seeds (94.4 \vs 92.7; \autoref{tab:closed_loop}),
and we therefore use V-JEPA 2.1-L for \oursplus.

\parag{Should the VFM be fine-tuned?}
We compare the frozen DINOv2-B with a fully fine-tuned copy (layer-wise learning-rate decay) that receives the flow-matching and action gradients (\autoref{tab:vfm_finetune}). Fine-tuning lowers all planning scores, most clearly on HUGSIM ($42.6$ vs.\ $45.7$), and is slower to train, so keeping the VFM frozen is both better and cheaper in our setup.

\begin{table}[t]
\scriptsize
\centering
\setlength{\tabcolsep}{2pt}
\caption{\textbf{Frozen vs.\ fine-tuned VFM.}
DINOv2-B encoder kept frozen or fully fine-tuned
(with layer-wise learning-rate decay); single runs.
We report navtest PDMS, HUGSIM HD-Score,
and AlpaSim scene score.}
\vspace{-6pt}
\begin{tabular}{l C{1.0cm} C{1.0cm} C{1.1cm}}
\toprule
\Th{VFM} &
\makecell{Navtest\\PDMS} &
\makecell{HUGSIM\\HD} &
\makecell{AlpaSim\\Score} \\
\midrule
\rowcolor{baselinecolor}
Frozen (default) & \textbf{91.0} & \textbf{45.7} & \textbf{93.4} \\

Full fine-tuning & 90.5 & 42.6 & 92.2 \\
\bottomrule
\end{tabular}
\label{tab:vfm_finetune}
\vspace{-8pt}
\end{table}

\begin{table}[t]
\scriptsize
\centering
\setlength{\tabcolsep}{2pt}
\caption{\textbf{Scene-action attention masking.} Attention configurations with frozen DINOv2-B and V-JEPA 2.1-L: readout (ours), no mask, and severed. We report navtest PDMS, HUGSIM HD-Score, and AlpaSim scene score.}
\vspace{-7pt}
\resizebox{\ifdim\width>\columnwidth\columnwidth\else\width\fi}{!}{%
\begin{tabular}{ll C{1.0cm} C{1.0cm} C{1.1cm}}
\toprule
\Th{Backbone} &
\Th{Mask} &
\makecell{Navtest\\PDMS} &
\makecell{HUGSIM\\HD} &
\makecell{AlpaSim\\Score} \\
\midrule
\multirow{4}{*}{DINOv2-B}
& Readout (ours)       & 91.0 & 45.7 & 93.4 \\
& No mask              & 91.0 & 46.4 & 93.4 \\
& Severed              & 89.4 & 38.0 & 93.2 \\
\midrule
\multirow{4}{*}{V-JEPA 2.1-L}
& Readout (ours)       & 91.0 & 47.4 & 94.6 \\
& No mask              & 91.1 & 46.3 & 94.9 \\
& Severed              & 89.9 & 41.6 & 94.2 \\
\bottomrule
\end{tabular}}
\label{tab:ablation_mask}
\vspace{-8pt}
\end{table}

\parag{Other design choices.}
We compare the default readout mask with unrestricted
scene-action attention (``No mask'') and a severed variant,
where future actions cannot attend to predicted future-scene
tokens (\autoref{tab:ablation_mask}).
Removing the readout mask has little effect, whereas severing
degrades planning, particularly on HUGSIM.
Action generation thus benefits from directly accessing the
predicted future scene, rather than using scene
forecasting solely as a training objective, as in
Fast-WAM~\citep{yuan2026fast} and UNIVERSE~\citep{liu2026universe}.
The latent dimension of the tokenizer has limited impact:
even a 64-dimensional latent (48$\times$ compression)
performs on par with the default (see
\hyperref[tab:ablation_dim]{Appendix Table~\ref*{tab:ablation_dim}}).

\subsection{Qualitative Results}
\label{sec:exp:qualitative_results}

Qualitative results show how the plans behave beyond the benchmark scores. We show closed-loop driving on HUGSIM and the scene regions that the plan depends on; examples for the other benchmarks are in \hyperref[sec:suppl:qualitative]{Appendix Sec.~\ref*{sec:suppl:qualitative}}.

\begin{figure*}[t]
  \centering
  \includegraphics[width=0.8\textwidth]{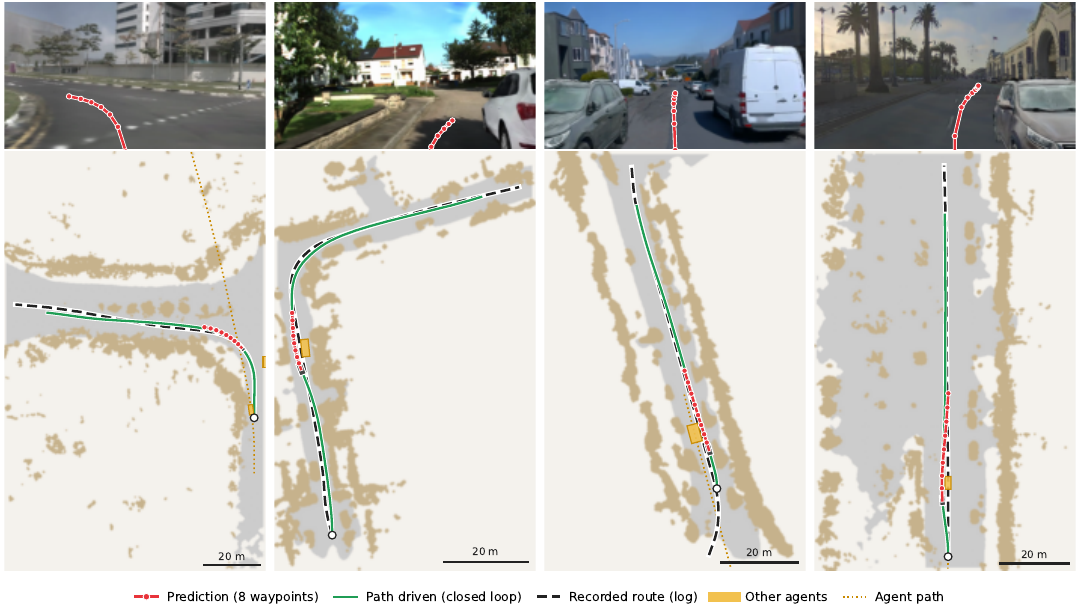}
  \caption{\textbf{Qualitative results on HUGSIM.} One hard closed-loop scenario from each source dataset (left to right: nuScenes, KITTI-360, Waymo, PandaSet). Top: rendered front camera at one step of the episode. Bottom: top-down view of the whole episode in the coordinates of its first frame (light grey: drivable surface, tan: buildings and vegetation, estimated from the scene geometry; the bar marks 20\,m). Red: the eight waypoints predicted by \oursplus at the step shown above; green: path the ego drives; dashed black: recorded route of the original log; yellow: other agents with their paths.}
  \label{fig:qual_hugsim}
\end{figure*}

\parag{Closed-loop driving on HUGSIM.}
\autoref{fig:qual_hugsim} shows one hard scenario from each of the four source datasets. Although none of them is seen in training, the closed-loop path follows the recorded route: it takes the left turn, follows the curved road, and keeps its lane on straight streets, passing the other agents without collision.

\begin{figure*}[t!]
  \centering
  \setlength{\tabcolsep}{1pt}
  \renewcommand{\arraystretch}{0.6}
  \begin{tabular}{@{}*{5}{p{0.196\textwidth}}@{}}
    \centering\small Left turn &
    \centering\small Right turn &
    \centering\small Straight (fast) &
    \centering\small Braking &
    \centering\arraybackslash\small Start from stop \\
    \includegraphics[width=\linewidth]{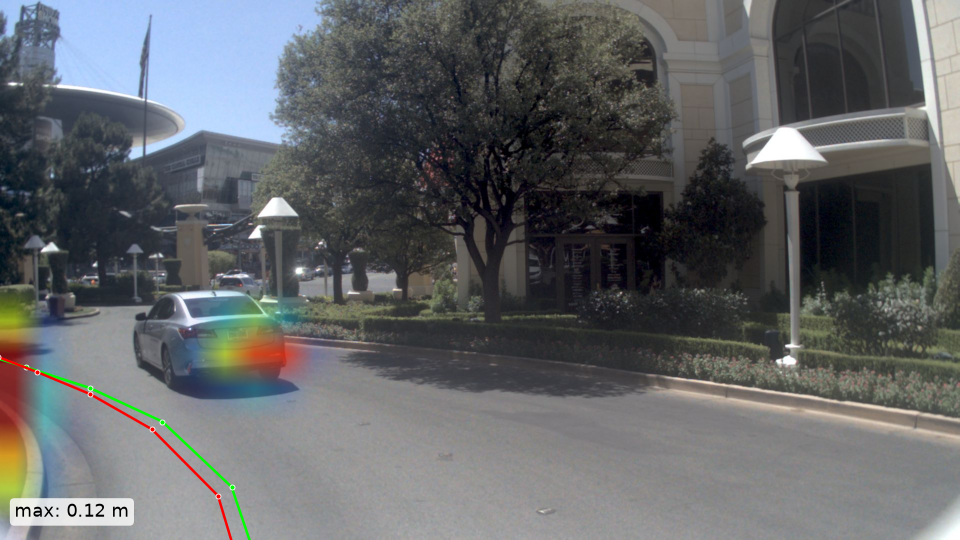} &
    \includegraphics[width=\linewidth]{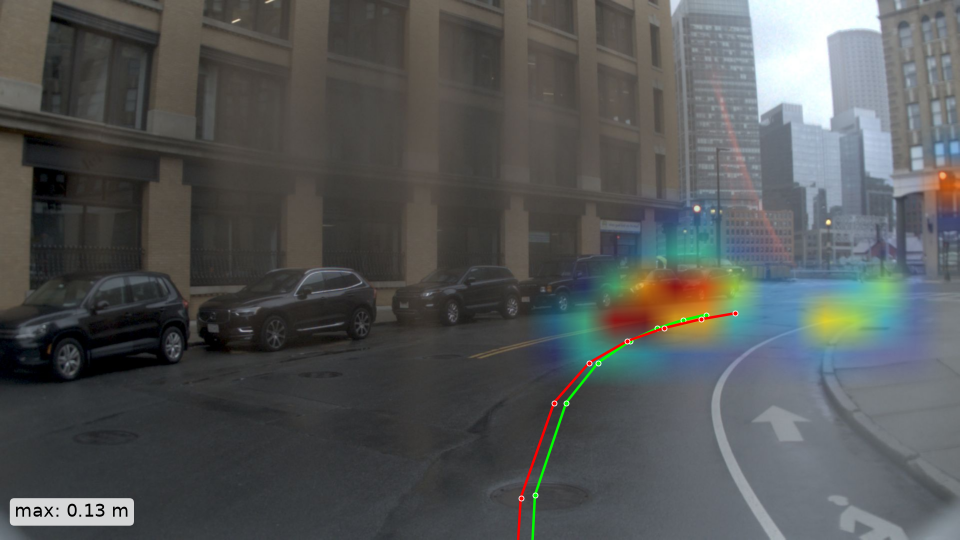} &
    \includegraphics[width=\linewidth]{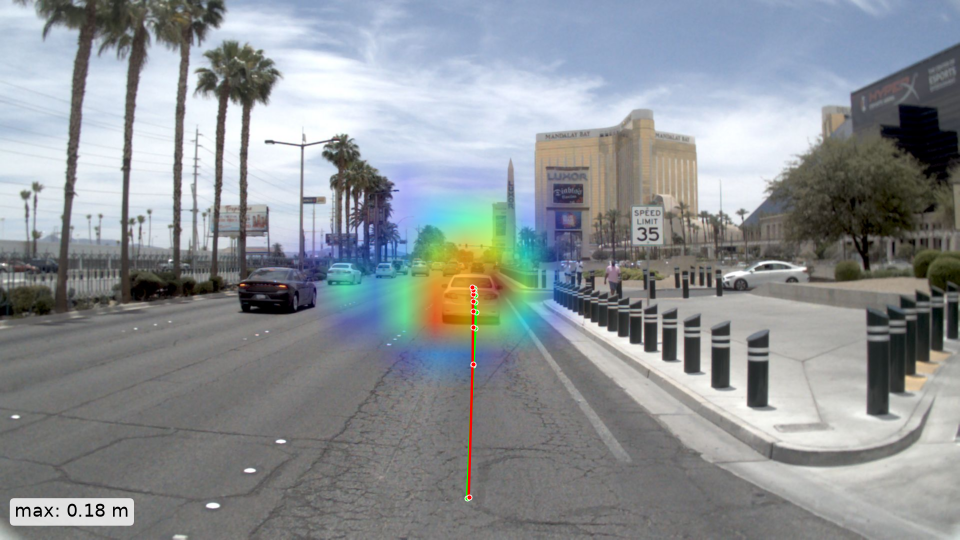} &
    \includegraphics[width=\linewidth]{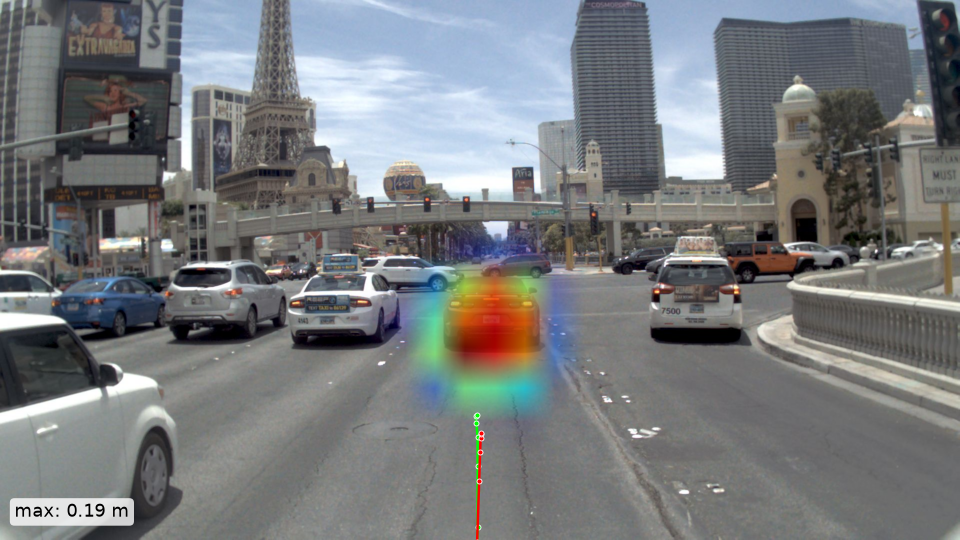} &
    \includegraphics[width=\linewidth]{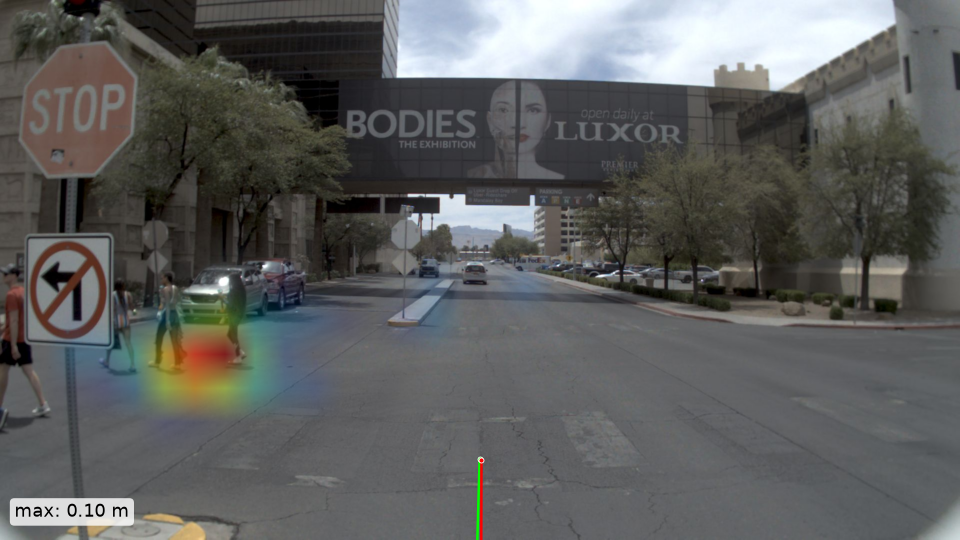} \\
    \includegraphics[width=\linewidth]{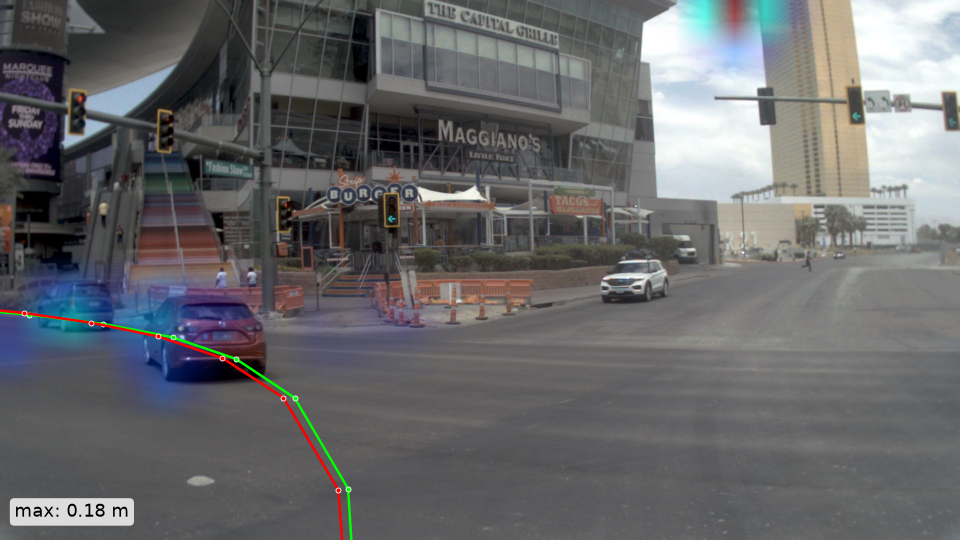} &
    \includegraphics[width=\linewidth]{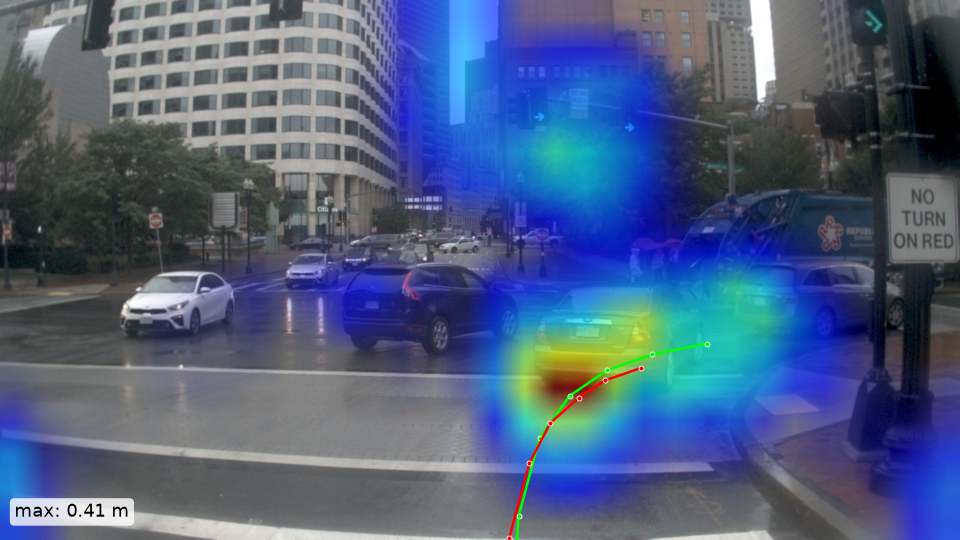} &
    \includegraphics[width=\linewidth]{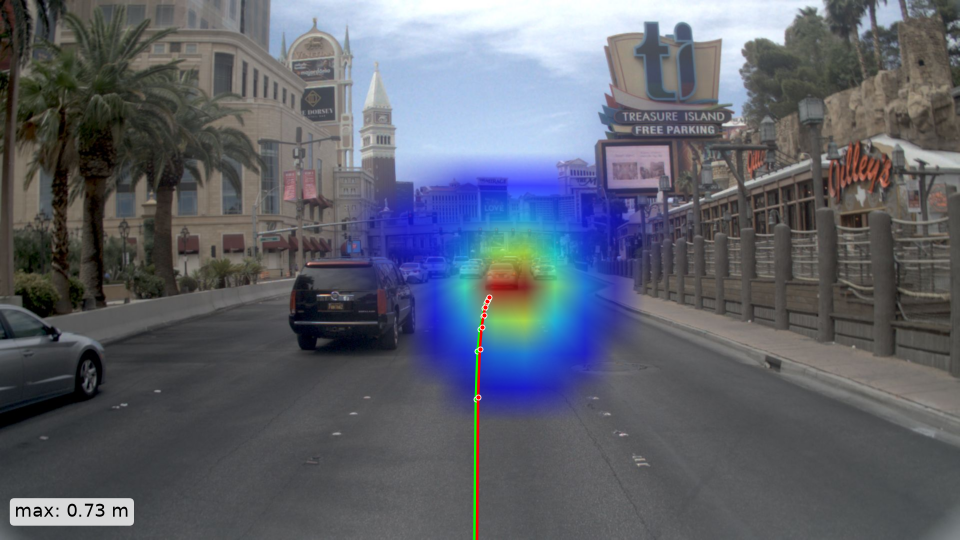} &
    \includegraphics[width=\linewidth]{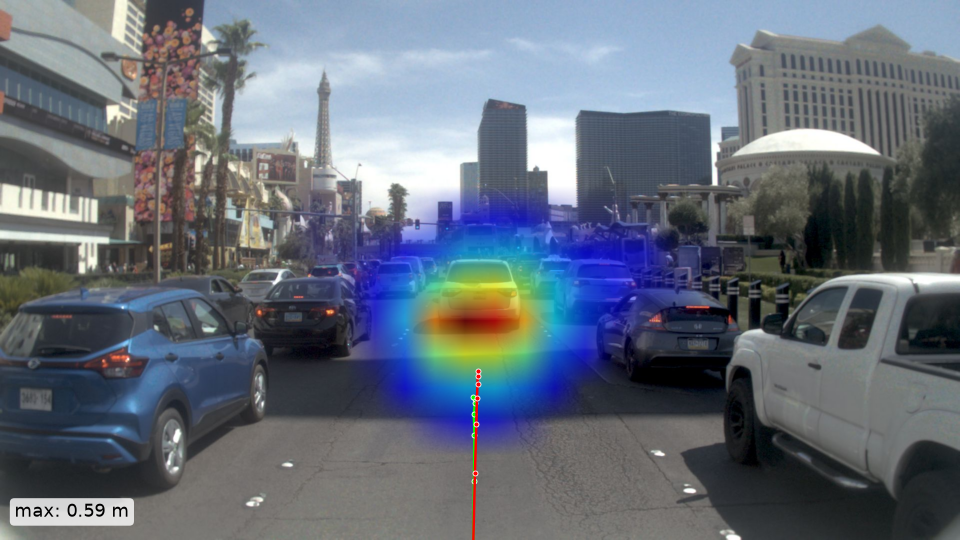} &
    \includegraphics[width=\linewidth]{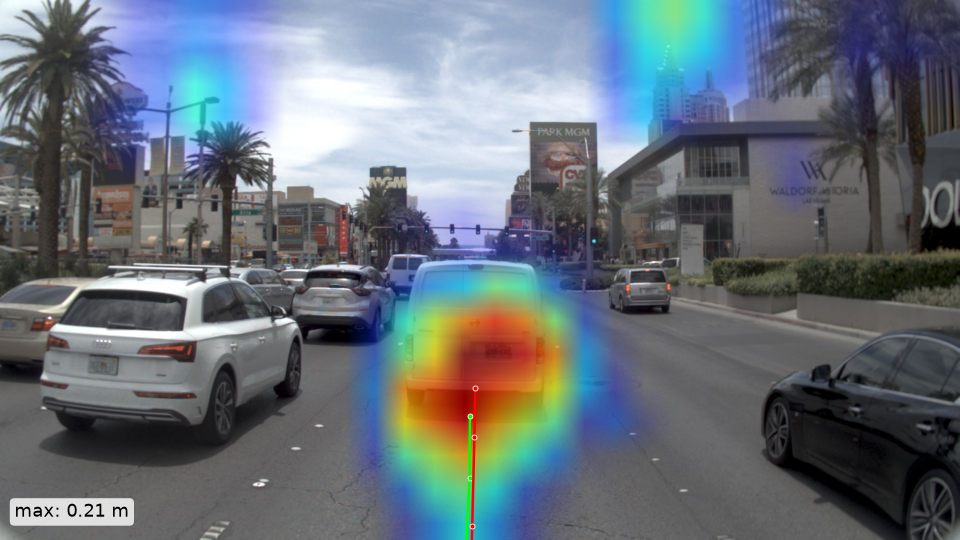} \\
  \end{tabular}
  \caption{\textbf{Which scene regions drive the plan?} \ours with V-JEPA 2.1, trained on navtrain.
We zero out sliding windows of $1 \times 1$, $2 \times 2$, and $4 \times 4$ latent patch tokens, where each
window spans the same positions in both context frames.
The effect of a window is the mean Euclidean displacement of the predicted waypoints, and each token shows the
average effect of the windows that contain it.
Displacements below 5\,cm are transparent, and the colour runs from 5\,cm (blue) to each panel's maximum (red),
which is printed in the panel. \textcolor{green!70!black}{Green}: human trajectory.
\textcolor{red}{Red}: predicted trajectory.}
  \label{fig:occlusion}
\end{figure*}

\parag{Which scene regions drive the plan?}
\autoref{fig:occlusion} shows plan-sensitivity maps for navtest scenes in five driving situations: each map shows how far the predicted trajectory moves when the latent tokens of a region are masked.
The maps are sparse and depend on the maneuver.
When braking, the plan depends mostly on the lead vehicle; when starting from a stop, on the road and vehicles ahead or on crossing pedestrians; during turns, on the exit road and the vehicles on it; and at high speed, on the road ahead.
The influential regions often lie along the predicted trajectory, as if the model checks the space it is about to enter.
The jointly learned latent space thus captures the scene elements that matter for driving, without any perception labels.

\section{Conclusion}
\label{sec:conclusion}

This paper introduces \ours, a world-action model that keeps a
general-purpose VFM frozen and learns the prediction space instead:
a compact latent space, shaped jointly by scene forecasting and
action supervision, in which a single transformer generates the
future scene latents and the ego actions in one forward pass.
With a single front camera and without perception labels or
planning-score supervision, \ours outperforms prior annotation-free
single-camera methods on navtest.
In closed loop, our models achieve the best results
among the compared methods on HUGSIM, the nuPlan track of AlpaSim,
and Odyssey (with and without route input); training on additional
driving data (\oursplus) improves performance further.
The ablations show that these gains come from learning the latent
space jointly with forecasting and planning, rather than from
adapting the backbone to driving.
Future work includes extending \ours to several cameras,
further exploring route conditioning,
and fine-tuning it in closed loop.
\paragraph{Acknowledgements.}

We thank Yuan Yin and Yihong Xu for their help and useful discussions on closed-loop benchmarks. This work has been partially supported by project MIS 5154714 of the National Recovery and Resilience Plan Greece 2.0 funded by the European Union under the NextGenerationEU Program. This work was partially supported by the European Union’s Horizon Europe research and innovation programme under grant agreement number 101214398 (ELLIOT). Also, this work was performed using EuroHPC resources (Project IDS e-dev-2026d01-061, e-aif-2026fl01-965 and EHPC-DEV-2026D07-155) and  HPC resources of IDRIS under the allocations AS011017163, AD011018152, and A0201016203 made by GENCI.

{
    \small
    \bibliographystyle{ieeenat_fullname}
    \bibliography{main}
}

\clearpage
\maketitlesupplementary

\begin{figure*}[b!]
  \centering
  \includegraphics[width=0.92\textwidth]{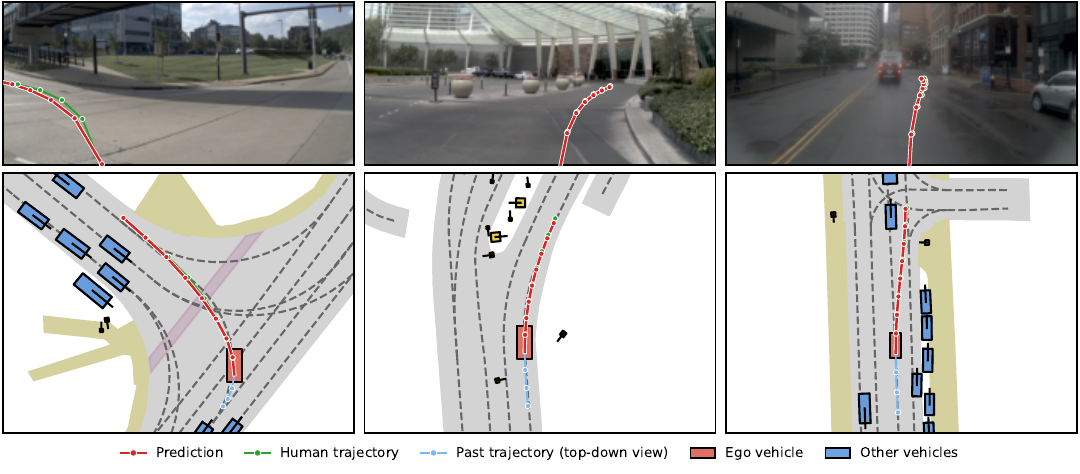}
  \caption{\textbf{Qualitative results on NAVSIM.} Three navtest scenes with the front camera (top) and the top-down view (bottom); from left to right: a left turn at an intersection, a right turn onto a curved driveway, and following a vehicle on a rainy street. Predictions of \oursplus with one step and one sample.}
  \label{fig:qual_navsim}
\end{figure*}

\begin{figure*}[t]
  \centering
  \includegraphics[width=0.79\textwidth]{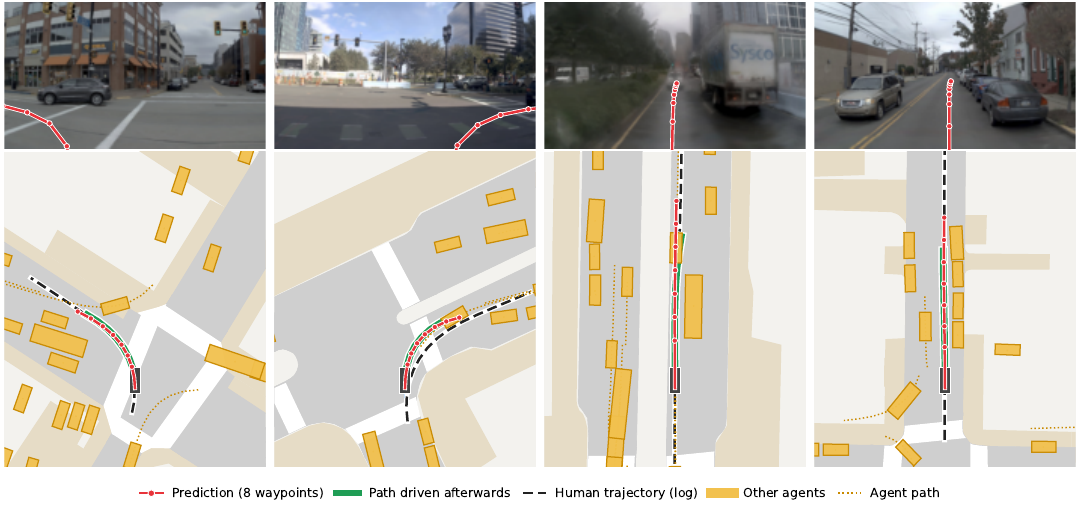}
  \caption{\textbf{Qualitative results on AlpaSim (nuPlan track).} Four rollouts (left to right: a left turn, a right turn, and two straight streets). Top: front camera at one planning step, with the eight predicted waypoints. Bottom: top-down view on the nuPlan map (light grey: drivable surface, tan: walkways, white: crosswalks). Red: the eight waypoints predicted by \oursplus; green: path driven afterwards; dashed black: human trajectory of the log; yellow: other agents with their paths (dotted).}
  \label{fig:qual_alpasim}
\end{figure*}

\etocsettagdepth{mtmain}{none}
\etocsettagdepth{mtappendix}{subsection}
\tableofcontents
\etocdepthtag.toc{mtappendix}

\section{Qualitative Results}
\label{sec:suppl:qualitative}

In \autoref{sec:suppl:qual:navsim}, \autoref{sec:suppl:qual:alpasim}, and \autoref{sec:suppl:qual:odyssey}, we show qualitative results on NAVSIM, the nuPlan track of AlpaSim, and Odyssey; the HUGSIM results are in the main paper.

\subsection{NAVSIM}
\label{sec:suppl:qual:navsim}

\autoref{fig:qual_navsim} shows three navtest scenes in first-person and top-down views. They are hard scenes, on which many weaker models of our ablations fail, and \oursplus handles all three: a left turn at an intersection, a right turn onto a curved driveway, and following a vehicle on a rainy street. In each, the predicted trajectory stays close to the human one.

\begin{figure*}[t]
  \centering
  \includegraphics[width=0.79\textwidth]{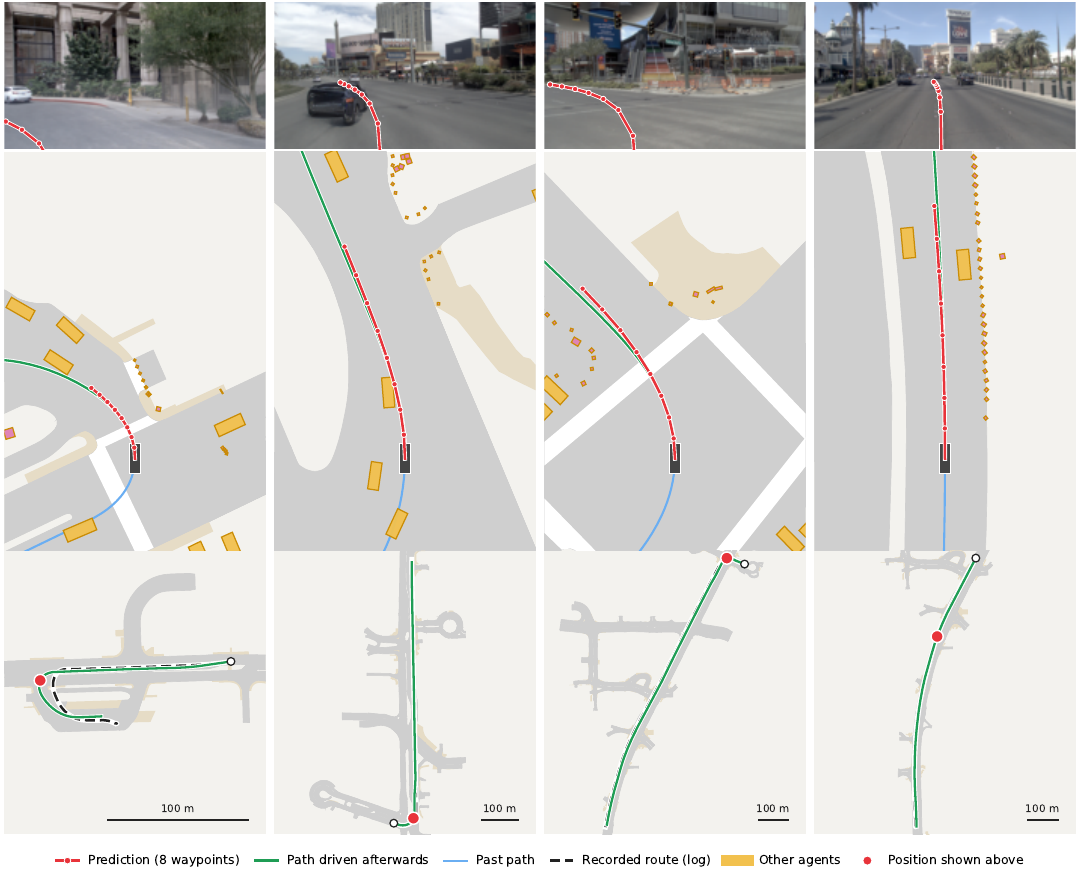}
  \caption{\textbf{Qualitative results on Odyssey.} Four non-reactive episodes. Top: front camera at one step, with the eight predicted waypoints. Middle: top-down view around the ego vehicle at this step, on the nuPlan map, with the other agents. Bottom: the whole route in a north-up view (the bar marks 100\,m); the red dot marks the position of the frame above, the white dot the start. Red: the eight waypoints predicted by \oursplus; green: path driven; dashed black: recorded route of the log; yellow: other agents.}
  \label{fig:qual_odyssey}
\end{figure*}

\subsection{AlpaSim (nuPlan Track)}
\label{sec:suppl:qual:alpasim}

\autoref{fig:qual_alpasim} shows four rollouts of the nuPlan track, which reconstruct logged navtest scenes and are about six seconds long. The first two are turns at busy intersections (a left turn in Pittsburgh and a right turn in Boston), and the other two are straight streets with parked and moving vehicles on both sides, one of them with a truck alongside the ego vehicle. All four rollouts reach the maximum scene score. The top-down views are drawn on the nuPlan map, to which the rollout is aligned through the pose of the scene in the log. In the turns, the prediction follows the human trajectory of the log through the intersection and crosses the paths of other vehicles without collision. In the straight scenes, the ego vehicle holds its lane precisely, passing close to parked and moving vehicles without collision. In all four, the path driven afterwards stays close to the prediction, since the controller executes the plan it receives.

\subsection{Odyssey}
\label{sec:suppl:qual:odyssey}

\autoref{fig:qual_odyssey} shows four successful non-reactive Odyssey episodes in Las Vegas, all completed by \oursplus with the maximum RouteDS. The model receives only the front camera and the driving command, not the route. The scenes are a left turn of about 170$^\circ$, two left turns of about 100$^\circ$, and a mostly straight stretch of the Strip with dense traffic. The frames shown are taken during the turn, or among many agents. The bottom row places each episode on the nuPlan map. The routes are between a few hundred metres and more than one kilometre long, and the path driven stays on the drivable surface. In the episodes with a long straight route, the path driven lies on the recorded route of the log. In the turn of the first episode, it deviates from the recorded route, but still completes the route.

\renewcommand{\dbltopfraction}{0.92} 
\setcounter{dbltopnumber}{4}

\section{Additional Results}
\label{sec:suppl:additional}

\begin{figure*}[t]
  \centering
\definecolor{bonA}{HTML}{86B6EF}
\definecolor{bonB}{HTML}{5598E7}
\definecolor{bonC}{HTML}{256ABF}
\definecolor{bonD}{HTML}{104281}
\definecolor{bongrid}{HTML}{DCDBD5}
\begin{tikzpicture}
\pgfplotsset{
  bonbase/.style={
    width=0.64\textwidth, height=4.0cm, ybar=9pt, bar width=8pt, scale only axis,
    axis x line*=bottom, axis y line*=left, tick align=outside,
    y axis line style={draw=none}, ytick style={draw=none}, ymajorgrids, xmajorgrids=false, major grid style={bongrid, line width=0.4pt},
    every axis plot/.append style={draw=none},
    tick label style={font=\footnotesize}, label style={font=\footnotesize},
    nodes near coords,
    every node near coord/.append style={rotate=45, anchor=south west, inner sep=0pt, xshift=-1pt, font=\fontsize{5}{6}\selectfont, /pgf/number format/fixed, /pgf/number format/precision=2, /pgf/number format/fixed zerofill},
  }}
\begin{axis}[bonbase,
  symbolic x coords={1,2,5,10}, xtick=data, xticklabels={$N{=}1$,$N{=}2$,$N{=}5$,$N{=}10$}, enlarge x limits=0.14,
  ymin=90, ymax=95, ytick={90,91,92,93,94}, ylabel={PDMS (navtest)}, title={Oracle best-of-$N$}, title style={font=\footnotesize, yshift=-3pt},
  legend style={draw=none, fill=none, at={(0.01,0.98)}, anchor=north west, legend columns=4, font=\footnotesize, /tikz/every even column/.append style={column sep=4pt}},
  legend image code/.code={\draw[fill=#1, draw=none] (0cm,-0.08cm) rectangle (0.25cm,0.1cm);}]
  \addplot[fill=bonA] coordinates {(1,91.26) (2,91.66) (5,92.05) (10,92.32)};
  \addplot[fill=bonB] coordinates {(1,90.94) (2,91.64) (5,92.28) (10,92.63)};
  \addplot[fill=bonC] coordinates {(1,90.55) (2,91.69) (5,92.71) (10,93.26)};
  \addplot[fill=bonD] coordinates {(1,90.26) (2,91.69) (5,92.95) (10,93.72)};
  \legend{1 step, 2 steps, 5 steps, 10 steps}
\end{axis}
\begin{axis}[bonbase, at={(0.745\textwidth,0)}, anchor=south west, width=0.14\textwidth,
  symbolic x coords={1,2,5,10}, xtick={1,2,5,10}, bar width=11pt, enlarge x limits=0.18, xlabel={Sampling steps},
  every node near coord/.style={rotate=0, anchor=south, inner sep=1.5pt, font=\fontsize{5.5}{6}\selectfont, /pgf/number format/fixed, /pgf/number format/precision=2, /pgf/number format/fixed zerofill},
  ymin=0, ymax=0.72, ytick={0,0.2,0.4,0.6}, ylabel={Pairwise FDE (m)}, title={Sample spread}, title style={font=\footnotesize, yshift=-3pt}]
  \addplot[fill=bonA, bar shift=0pt] coordinates {(1,0.149)};
  \addplot[fill=bonB, bar shift=0pt] coordinates {(2,0.282)};
  \addplot[fill=bonC, bar shift=0pt] coordinates {(5,0.489)};
  \addplot[fill=bonD, bar shift=0pt] coordinates {(10,0.609)};
\end{axis}
\end{tikzpicture}
  \caption{\textbf{Sampling steps and best-of-$N$.} Left: navtest PDMS of \oursplus for $1$, $2$, $5$, and $10$ sampling steps (colours) and $N$ samples, keeping per scene the highest-PDMS sample among the first $N$ of ten seeded runs (oracle selection; $N = 1$: the first run). Right: mean pairwise FDE at $4$\,s between the ten samples of a scene, averaged over the $12{,}146$ navtest scenes.}
  \label{fig:bestofn}
\end{figure*}
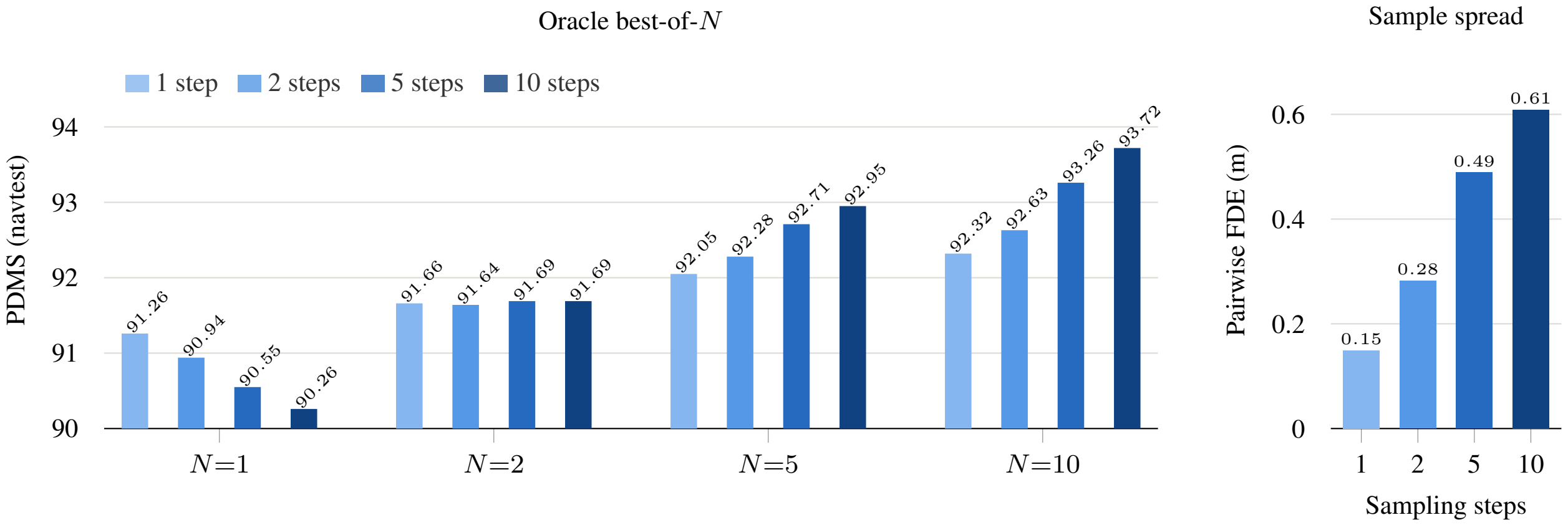

\begin{figure*}[t]
  \centering
  \includegraphics[width=\textwidth]{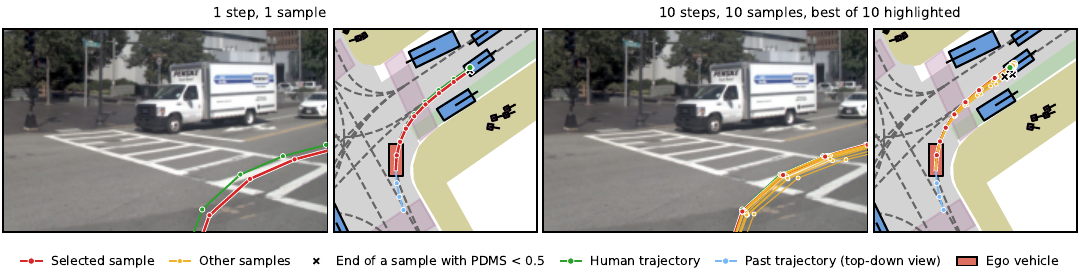}
  \caption{\textbf{One step vs.\ ten steps with best-of-$10$.} Right turn on navtest (front camera and top-down view). Left: \oursplus with one step and one sample. Right: ten samples with ten steps; the highest-PDMS sample is drawn thick. Samples redrawn for this figure.}
  \label{fig:bestofn_scene}
\end{figure*}

This section contains additional analyses and the complete results of all benchmarks. In \autoref{sec:suppl:steps}, we study the number of sampling steps and best-of-$N$ selection; in \autoref{sec:suppl:latency}, the inference time, memory, and compute; in \autoref{sec:suppl:probes}, the reconstruction and forecasting accuracy of the latent spaces; in \autoref{sec:suppl:latentdim}, the latent dimension of the tokenizer; in \autoref{sec:suppl:purepolicy}, a pure policy without future prediction; and \autoref{sec:suppl:full} reports the complete results.

\subsection{Sampling Steps and Best-of-$N$}
\label{sec:suppl:steps}

With flow matching, the number of sampling steps and of samples $N$ are free choices at inference; the main paper uses one of each. \autoref{fig:bestofn} varies both for \oursplus on navtest. 
For $N > 1$, we keep per scene the sample with the highest PDMS among the first $N$ of ten independently seeded runs. This selection uses the metric, so it is an oracle upper bound, not a deployable method.

With a single sample, one step gives the highest PDMS; more steps lower the PDMS but increase the spread between samples (\autoref{fig:bestofn}, right). 
This follows from the objective: at $t = 0$, the noisy input carries no information about the target, so the optimal one-step $x$-prediction is the conditional mean of future latents and actions given the context, and one-step inference acts as a regression to the expected plan. 
More steps move the samples away from this mean, trading average accuracy for diversity; the network only approximates the optimum, so even one-step samples vary slightly.
The oracle benefits from this spread, so with enough samples, more steps outperform one step. Even with ten steps, the samples are variations of one plan rather than distinct manoeuvres. \autoref{fig:bestofn_scene} shows a right turn where the one-step plan leaves the drivable area and the oracle picks a ten-step sample that follows the road. A learned scorer that selects among samples without the metric could exploit this diversity; we leave it to future work.

\begin{table*}[t]
\scriptsize
\centering
\setlength{\tabcolsep}{3pt}
\caption{\textbf{Inference time, memory, and compute} on one GH200 GPU at batch sizes $1$ and $32$. \ours uses the V-JEPA 2.1-L encoder. 
GPU ms: median GPU time per scene for batched inference (inputs on the GPU, CPU preprocessing excluded). Memory: peak GPU memory. FLOPs count matrix multiplications, convolutions, and attention, but not element-wise operations. Generative steps at inference, each method's setting for its best planning results: \ours $1$, WA-JEPA $4$, SimWAM $10$. Annot.: planning-score supervision ($\dagger$). Cams: number of input cameras, with the size of each image. Params include frozen encoders. DrivoR runs in fp32, as its released code does not support bf16; the others run in bf16.}
\begin{tabular}{l c c c r rr rr r}
\toprule
\multirow{2}{*}{\Th{Method}} & \multirow{2}{*}{Annot.} & \multirow{2}{*}{Cams} & \multirow{2}{*}{\makecell{Image\\size}} & \multirow{2}{*}{\makecell{Params\\(M) $\downarrow$}} & \multicolumn{2}{c}{GPU ms / scene $\downarrow$} & \multicolumn{2}{c}{Memory (GB) $\downarrow$} & \multirow{2}{*}{\makecell{TFLOP\\/ scene $\downarrow$}} \\
\cmidrule(lr){6-7} \cmidrule(lr){8-9}
& & & & & B{=}1 & B{=}32 & B{=}1 & B{=}32 & \\
\midrule
DrivoR~\citep{kirby2026driving} & $\dagger$ & 4 & 1148$\times$672 & 41 & 61.9 & 56.9 & 0.6 & 11.9 & 1.9 \\
SimWAM~\citep{zhao2026simwam} & & 1 & 384$\times$672 & 6725 & 467.9 & 30.3 & 13.9 & 18.7 & 4.9 \\
WA-JEPA~\citep{wang2026wa} & & 4 & 256$\times$512 & 788 & 782.4 & 690.4 & 3.7 & 20.7 & 21.6 \\
\rowcolor{baselinecolor} \ours & & 1 & 256$\times$512 & 707 & 81.7 & 19.5 & 3.7 & 8.2 & 2.5 \\
\bottomrule
\end{tabular}
\label{tab:latency}
\end{table*}

\subsection{Inference Time, Memory, and Compute}
\label{sec:suppl:latency}

We compare \ours with three representative planners: WA-JEPA~\citep{wang2026wa}, a latent world-action model; SimWAM~\citep{zhao2026simwam}, a VAE-based world-action model that, like Fast-WAM, does not predict future frames at test time; and DrivoR~\citep{kirby2026driving}, a compact end-to-end planner trained with planning-score supervision. We time the released planners as is (\autoref{tab:latency}). \ours is the fastest world-action model, about $10\times$ and $6\times$ faster than WA-JEPA and SimWAM at batch size $1$. DrivoR is faster at batch size $1$ ($61.9$ vs.\ $81.7$\,ms): it has far fewer parameters but processes four high-resolution images, so its compute per scene is similar ($1.9$ vs.\ $2.5$ TFLOP). At batch size $32$, \ours is the fastest overall and uses the least memory, although DrivoR runs in fp32, as its released code does not support bf16, and may gain from it.

\subsection{Reconstruction and Forecasting in the Latent Spaces}
\label{sec:suppl:probes}

\autoref{tab:supp_latent_probes} measures how well each latent space of \autoref{tab:ablation_repr} reconstructs and forecasts the VFM features. All learned spaces forecast far better than copying the last context step. The Recon.-only tokenizer reconstructs best but forecasts worst, even below raw features. Training the tokenizer with the scene loss (Scene-only tok.\ and joint training) makes the space much more predictable, at a small cost in reconstruction: for forecasting, predictability thus matters more than reconstruction fidelity. For planning, however, predictability is not sufficient: Scene-only tok.\ forecasts almost as well as joint training, yet plans worse than both joint training and Recon.-only (\autoref{tab:ablation_repr}). Together with the large drop without the scene loss (\autoref{tab:ablation_repr}, \autoref{tab:pure_policy}), this suggests a single picture: forecasting is necessary but not sufficient, and action gradients add the planning-relevant information that forecasting alone misses.

\begin{table}[t]
\centering
\caption{\textbf{Reconstruction and forecasting in the latent spaces of \autoref{tab:ablation_repr}} (single runs, ablation configuration). Measured on 3,000 random scenes of the NAVSIM validation logs, in the per-channel standardized VFM feature space. Recon.: cosine similarity and mean squared error between the VFM features of the context steps and their tokenizer reconstruction. Forecast: cosine similarity between the decoded future latents, predicted in one forward pass, and the VFM features of the true future frames, at $+1$, $+2$, and $+4$\,s and averaged over all future steps ($8$ steps at $0.5$\,s for DINOv2-B, $4$ steps at $1$\,s for V-JEPA 2.1-L). Copy last context step: the last context features used as the forecast for every future step. Raw features have no tokenizer, and the model without scene loss does not forecast. Best value per backbone in bold.}
\label{tab:supp_latent_probes}
\setlength{\tabcolsep}{3pt}
\resizebox{\columnwidth}{!}{%
\begin{tabular}{llcccccc}
\toprule
& & \multicolumn{2}{c}{Recon.} & \multicolumn{4}{c}{Forecast cosine $\uparrow$} \\
\cmidrule(lr){3-4}\cmidrule(lr){5-8}
Backbone & Representation & Cos.\,$\uparrow$ & MSE\,$\downarrow$ & $+1$\,s & $+2$\,s & $+4$\,s & Mean \\
\midrule
\multirow{6}{*}{DINOv2-B}
 & Copy last context step & -- & -- & 0.442 & 0.367 & 0.310 & 0.380 \\
 & Raw (4 layers) & -- & -- & 0.679 & 0.621 & 0.563 & 0.625 \\
 & Recon.-only & \textbf{0.933} & \textbf{0.141} & 0.613 & 0.524 & 0.430 & 0.529 \\
 & Scene-only tok. & 0.926 & 0.155 & 0.703 & 0.638 & 0.576 & 0.643 \\
 & No scene loss & 0.928 & 0.151 & -- & -- & -- & -- \\
 & Joint training (ours) & 0.924 & 0.159 & \textbf{0.712} & \textbf{0.650} & \textbf{0.589} & \textbf{0.655} \\
\midrule
\multirow{5}{*}{V-JEPA 2.1-L}
 & Copy last context step & -- & -- & 0.394 & 0.313 & 0.253 & 0.309 \\
 & Raw (4 layers) & -- & -- & 0.672 & 0.602 & 0.530 & 0.591 \\
 & Recon.-only & \textbf{0.945} & \textbf{0.107} & 0.639 & 0.541 & 0.438 & 0.525 \\
 & Scene-only tok. & 0.939 & 0.118 & 0.696 & 0.619 & 0.546 & 0.609 \\
 & Joint training (ours) & 0.937 & 0.121 & \textbf{0.703} & \textbf{0.630} & \textbf{0.558} & \textbf{0.620} \\
\bottomrule
\end{tabular}}
\end{table}

\paragraph{Frozen tokenizer comparison.}
In this controlled ablation, we freeze either the jointly trained or the
scene-only V-JEPA 2.1-L tokenizer and train a new world-action predictor
from scratch under the same protocol. The joint tokenizer yields
90.6 vs.\ 90.1 navtest PDMS, 41.6 vs.\ 39.1 HUGSIM HD-Score, and
94.4 vs.\ 92.4 AlpaSim nuPlan scene score. The gains persist after predictor retraining, indicating that joint
scene--action training yields a tokenizer better suited to planning.

\subsection{Latent Dimension Ablation}
\label{sec:suppl:latentdim}
\begin{table}[t]
\scriptsize
\centering
\setlength{\tabcolsep}{2pt}
\caption{\textbf{Latent dimension.}
Effect of the tokenizer bottleneck dimension
using frozen DINOv2-B features.
We report navtest PDMS, HUGSIM HD-Score,
and AlpaSim scene score.}
\begin{tabular}{l C{1.0cm} C{1.0cm} C{1.1cm}}
\toprule
\Th{Latent dim} &
\makecell{Navtest\\PDMS} &
\makecell{HUGSIM\\HD} &
\makecell{AlpaSim\\Score} \\
\midrule
64 & 91.4 & 45.7 & 93.6 \\
\rowcolor{baselinecolor}
256 (default) & 91.0 & 45.7 & 93.4 \\
512 & 90.8 & 45.7 & 92.5 \\
\bottomrule
\end{tabular}
\label{tab:ablation_dim}
\end{table}

We vary the tokenizer's latent dimension from $64$ to $512$ with DINOv2-B (\autoref{tab:ablation_dim}; single runs of the ablation configuration). Planning remains relatively stable across this range: even a $64$-dimensional latent, compressing the DINOv2-B features by $48\times$, performs on par with the default of $256$ (the HUGSIM HD-Scores differ by less than $0.05$ and coincide after rounding). Since the differences are small, we keep $256$ for all experiments.

\subsection{Pure Policy without Future Prediction}
\label{sec:suppl:purepolicy}

The No scene loss ablation of \autoref{tab:ablation_repr} keeps the future scene tokens and lets the future actions attend to them, but removes the latent flow-matching loss and the reconstruction of the predicted future; only the action loss and the reconstruction of the context remain. Since these unsupervised tokens could themselves disturb the actions, we also train a pure policy with the same losses, in which the future patch tokens are masked so that they influence no other token: the model plans from the context only. Both use DINOv2-B and the ablation configuration of \autoref{tab:ablation_repr}. The pure policy performs similarly to No scene loss (\autoref{tab:pure_policy}; $29.3$ vs.\ $29.2$ HUGSIM HD-Score) and remains far below joint training ($45.7$), confirming that future-scene prediction is central to the planning performance of \ours.

\begin{table}[t]
\scriptsize
\centering
\setlength{\tabcolsep}{2pt}
\caption{\textbf{Pure policy.} Frozen DINOv2-B features with the tokenizer; single runs of the ablation configuration of \autoref{tab:ablation_repr}. No scene loss: the future scene tokens are kept and read by the future actions, but receive no loss. Pure policy: the same losses, with the future scene tokens masked so that they influence no other token; the model plans from the context only. We report navtest PDMS, HUGSIM HD-Score, and AlpaSim scene score.}
\resizebox{\ifdim\width>\columnwidth\columnwidth\else\width\fi}{!}{%
\begin{tabular}{ll C{1.0cm} C{1.0cm} C{1.1cm}}
\toprule
\Th{Backbone} &
\Th{Representation / Training} &
\makecell{Navtest\\PDMS} &
\makecell{HUGSIM\\HD} &
\makecell{AlpaSim\\Score} \\
\midrule
\multicolumn{5}{c}{\textit{With tokenizer (4 layers)}} \\
\multirow{3}{*}{DINOv2-B}
& No scene loss & 87.8 & 29.2 & 87.7 \\
& Pure policy & 87.2 & 29.3 & 86.5 \\
\rowcolor{baselinecolor} & Joint training (ours) & 91.0 & 45.7 & 93.4 \\
\bottomrule
\end{tabular}}
\label{tab:pure_policy}
\end{table}

\subsection{Full Results}
\label{sec:suppl:full}

This section reports the complete results of all benchmarks: NAVSIM v1, v2, and navhard (\autoref{sec:suppl:full:navsim}), HUGSIM with three aggregation rules (\autoref{sec:suppl:full:hugsim}), AlpaSim on the nuPlan and Physical AI tracks (\autoref{sec:suppl:full:alpasim}), and Odyssey (\autoref{sec:suppl:full:odyssey}). The protocols and metrics are in \autoref{sec:suppl:bench}.


\subsubsection{NAVSIM}
\label{sec:suppl:full:navsim}

The main paper reports the PDMS on navtest~(v1), the EPDMS on navtest~(v2), and the two-stage EPDMS on navhard in \autoref{tab:navsim}. \autoref{tab:navtest_v1} gives the PDMS and its sub-scores of all methods on navtest~(v1), \autoref{tab:navtest_v2_full} the sub-scores on navtest~(v2), and \autoref{tab:navhard} the sub-scores of both stages on navhard. 

\begin{table*}[t]
\scriptsize
\centering
\setlength{\tabcolsep}{4pt}
\caption{\textbf{Comparison on NAVSIM v1 (navtest, PDMS).} Annot.: perception labels (\cmark) or planning-score supervision ($\dagger$). Input: cameras and LiDAR (L). Gray rows: methods that use annotations or several cameras. \ours: mean $\pm$ sample std over three training seeds; \oursplus{} (\cref{sec:setup}): single training run. Prior results are from the original papers and~\citep{xu2026eponav2}; $^\S$: from py123d\_garage~\citep{dauner2026123d}, mean $\pm$ std over three training seeds. Best among annotation-free single-camera methods in bold. `-' denotes a value that the method does not report.}
\begin{tabular}{l c l C{1.0cm} C{1.0cm} C{1.0cm} C{1.0cm} C{0.9cm} C{1.1cm}}
\toprule
\Th{Method} & \Th{Annot.} & \Th{Input} & NC & DAC & EP & TTC & C & PDMS \\
\midrule
\multicolumn{9}{l}{\textit{Methods that use annotations}} \\
\rowcolor{othercolor} TransFuser-K1$^\S$ & \cmark & 1xCam & 98.3 & 96.6 & 81.2 & 95.2 & 100 & 87.9 \\
\rowcolor{othercolor} TransFuser~\citep{Chitta_2023} & \cmark & 3xCam + L & 97.7 & 92.8 & 79.2 & 92.8 & 100 & 84.0 \\
\rowcolor{othercolor} DiffusionDrive~\citep{Liao_2025} & \cmark & 3xCam + L & 98.2 & 96.2 & 82.2 & 94.7 & 100 & 88.1 \\
\rowcolor{othercolor} DriveVLA-W0 (Anchor)~\citep{li2026drivevla} & \cmark & 1xCam & 98.7 & 99.1 & 83.3 & 95.3 & 99.3 & 90.2 \\
\rowcolor{othercolor} ReCogDrive~\citep{xiong2026recogdrive} & \cmark & 3xCam & 97.9 & 97.3 & 87.3 & 94.9 & 100 & 90.8 \\
\rowcolor{othercolor} Drive-JEPA (ResNet34)~\citep{wang2026drivejepa} & $\dagger$ & 1xCam & 98.2 & 98.0 & 88.8 & 94.2 & 99.9 & 91.5 \\
\rowcolor{othercolor} SimWAM + RL~\citep{zhao2026simwam} & $\dagger$ & 1xCam & 98.5 & 99.1 & 86.5 & 96.1 & 99.8 & 91.9 \\
\rowcolor{othercolor} DrivoR~\citep{kirby2026driving} & $\dagger$ & 4xCam & 98.9 & 98.3 & 89.1 & 96.2 & 100 & 93.1 \\
\rowcolor{othercolor} Drive-JEPA (ViT-L)~\citep{wang2026drivejepa} & $\dagger$ & 1xCam & 99.1 & 98.2 & 91.4 & 96.2 & 99.9 & 93.7 \\
\rowcolor{othercolor} RAP~\citep{feng2026rap} & \cmark & 4xCam & 99.1 & 98.9 & 90.3 & 96.7 & 100 & 93.8 \\
\midrule
\multicolumn{9}{l}{\textit{Annotation-free methods with several cameras}} \\
\rowcolor{othercolor} World4Drive~\citep{zheng2025world4drive} &  & 3xCam & 97.4 & 94.3 & 79.9 & 92.8 & 100 & 85.1 \\
\rowcolor{othercolor} WA-JEPA~\citep{wang2026wa} &  & 4xCam & 99.5 & 98.3 & 85.0 & 97.7 & 100 & 91.8 \\
\midrule
\multicolumn{9}{l}{\textit{Annotation-free single-camera methods}} \\
DrivingGPT~\citep{chen2025drivinggpt} &  & 1xCam & 98.9 & 90.7 & 79.7 & 94.9 & 95.6 & 82.4 \\
Epona~\citep{Zhang_2025} &  & 1xCam & 97.9 & 95.1 & 80.4 & 93.8 & 99.9 & 86.2 \\
DriveVLA-W0 (Flow)~\citep{li2026drivevla} &  & 1xCam & 98.4 & 95.3 & 80.9 & 95.2 & \textbf{100} & 87.2 \\
PWM~\citep{zhao2025pwm} &  & 1xCam & 98.6 & 95.9 & 81.8 & 95.4 & \textbf{100} & 88.1 \\
DriveVLA-W0 (Query)~\citep{li2026drivevla} &  & 1xCam & 98.7 & 96.2 & 82.2 & 95.5 & \textbf{100} & 88.4 \\
Drive-JEPA (perception-free)~\citep{wang2026drivejepa} &  & 1xCam & 98.7 & 96.2 & 82.9 & 95.5 & \textbf{100} & 89.0 \\
DriveLaW~\citep{xia2026drivelaw} &  & 1xCam & 99.0 & 97.1 & 81.3 & 96.7 & \textbf{100} & 89.1 \\
DriveWAM~\citep{shi2026drivewam} &  & 1xCam & 98.3 & 98.1 & 84.3 & 95.2 & \textbf{100} & 90.1 \\
SimWAM~\citep{zhao2026simwam} &  & 1xCam & 98.6 & 98.0 & 84.0 & 95.8 & - & 90.3 \\
ReWorld~\citep{xia2026reworld} &  & 1xCam & 99.1 & \textbf{98.2} & 82.0 & \textbf{97.7} & 99.8 & 90.4 \\
EponaV2~\citep{xu2026eponav2} &  & 1xCam & 98.6 & 97.9 & \textbf{84.8} & 95.7 & \textbf{100} & 90.4 \\
SUV~\citep{yuan2026suv} &  & 1xCam & 99.1 & 97.8 & 84.6 & 96.7 & \textbf{100} & 90.8 \\
UNIVERSE~\citep{liu2026universe} &  & 1xCam & - & - & - & - & - & 91.0 \\
\rowcolor{baselinecolor} \ours (DINOv2-B) &  & 1xCam & 99.2$\pm$0.1 & 98.0$\pm$0.1 & 84.4$\pm$0.2 & 97.2$\pm$0.1 & \textbf{100} & 91.1$\pm$0.1 \\

\rowcolor{baselinecolor} \ours (V-JEPA 2.1-L) &  & 1xCam & \textbf{99.3$\pm$0.0} & 98.0$\pm$0.1 & 84.6$\pm$0.2 & 97.0$\pm$0.1 & \textbf{100} & 91.1$\pm$0.1 \\
\rowcolor{baselinecolor} \oursplus (V-JEPA 2.1-L) &  & 1xCam & \textbf{99.3} & 98.1 & 84.6 & 97.4 & \textbf{100} & \textbf{91.3} \\

\bottomrule
\end{tabular}
\label{tab:navtest_v1}
\end{table*}

\begin{table*}[t]
\scriptsize
\centering
\setlength{\tabcolsep}{3pt}
\caption{\textbf{NAVSIM v2 (navtest): sub-scores.} Sub-scores and EPDMS of the methods in \autoref{tab:navsim}. Annot., gray rows, and bold as in \autoref{tab:navsim}. \ours: mean $\pm$ sample std over three training seeds; \oursplus{}: single training run.}
\begin{tabular}{l c C{1.0cm} C{1.0cm} C{1.0cm} C{1.0cm} C{1.0cm} C{1.0cm} C{1.0cm} C{1.0cm} C{1.0cm} C{1.1cm}}
\toprule
\Th{Method} & \Th{Annot.} & NC & DAC & DDC & TLC & EP & TTC & LK & HC & EC & EPDMS \\
\midrule
\multicolumn{12}{l}{\textit{Methods that use annotations}} \\
\rowcolor{othercolor} TransFuser~\citep{Chitta_2023} & \cmark & 96.9 & 89.9 & 97.8 & 99.7 & 87.1 & 95.4 & 92.7 & 98.3 & 87.2 & 84.0 \\
\rowcolor{othercolor} Drive-JEPA (ResNet34)~\citep{wang2026drivejepa} & $\dagger$ & 98.8 & 97.4 & 99.0 & 99.8 & 83.5 & 98.0 & 96.2 & 98.1 & 85.6 & 85.4 \\
\rowcolor{othercolor} Drive-JEPA (ViT-L)~\citep{wang2026drivejepa} & $\dagger$ & 98.4 & 98.6 & 99.1 & 99.8 & 88.4 & 97.8 & 97.6 & 97.9 & 84.8 & 87.8 \\
\rowcolor{othercolor} DiffusionDrive~\citep{Liao_2025} & \cmark & 98.2 & 96.2 & 99.5 & 99.8 & 87.4 & 97.3 & 96.9 & 98.4 & 87.7 & 88.2 \\
\midrule
\multicolumn{12}{l}{\textit{Annotation-free methods with several cameras}} \\
\rowcolor{othercolor} WA-JEPA~\citep{wang2026wa} (4xCam) &  & 99.4 & 98.2 & 99.7 & 99.9 & 87.8 & 98.9 & 98.3 & 98.3 & 88.1 & 91.7 \\
\midrule
\multicolumn{12}{l}{\textit{Annotation-free single-camera methods}} \\
DriveVLA-W0~\citep{li2026drivevla} & & 98.4 & 95.2 & 99.4 & \textbf{99.9} & 86.6 & 97.9 & 97.8 & 98.3 & 82.7 & 86.9 \\
PWM~\citep{zhao2025pwm} & & 98.8 & 95.9 & 99.4 & \textbf{99.9} & 86.4 & 98.4 & 97.6 & 98.3 & 85.3 & 88.2 \\
DriveLaW~\citep{xia2026drivelaw} & & 98.7 & 96.9 & 99.6 & 99.8 & 87.5 & 98.3 & 97.6 & \textbf{98.4} & 77.4 & 88.6 \\
EponaV2~\citep{xu2026eponav2} & & 98.5 & 97.4 & 99.5 & \textbf{99.9} & \textbf{87.9} & 98.1 & 97.7 & 98.2 & 77.4 & 88.9 \\
SimWAM~\citep{zhao2026simwam} & & 98.6 & 98.0 & \textbf{99.7} & \textbf{99.9} & 87.5 & 98.4 & 97.9 & 98.3 & 84.4 & 90.2 \\
SUV~\citep{yuan2026suv} & & 99.1 & 97.8 & \textbf{99.7} & 99.8 & 87.8 & 98.7 & 98.1 & \textbf{98.4} & 88.3 & 91.0 \\

\rowcolor{baselinecolor} \ours (DINOv2-B) & & 99.2$\pm$0.0 & 98.0$\pm$0.1 & \textbf{99.7$\pm$0.0} & \textbf{99.9$\pm$0.0} & 87.2$\pm$0.1 & 98.9$\pm$0.1 & 98.2$\pm$0.0 & \textbf{98.4$\pm$0.0} & \textbf{88.8$\pm$0.1} & 91.3$\pm$0.1 \\

\rowcolor{baselinecolor} \ours (V-JEPA 2.1-L) & & 99.2$\pm$0.0 & \textbf{98.1$\pm$0.1} & \textbf{99.7$\pm$0.0} & \textbf{99.9$\pm$0.0} & 87.4$\pm$0.2 & 98.9$\pm$0.0 & 98.3$\pm$0.0 & \textbf{98.4$\pm$0.0} & 88.4$\pm$0.1 & 91.3$\pm$0.1 \\
\rowcolor{baselinecolor} \oursplus (V-JEPA 2.1-L) & & \textbf{99.3} & \textbf{98.1} & \textbf{99.7} & \textbf{99.9} & 87.2 & \textbf{99.0} & \textbf{98.4} & 98.3 & 88.6 & \textbf{91.4} \\

\bottomrule
\end{tabular}
\label{tab:navtest_v2_full}
\end{table*}

\begin{table*}[t]
\scriptsize
\centering
\setlength{\tabcolsep}{3pt}
\caption{\textbf{NAVSIM v2 (navhard): sub-scores of both stages.} Sub-scores of stage 1 and 2 and the combined EPDMS of the methods in \autoref{tab:navsim}. Annot., gray rows, and bold as in \autoref{tab:navsim}. \ours: mean $\pm$ sample std over three training seeds, each seed first averaged over three evaluation repeats; \oursplus{}: single training run, std over three evaluation repeats. $^\ddagger$: reproduced with the released checkpoint under our protocol (mean $\pm$ std over three sampling seeds). $^\S$: from py123d\_garage~\citep{dauner2026123d}, mean $\pm$ std over three training seeds.}
\begin{tabular}{l c c C{0.8cm} C{0.8cm} C{0.8cm} C{0.8cm} C{0.8cm} C{0.8cm} C{0.8cm} C{0.8cm} C{0.8cm} C{1.3cm}}
\toprule
\Th{Method} & \Th{Annot.} & \Th{Stage} & NC & DAC & DDC & TLC & EP & TTC & LK & HC & EC & EPDMS \\
\midrule
\multicolumn{13}{l}{\textit{Methods that use annotations}} \\
\rowcolor{othercolor} & & 1 & 97.2 & 90.7 & 98.3 & 99.6 & 83.1 & 96.3 & 96.6 & 97.6 & 72.7 & \\
\rowcolor{othercolor} \multirow{-2}{*}{TransFuser-K1$^\S$} & \multirow{-2}{*}{\cmark} & 2 & 82.6 & 77.7 & 87.4 & 98.4 & 86.9 & 78.8 & 49.3 & 96.5 & 58.7 & \multirow{-2}{*}{34.9$\pm$0.4} \\
\addlinespace[2pt]
\rowcolor{othercolor} & & 1 & 96.2 & 79.6 & 99.1 & 99.6 & 84.1 & 95.1 & 94.2 & 97.6 & 79.1 & \\
\rowcolor{othercolor} \multirow{-2}{*}{LTF~\citep{Chitta_2023}} & \multirow{-2}{*}{\cmark} & 2 & 77.8 & 70.2 & 84.3 & 98.1 & 85.1 & 75.7 & 45.4 & 95.7 & 76.0 & \multirow{-2}{*}{25.1} \\
\addlinespace[2pt]
\rowcolor{othercolor} & & 1 & 96.6 & 86.7 & 99.2 & 99.6 & 84.5 & 95.1 & 94.4 & 97.8 & 76.4 & \\
\rowcolor{othercolor} \multirow{-2}{*}{LTFv6~\citep{nguyen2026lead}} & \multirow{-2}{*}{\cmark} & 2 & 79.9 & 75.6 & 86.3 & 97.9 & 89.6 & 76.1 & 50.1 & 95.2 & 66.7 & \multirow{-2}{*}{31.9} \\
\addlinespace[2pt]
\rowcolor{othercolor} & & 1 & 97.1 & 94.4 & 98.8 & 99.8 & 83.9 & 96.9 & 94.7 & 96.4 & 66.2 & \\
\rowcolor{othercolor} \multirow{-2}{*}{RAP~\citep{feng2026rap}} & \multirow{-2}{*}{\cmark} & 2 & 83.2 & 83.9 & 87.4 & 98.0 & 86.9 & 80.4 & 52.3 & 95.2 & 52.4 & \multirow{-2}{*}{36.9} \\
\addlinespace[2pt]
\rowcolor{othercolor} & & 1 & 98.8 & 95.1 & 98.9 & 100 & 72.6 & 98.7 & 94.0 & 97.6 & 73.3 & \\
\rowcolor{othercolor} \multirow{-2}{*}{DrivoR~\citep{kirby2026driving}} & \multirow{-2}{*}{$\dagger$} & 2 & 90.2 & 88.4 & 91.9 & 98.6 & 70.0 & 88.0 & 50.1 & 98.5 & 76.2 & \multirow{-2}{*}{48.3} \\
\midrule
\multicolumn{13}{l}{\textit{Annotation-free methods with several cameras}} \\
\rowcolor{othercolor} & & 1 & 97.9 & 92.4 & 99.6 & 99.6 & 84.1 & 97.3 & 98.6 & 97.8 & 80.4 & \\
\rowcolor{othercolor} \multirow{-2}{*}{WA-JEPA~\citep{wang2026wa}$^\ddagger$ (4xCam)} & \multirow{-2}{*}{} & 2 & 84.5 & 76.4 & 84.6 & 98.4 & 85.6 & 80.8 & 48.3 & 95.5 & 65.6 & \multirow{-2}{*}{36.2$\pm$2.6} \\
\midrule
\multicolumn{13}{l}{\textit{Annotation-free single-camera methods}} \\
\multirow{2}{*}{DriveVLA-W0~\citep{li2026drivevla}} & & 1 & 96.8 & 83.3 & 99.0 & 99.6 & 84.6 & 95.3 & 96.4 & 97.6 & 78.2 & \multirow{2}{*}{24.4} \\
 & & 2 & 76.8 & 64.3 & 79.9 & 98.3 & 89.2 & 75.0 & 46.8 & 95.8 & 53.1 & \\
\addlinespace[2pt]
\multirow{2}{*}{DriveLaW~\citep{xia2026drivelaw}} & & 1 & 97.3 & 89.1 & 99.2 & 99.6 & 84.3 & 97.1 & 96.2 & 97.8 & 67.6 & \multirow{2}{*}{30.6} \\
 & & 2 & 82.5 & 67.6 & 83.5 & 98.1 & 84.8 & 78.5 & 45.8 & 96.4 & 57.3 & \\
\addlinespace[2pt]
\multirow{2}{*}{EponaV2~\citep{xu2026eponav2}} & & 1 & 97.3 & 90.7 & 99.4 & 100 & 83.3 & 97.3 & 97.3 & 97.6 & 60.9 & \multirow{2}{*}{36.1} \\
 & & 2 & 83.6 & 78.0 & 88.0 & 98.9 & 86.0 & 80.3 & 50.1 & 96.1 & 52.0 & \\
\addlinespace[2pt]
\multirow{2}{*}{SUV~\citep{yuan2026suv}} & & 1 & 96.9 & 94.2 & 99.3 & 99.6 & 84.1 & 95.6 & 96.7 & 97.8 & 79.6 & \multirow{2}{*}{36.9} \\
 & & 2 & 82.7 & 74.2 & 85.9 & 98.4 & 86.0 & 78.9 & 47.2 & 95.9 & 69.1 & \\
\addlinespace[2pt]
\multirow{2}{*}{SimWAM~\citep{zhao2026simwam}} & & 1 & 98.0 & 92.0 & 99.7 & 99.6 & 83.8 & 96.2 & 97.3 & 97.8 & 71.6 & \multirow{2}{*}{\textbf{37.6}} \\
 & & 2 & 81.8 & 78.6 & 87.3 & 98.4 & 86.3 & 78.6 & 49.5 & 96.3 & 69.9 & \\

\addlinespace[2pt]
\rowcolor{baselinecolor} & & 1 & 97.6 & 93.1 & 99.4 & 99.6 & 83.5 & 97.3 & 97.5 & 97.6 & 81.1 & \\
\rowcolor{baselinecolor} \multirow{-2}{*}{\ours (DINOv2-B)} & \multirow{-2}{*}{} & 2 & 84.7 & 75.8 & 86.6 & 98.2 & 84.9 & 80.8 & 47.4 & 96.3 & 73.6 & \multirow{-2}{*}{37.4$\pm$0.3} \\

\addlinespace[2pt]
\rowcolor{baselinecolor} & & 1 & 98.1 & 92.5 & 99.7 & 99.8 & 83.4 & 97.1 & 97.5 & 97.8 & 80.5 & \\
\rowcolor{baselinecolor} \multirow{-2}{*}{\ours (V-JEPA 2.1-L)} & \multirow{-2}{*}{} & 2 & 84.4 & 76.4 & 85.4 & 98.6 & 85.6 & 80.0 & 47.3 & 96.8 & 72.0 & \multirow{-2}{*}{37.0$\pm$1.5} \\
\addlinespace[2pt]
\rowcolor{baselinecolor} & & 1 & 98.6 & 93.8 & 99.7 & 99.8 & 83.9 & 97.3 & 97.7 & 97.6 & 81.9 & \\
\rowcolor{baselinecolor} \multirow{-2}{*}{\oursplus (V-JEPA 2.1-L)} & \multirow{-2}{*}{} & 2 & 85.5 & 73.8 & 85.2 & 98.3 & 86.1 & 81.0 & 46.3 & 96.1 & 71.6 & \multirow{-2}{*}{36.0$\pm$0.2} \\

\bottomrule
\end{tabular}
\label{tab:navhard}
\end{table*}

\subsubsection{HUGSIM}
\label{sec:suppl:full:hugsim}

\autoref{tab:hugsim} reports all HUGSIM metrics and the HD-Score per difficulty level, and \autoref{tab:hugsim_aggregation} the HD-Score under the three aggregation rules of \autoref{sec:suppl:bench:hugsim}. The ranking of the prior methods is the same under all three rules, and so is the position of \ours: the differences between the rules are smaller than the variation between training seeds, and \ours stays above all prior methods, including WA-JEPA with four cameras and the methods trained with perception labels or planning scores, with \oursplus the highest. 

\begin{table*}[t]
\scriptsize
\centering
\setlength{\tabcolsep}{3pt}
\caption{\textbf{Zero-shot closed-loop evaluation on HUGSIM.} Metrics (in \%) on the 436 scenarios, and HD-Score per difficulty level (number of scenarios in parentheses). Cams: number of cameras. Gray rows: methods that use annotations or several cameras. \ours: mean $\pm$ sample std over three training seeds; \oursplus{}: single run. $^\ddagger$: WA-JEPA reproduced with its released checkpoint with 4 and 12 sampling steps. Best among the rows of \ours in bold.}
\resizebox{0.995\textwidth}{!}{%
\begin{tabular}{l c C{1.15cm} C{1.15cm} C{1.15cm} C{1.15cm} C{1.15cm} C{1.15cm} C{1.2cm} C{1.15cm} C{1.15cm} C{1.15cm} C{1.15cm}}
\toprule
\multirow{2}{*}{\Th{Method}} & \multirow{2}{*}{\Th{Cams}} & \multicolumn{7}{c}{All 436 scenarios} & \multicolumn{4}{c}{HD-Score by difficulty level} \\
\cmidrule(lr){3-9} \cmidrule(lr){10-13}
 & & NC & DAC & TTC & Comf. & PDMS & RC & HD-Score & \makecell{Easy\\(80)} & \makecell{Medium\\(157)} & \makecell{Hard\\(96)} & \makecell{Extreme\\(103)} \\
\midrule
\multicolumn{13}{l}{\textit{Methods that use annotations}} \\
\rowcolor{othercolor} VAD~\citep{Jiang_2023} & 4 & 41.2 & 90.3 & 28.0 & 95.3 & 28.3 & 30.1 & 13.9 & 42.0 & 8.5 & 7.7 & 6.3 \\
\rowcolor{othercolor} LTF~\citep{Chitta_2023} & 3 & 44.3 & 92.8 & 37.5 & 94.8 & 36.5 & 38.0 & 23.1 & 66.1 & 15.5 & 12.0 & 11.7 \\
\rowcolor{othercolor} UniAD~\citep{Hu_2023} & 4 & 65.6 & 93.2 & 51.6 & 66.3 & 49.4 & 43.8 & 31.2 & 64.0 & 37.2 & 21.0 & 6.3 \\
\rowcolor{othercolor} DrivoR~\citep{kirby2026driving} & 4 & 52.2 & 95.6 & 46.2 & 93.9 & 44.8 & 47.2 & 32.5 & 78.0 & 29.1 & 20.0 & 14.1 \\
\midrule
\multicolumn{13}{l}{\textit{Annotation-free methods with several cameras}} \\
\rowcolor{othercolor} WA-JEPA~\citep{wang2026wa} & 4 & 68.6 & 96.4 & 61.2 & 66.2 & 57.2 & 56.9 & 44.6 & 79.8 & 55.6 & 30.6 & 13.6 \\
\rowcolor{othercolor} WA-JEPA$^\ddagger$, 4 steps & 4 & 69.7 & 96.4 & 63.3 & 83.7 & 61.1 & 56.1 & 44.7 & 80.0 & 56.5 & 28.1 & 14.8 \\
\rowcolor{othercolor} WA-JEPA$^\ddagger$, 12 steps & 4 & 69.4 & 96.0 & 63.0 & 77.5 & 59.7 & 55.8 & 44.1 & 77.6 & 55.5 & 30.5 & 13.4 \\
\midrule
\multicolumn{13}{l}{\textit{Annotation-free single-camera methods}} \\
\rowcolor{baselinecolor} \ours (DINOv2-B) & 1 & 67.7$\pm$0.4 & \textbf{96.7$\pm$0.1} & 62.0$\pm$0.5 & \textbf{99.2$\pm$0.4} & 61.8$\pm$0.3 & 58.3$\pm$1.1 & 48.5$\pm$0.9 & \textbf{87.4$\pm$0.1} & 60.6$\pm$2.4 & 34.1$\pm$1.6 & 13.3$\pm$1.3 \\

\rowcolor{baselinecolor} \ours (V-JEPA 2.1-L) & 1 & 70.6$\pm$1.1 & 96.2$\pm$0.2 & 64.9$\pm$0.9 & 97.2$\pm$1.4 & 64.1$\pm$1.1 & 58.0$\pm$1.0 & 48.6$\pm$1.2 & 84.0$\pm$0.7 & 61.7$\pm$2.5 & 34.3$\pm$2.5 & 14.5$\pm$0.2 \\
\rowcolor{baselinecolor} \oursplus (V-JEPA 2.1-L) & 1 & \textbf{74.3} & 96.4 & \textbf{70.2} & 96.6 & \textbf{68.6} & \textbf{63.1} & \textbf{54.3} & 86.4 & \textbf{70.5} & \textbf{40.6} & \textbf{17.6} \\

\bottomrule
\end{tabular}}
\label{tab:hugsim}
\end{table*}

\begin{table*}[t]
\scriptsize
\centering
\setlength{\tabcolsep}{2pt}
\caption{\textbf{HUGSIM HD-Score (in \%) under three aggregation rules.} Primary: rule of the main paper; dataset-uniform: uniform over the four source datasets; scenario-uniform: uniform over all 436 scenarios. \ours: mean$\pm$std over three training seeds with the DINOv2-B and the V-JEPA 2.1-L encoders; \oursplus: single run (\autoref{sec:setup}). Prior results from~\citep{wang2026wa}; $^\ddagger$: WA-JEPA reproduced with 4 and 12 sampling steps. Cams: number of cameras. Gray columns: methods that use annotations or several cameras. Best in bold.}
\vspace{-5pt}
\resizebox{\ifdim\width>\dimexpr\textwidth-4pt\relax\dimexpr\textwidth-4pt\relax\else\width\fi}{!}{%
\begin{tabular}{l *{7}{>{\columncolor{othercolor}}C{1.12cm}} *{3}{C{1.95cm}}}
\toprule
 & \mbox{VAD} & \mbox{LTF} & \mbox{UniAD} & \mbox{DrivoR} & \mbox{WA-JEPA} & \mbox{WA-JEPA$^\ddagger$} & \mbox{WA-JEPA$^\ddagger$} & \ours & \ours & \oursplus \\
 & & & & & & 4 steps & 12 steps & DINOv2-B & V-JEPA & \\
Cams & 4 & 3 & 4 & 4 & 4 & 4 & 4 & 1 & 1 & 1 \\
\midrule
Primary & 13.9 & 23.1 & 31.2 & 32.5 & 44.6 & 44.7 & 44.1 & 48.5$\pm$0.9 & 48.6$\pm$1.2 & \textbf{54.3} \\
Dataset-uniform & 13.0 & 23.0 & 30.9 & 32.5 & 44.8 & 44.8 & 44.2 & 48.8$\pm$1.0 & 48.8$\pm$1.2 & \textbf{54.6} \\
Scenario-uniform & 12.7 & 22.4 & 30.8 & 31.9 & 44.6 & 44.6 & 44.0 & 48.2$\pm$1.0 & 48.4$\pm$1.2 & \textbf{54.2} \\
\bottomrule
\end{tabular}}
\label{tab:hugsim_aggregation}
\end{table*}

\subsubsection{AlpaSim}
\label{sec:suppl:full:alpasim}

\autoref{tab:alpasim} reports all AlpaSim metrics on the nuPlan track (left) and the Physical AI track (right). On the nuPlan track, \ours with V-JEPA 2.1-L has the lowest collision and off-road rates and the most kilometers per at-fault incident. On the Physical AI track, its collision rate is similar to or lower than that of Alpamayo and TransFuser-K1, and its corridor exits are far fewer; its lower distance per incident stems mainly from lower progress, i.e., more conservative driving.

\begin{table*}[t]
\scriptsize
\centering
\setlength{\tabcolsep}{1.2pt}
\caption{\textbf{Closed-loop evaluation on AlpaSim.} Left: nuPlan track (1,485 navtest scenes, nonlinear MPC controller); right: Physical AI (PAI) track (441 scenes, linear MPC controller). Scene score, kilometers per at-fault incident (km / infr.), percentage of rollouts ending in an at-fault collision, off-road, or lateral corridor exit, progress, and pass rate (\%). Cams: number of input cameras. Gray rows: prior methods; $^\S$: from py123d\_garage~\citep{dauner2026123d}, with a different AlpaSim version and controller (SimScale baselines read the driving command; mean $\pm$ std over three training seeds where given); $^\ddagger$: reproduced with the released checkpoint under our protocol. \ours: mean $\pm$ sample std over three training seeds; \oursplus{}: single run, trained on PhysicalAI-AV, with its native front camera on the PAI track while the other models see the camera synthesized from the PAI rig. Best among our rows in bold. `--' denotes a value that is not available.}
\vspace{-6pt}
\resizebox{\ifdim\width>\textwidth\textwidth\else\width\fi}{!}{%
\begin{tabular}{l c C{1.22cm} C{1.22cm} C{1.22cm} C{1.22cm} C{1.22cm} C{1.22cm} C{1.22cm} C{1.22cm} C{1.22cm} C{1.22cm} C{1.22cm} C{1.22cm} C{1.22cm} C{1.22cm}}
\toprule
\multirow{2}{*}{\Th{Method}} & \multirow{2}{*}{Cams} & \multicolumn{7}{c}{nuPlan track} & \multicolumn{7}{c}{Physical AI track} \\
\cmidrule(lr){3-9}\cmidrule(lr){10-16}
 & & \makecell{Scene\\score $\uparrow$} & \makecell{km /\\infr. $\uparrow$} & \makecell{Coll.\\$\downarrow$} & \makecell{Off-road\\$\downarrow$} & \makecell{Corridor\\$\downarrow$} & \makecell{Progress\\$\uparrow$} & \makecell{Pass\\$\uparrow$} & \makecell{Scene\\score $\uparrow$} & \makecell{km /\\infr. $\uparrow$} & \makecell{Coll.\\$\downarrow$} & \makecell{Off-road\\$\downarrow$} & \makecell{Corridor\\$\downarrow$} & \makecell{Progress\\$\uparrow$} & \makecell{Pass\\$\uparrow$} \\
\midrule
\rowcolor{othercolor} SimScale LTF$^\S$ & -- & 86.3 & 0.32 & 1.4 & 5.7 & 3.4 & 82.6 & -- & -- & -- & -- & -- & -- & -- & -- \\
\rowcolor{othercolor} SimScale GTRS-Dense$^\S$ & -- & 88.5 & 0.35 & 0.9 & 3.7 & 2.5 & 82.9 & -- & 52.9$^\ddagger$ & 0.66$^\ddagger$ & -- & -- & -- & -- & -- \\
\rowcolor{othercolor} SimScale DiffusionDrive$^\S$ & -- & 83.4 & 0.25 & 0.7 & 7.7 & 4.9 & 81.2 & -- & -- & -- & -- & -- & -- & -- & -- \\
\rowcolor{othercolor} Alpamayo 1$^\S$ & 4 & -- & -- & -- & -- & -- & -- & -- & 56.0$\pm$1.0 & 0.96$\pm$0.05 & 5.4 & 10.3 & 24.3 & 75.3 & -- \\
\rowcolor{othercolor} Alpamayo 1.5$^\S$ & 4 & -- & -- & -- & -- & -- & -- & -- & 55.3$\pm$0.7 & 0.94$\pm$0.06 & 5.2 & 11.3 & 25.4 & 76.3 & -- \\
\rowcolor{othercolor} TransFuser-K1$^\S$ & 1 & 89.6$\pm$0.3 & 0.63 & 0.4 & 3.8 & 1.0 & 79.3 & -- & 64.2$\pm$0.4 & 1.28 & 7.3 & 6.3 & 15.2 & 79.3 & -- \\
\rowcolor{othercolor} LTF$^\ddagger$ & 3 & 88.4 & 0.43 & 1.0 & 5.7 & 1.4 & 89.3 & -- & 38.8 & 0.41 & 10.2 & 10.9 & 17.2 & 50.4 & -- \\
\rowcolor{othercolor} DiffusionDrive$^\ddagger$ & 3 & 87.8 & 0.43 & 0.7 & 6.0 & 1.7 & 88.8 & -- & 40.3 & 0.49 & 7.0 & 8.6 & 10.0 & 44.6 & -- \\
\rowcolor{othercolor} DrivoR$^\ddagger$ & 4 & 91.0 & 0.63 & 1.2 & 3.5 & 1.8 & 90.9 & -- & 50.4 & 0.68 & 8.4 & 4.8 & 7.9 & 53.2 & -- \\
\rowcolor{othercolor} WA-JEPA$^\ddagger$ & 4 & 89.7 & 0.50 & 0.47 & 5.02 & 3.86 & 91.3 & 90.0 & 34.4 & 0.31 & 9.30 & 19.05 & 29.25 & 53.3 & 42.9 \\
\midrule
\rowcolor{baselinecolor} \ours (DINOv2-B) & 1 & 92.7$\pm$0.3 & 0.56$\pm$0.02 & 0.43$\pm$0.10 & 4.23$\pm$0.20 & \textbf{0.29$\pm$0.14} & 87.0$\pm$0.7 & 94.4$\pm$0.1 & 47.8$\pm$1.8 & 0.67$\pm$0.04 & 6.05$\pm$0.13 & \textbf{8.01$\pm$1.02} & 9.68$\pm$2.77 & 49.3$\pm$0.6 & 76.3$\pm$3.9 \\
\rowcolor{baselinecolor} \ours (V-JEPA 2.1-L) & 1 & 94.4$\pm$0.2 & \textbf{0.85$\pm$0.11} & \textbf{0.23$\pm$0.10} & \textbf{2.96$\pm$0.33} & 1.04$\pm$0.21 & \textbf{89.3$\pm$0.9} & \textbf{95.2$\pm$0.5} & 52.4$\pm$1.0 & 0.62$\pm$0.05 & \textbf{4.91$\pm$2.32} & 10.88$\pm$1.48 & \textbf{7.41$\pm$0.94} & 53.2$\pm$0.2 & \textbf{76.8$\pm$1.6} \\
\rowcolor{baselinecolor} \oursplus (V-JEPA 2.1-L) & 1 & \textbf{94.5} & 0.71 & 0.34 & 3.32 & 0.47 & 88.2 & \textbf{95.2} & \textbf{61.8} & \textbf{0.71} & 5.22 & 15.87 & 9.07 & \textbf{70.2} & 70.3 \\
\bottomrule
\end{tabular}}
\label{tab:alpasim}
\vspace{-8pt}
\end{table*}

\subsubsection{Odyssey}
\label{sec:suppl:full:odyssey}

\autoref{tab:odyssey} reports all Odyssey metrics, with and without the SD route. The upper block contains the methods that receive the SD route, together with a route-conditioned \oursplus.

\parag{Preliminary route-conditioned model.}
Odyssey~\citep{kim2026odyssey} argues that directional commands are ambiguous on long routes, as a command such as ``turn right'' can match several maneuvers, and shows that providing the SD route improves route compliance and RouteDS for all evaluated planners. As a preliminary step in this direction, we post-train \oursplus to use the SD route. The route enters as three target points $40$, $60$, and $80$\,m ahead, through a zero-initialized adaLN branch, so that post-training starts from the model without route. Each target point is dropped independently with probability $0.75$, and the driving command is zeroed on half of the samples that keep a route, so that the model does not rely on the command alone. Post-training lasts $10$k steps on the training mixture of \oursplus, with target points computed from the logged paths. At evaluation, the model receives the SD route and the driving command.

\parag{Results.}
With the route, \oursplus reaches a RouteDS of $50.1$ with both non-reactive and reactive traffic, the highest among route-conditioned methods. The route improves \oursplus by $10.3$ and $8.0$ RouteDS points and raises its SD-route compliance from $67$--$73$ to $89$--$90$, so the model uses the route. As reported in~\citep{kim2026odyssey} for most planners, the pre-lane-change accuracy decreases slightly with the route. A more thorough study of route conditioning for \ours is left to future work.

\begin{table*}[t]
\scriptsize
\centering
\setlength{\tabcolsep}{2pt}
\caption{\textbf{Closed-loop evaluation on Odyssey.} RouteDS, SD-route compliance (SDC), pre-lane-change accuracy and score (PLCA, PLCS), efficiency (Eff.), and comfort (Comf.) with non-reactive and reactive traffic. Upper block: methods that receive the SD route; lower block: driving command only. Eff. has no preferred direction (100: speed of the surrounding traffic) and is not bolded. Gray rows: results of prior methods from~\citep{kim2026odyssey}; $^\S$: TransFuser-K1 from py123d\_garage~\citep{dauner2026123d} (mean over three training seeds, $\pm$: standard deviation over the seeds); $^\ddagger$: WA-JEPA reproduced with its released checkpoint (four cameras). \ours: mean $\pm$ sample std over three training seeds; \oursplus{}: single run, and in the upper block post-trained with the SD route as an additional input next to the driving command.}
\vspace{-5pt}
\begin{tabular}{l *{6}{C{0.95cm}} *{6}{C{0.95cm}}}
\toprule
\multirow{2}{*}{\Th{Method}} & \multicolumn{6}{c}{Non-reactive} & \multicolumn{6}{c}{Reactive} \\
\cmidrule(lr){2-7} \cmidrule(lr){8-13}
 & RouteDS & SDC & PLCA & PLCS & Eff. & Comf. & RouteDS & SDC & PLCA & PLCS & Eff. & Comf. \\
\midrule
\multicolumn{13}{l}{\textit{With SD route}} \\
\rowcolor{othercolor} LTF~\citep{Chitta_2023} & 20.1 & 95.0 & 57.1 & 56.1 & 68.2 & 96.0 & 23.0 & 93.0 & 53.6 & 52.6 & 78.0 & 93.0 \\
\rowcolor{othercolor} DiffusionDrive~\citep{Liao_2025} & 35.9 & 100.0 & 82.0 & 80.5 & 63.4 & 99.0 & 41.0 & 100.0 & 81.2 & 80.2 & 71.5 & 99.0 \\
\rowcolor{othercolor} DrivoR~\citep{kirby2026driving} & 36.5 & 90.0 & 72.8 & 66.0 & 84.5 & 60.0 & 41.4 & 89.0 & 71.8 & 66.0 & 107.4 & 64.0 \\
\rowcolor{othercolor} SafeDrive~\citep{Kim_2026_CVPR} & 44.4 & 82.0 & 75.0 & 69.8 & 68.3 & 44.0 & 48.9 & 79.0 & 73.8 & 69.5 & 81.3 & 49.0 \\
\rowcolor{othercolor} ReCogDrive~\citep{xiong2026recogdrive} & 21.5 & 83.0 & 74.4 & 55.8 & 59.3 & 98.0 & 26.3 & 84.0 & 75.6 & 56.7 & 75.5 & 98.0 \\
\rowcolor{othercolor} TransFuser-K1$^\S$ & 43.3$\pm$3.5 & 87.0 & 83.7 & 67.5 & 78.0 & 67.0 & 43.3$\pm$3.6 & 86.0 & 84.3 & 67.8 & 87.4 & 71.0 \\
\rowcolor{baselinecolor} \oursplus (V-JEPA 2.1-L) & \textbf{50.1} & 89.0 & 76.4 & 70.6 & 79.1 & \textbf{100.0} & \textbf{50.1} & 90.0 & 76.8 & 70.1 & 88.0 & \textbf{100.0} \\
\midrule
\multicolumn{13}{l}{\textit{Without SD route}} \\
\rowcolor{othercolor} LTF~\citep{Chitta_2023} & 16.2 & 51.0 & 66.0 & 50.3 & 63.9 & 100.0 & 16.3 & 54.0 & 63.5 & 49.1 & 76.1 & 99.0 \\
\rowcolor{othercolor} DiffusionDrive~\citep{Liao_2025} & 25.6 & 59.0 & 78.8 & 63.7 & 61.4 & 100.0 & 24.2 & 59.0 & 77.0 & 63.1 & 75.7 & 100.0 \\
\rowcolor{othercolor} DrivoR~\citep{kirby2026driving} & 20.6 & 50.0 & 75.5 & 62.8 & 104.7 & 44.0 & 25.5 & 53.0 & 76.6 & 62.8 & 133.4 & 47.0 \\
\rowcolor{othercolor} SafeDrive~\citep{Kim_2026_CVPR} & 27.5 & 41.0 & 79.3 & 63.7 & 69.4 & 47.0 & 30.4 & 45.0 & 78.8 & 62.8 & 86.3 & 40.0 \\
\rowcolor{othercolor} ReCogDrive~\citep{xiong2026recogdrive} & 15.4 & 71.0 & 75.7 & 59.0 & 76.9 & 100.0 & 20.3 & 62.0 & 77.1 & 58.7 & 93.7 & 99.0 \\
\rowcolor{othercolor} WA-JEPA$^\ddagger$ & 30.9 & 52.0 & 77.0 & 66.3 & 89.5 & 100.0 & 35.6 & 52.0 & 77.7 & 67.7 & 98.1 & 100.0 \\
\rowcolor{baselinecolor} \ours (DINOv2-B) & 36.2$\pm$2.7 & \textbf{72.3$\pm$4.0} & 76.9$\pm$2.2 & 68.4$\pm$0.9 & 77.0$\pm$1.3 & \textbf{100.0} & 40.0$\pm$1.8 & \textbf{76.0$\pm$2.0} & 76.9$\pm$1.6 & 69.3$\pm$2.3 & 85.3$\pm$1.5 & \textbf{100.0} \\

\rowcolor{baselinecolor} \ours (V-JEPA 2.1-L) & 38.9$\pm$1.4 & 69.7$\pm$4.2 & 79.7$\pm$1.9 & \textbf{70.9$\pm$2.6} & 78.8$\pm$2.5 & 98.0$\pm$2.0 & 40.7$\pm$2.8 & 71.3$\pm$5.5 & 77.4$\pm$1.7 & 67.9$\pm$1.4 & 88.8$\pm$3.4 & \textbf{100.0} \\
\rowcolor{baselinecolor} \oursplus (V-JEPA 2.1-L) & \textbf{39.8} & 67.0 & \textbf{81.0} & 70.6 & 76.5 & \textbf{100.0} & \textbf{42.1} & 73.0 & \textbf{79.6} & \textbf{72.7} & 88.0 & \textbf{100.0} \\

\bottomrule
\end{tabular}
\label{tab:odyssey}
\vspace{-8pt}
\end{table*}

\mbox{}\newpage\mbox{}\newpage 

\section{Additional Details}
\label{sec:suppl:setup}

In \autoref{sec:suppl:bench}, we describe the protocols and the metrics of the benchmarks; in \autoref{sec:suppl:impl}, the implementation details of \ours and \oursplus; and in \autoref{sec:suppl:lf}, the relation of \ours to Latent-Foresight.

\subsection{Benchmarks and Metrics}
\label{sec:suppl:bench}

This subsection describes the protocol and the metrics of each benchmark: NAVSIM, HUGSIM, the nuPlan and the Physical AI tracks of AlpaSim, and Odyssey. 

\parag{NAVSIM.}
The PDMS (v1) is the product of the penalty terms no at-fault collision (NC) and drivable area compliance (DAC) with a weighted average of ego progress (EP), time-to-collision (TTC), and comfort (C). The EPDMS (v2) adds the driving direction compliance (DDC) and traffic light compliance (TLC) as penalty terms, and replaces comfort by the lane keeping (LK), history comfort (HC), and extended comfort (EC) terms of the weighted average. On navhard, the EPDMS is computed in two stages, on the real scenes and on synthetic follow-up scenes, and the two are combined.

\parag{HUGSIM.}
\label{sec:suppl:bench:hugsim}
The 436 HUGSIM~\citep{zhou2025hugsim} scenarios span four source datasets (nuScenes, KITTI-360, Waymo, and PandaSet) and four difficulty levels, with 80, 157, 96, and 103 scenarios for the levels Easy, Medium, Hard, and Extreme. All methods are evaluated on the same scenarios with the same ground-truth driving commands, aggregation procedure, controller, and evaluator, while each method keeps its native sensor configuration. The results of the prior methods are taken from~\citep{wang2026wa}, who rescore them with a fixed HUGSIM code snapshot. The scores published for DrivoR~\citep{kirby2026driving} were obtained on an earlier HUGSIM release with 345 scenarios and are therefore not comparable to the ones reported here. 
\spyros{WA-JEPA, reproduced with its released checkpoint (with $4$ and $12$ flow-matching sampling steps), and \ours are evaluated with HUGSIM\_garage~\citep{valeoai2026hugsimgarage}, a public fork of HUGSIM, in its mode that reproduces the release on which the DrivoR results were obtained: upstream commit 62c690d with the heading fix of PR~\#57}.

WA-JEPA uses its four cameras and \ours uses the front camera only. Where several evaluations of a model exist, the one with the lowest HD-Score is reported. \ours is evaluated zero-shot: no data of the four source datasets is used for its training.
The HD-Score combines NC, DAC, TTC, C, and the route completion (RC) in the same way as the PDMS. Within each difficulty level, scenarios are averaged uniformly within each source dataset, and then over the four datasets. The overall HD-Score weights the four difficulty levels by their number of scenarios, and is the one reported in the main paper. As alternatives, we also report a uniform average over the four datasets and a uniform average over all 436 scenarios.

\begin{table*}[t]
\scriptsize
\centering
\setlength{\tabcolsep}{6pt}
\renewcommand{\arraystretch}{1.2}
\caption{\textbf{Latent-Foresight vs.\ \ours.} Shared design and main differences; additions of \ours in bold.}
\begin{tabularx}{\textwidth}{l >{\centering\arraybackslash}X >{\centering\arraybackslash}X}
\toprule
 & \textbf{Latent-Foresight}~\citep{karypidis2026latent} & \textbf{\ours} \\
\midrule
\textit{Shared} & \multicolumn{2}{c}{Jointly learned latent space on top of a frozen VFM} \\
\midrule
\multicolumn{3}{l}{\textit{Different}} \\
\quad Objective & Scene forecasting & Scene forecasting + \textbf{ego actions (world-action model)} \\
\quad Streams & Single stream: scene latents & \textbf{Dual stream}: scene latents + \textbf{ego actions} \\
\quad What shapes the latent space & Forecasting + reconstruction & Forecasting + \textbf{actions} + reconstruction \\
\quad End task & VFM feature forecasting & Open- and closed-loop \textbf{driving} \\
\bottomrule
\end{tabularx}
\label{tab:lf_vs_ours}
\end{table*}

\parag{AlpaSim, nuPlan track.}
\label{sec:suppl:bench:alpasim}
For closed-loop evaluation, we use the nuPlan track of AlpaSim~\citep{alpasim_2025}, in which the logged navtest scenes of nuPlan~\citep{Karnchanachari2024ICRA} are reconstructed with 3D Gaussian splatting (MTGS~\citep{li2025mtgs}) and rendered from the vehicle cameras, so that the policy sees the same camera rig as in NAVSIM. Each of the 1,485 scenes is a short episode of about 5.5 seconds: the ego vehicle follows the logged motion for the first 0.5 seconds, then the policy is queried at 2 Hz for ten decisions, and a nonlinear MPC controller tracks its planned trajectory. The other agents replay their logged motion and do not react, and there is one rollout per scene. A rollout scores 0 if it ends with an at-fault collision (Coll.), leaves the road (Off-road), or deviates laterally from the human path by 4 meters or more (Corridor). Otherwise, it scores the progress along the human path divided by 80\%, capped at 1. The scene score is the mean over scenes. We additionally report the percentage of rollouts that end in each failure type, the mean progress (Progress), the share of rollouts without failure (Pass), and the distance driven per at-fault incident (km\,/\,infr.). AlpaSim (e2e\_challenge, commit 2023534 with the lateral corridor-exit fix of commit 1b024f0) is run with Alpasim\_garage~\citep{valeoai2026alpasimgarage}. WA-JEPA is reproduced with its released checkpoint (four cameras, four sampling steps). The results marked $^\S$ are taken from py123d\_garage~\citep{dauner2026123d}, which uses a different AlpaSim version and controller and reports the mean over three training seeds; TransFuser-K1 receives target points, and the SimScale baselines the driving command.

\parag{AlpaSim, Physical AI track.}
The 441 scenes of this track come from PhysicalAI-AV~\citep{nvidia_physical_ai_av_2025}, and the trajectory is tracked by a linear MPC controller instead of the nonlinear one. The scene score and the other metrics are the same as on the nuPlan track. 
The models trained on NAVSIM only receive cameras synthesized from the PhysicalAI-AV rig to match their NAVSIM input (the front camera for \ours, four cameras for WA-JEPA), while \oursplus, trained on PhysicalAI-AV, receives the native front camera.

\parag{Odyssey.}
\label{sec:suppl:bench:odyssey}
Odyssey~\citep{kim2026odyssey} contains 100 nuPlan scenes reconstructed from 100-second driving logs using Gaussian splatting and a diffusion-based image restorer, with rollouts of up to 200\,s. Each scene is run with non-reactive (log-replay) and reactive (IDM) traffic. The results of prior methods are taken from~\citep{kim2026odyssey} and were obtained on NVIDIA B200 GPUs with a TensorRT image restorer; \ours and WA-JEPA are evaluated with the released code on a different GPU type, without TensorRT. Unless otherwise stated, our models receive only the driving command.
The main score is the route-driving score $\mathrm{RouteDS} = 100\cdot \mathrm{RC}\cdot P_\textit{SD}\cdot P_\textit{col}\cdot P_\textit{off}\cdot P_\textit{TL}\cdot P_\textit{PLC}$, averaged over the 100 scenes. RC is the fraction of the SD route completed; $P_\textit{SD}$ is $0$ if the episode ends by leaving the route (by more than 30\,m) and $1$ otherwise; $P_\textit{col}$ multiplies a factor of $0.5$ per at-fault collision with a pedestrian and $0.6$ per at-fault collision with a vehicle or bicycle; $P_\textit{off}$ is one minus the share of the distance driven off the drivable area or against the traffic direction; $P_\textit{TL}$ multiplies $0.7$ per designated intersection entered against a red light; and $P_\textit{PLC}$ multiplies $0.7$ per failed and $0.9$ per late pre-lane-change evaluation. We also report the SD-route compliance (SDC, the mean of $P_\textit{SD}$), the pre-lane-change accuracy and score (PLCA, PLCS: the credit of the evaluation stop lines, $1$ per clean pass and $0.5$ per late one, over the stop lines reached and over all stop lines on the routes, respectively), the efficiency (Eff., the median speed relative to the surrounding traffic, in \%), and the comfort (Comf., the share of episodes within every comfort limit).

\subsection{Implementation Details}
\label{sec:suppl:impl}

\parag{\ours.}
By default, we use DINOv2-Reg with ViT-B/14 as the visual encoder, with features extracted from $L=4$ intermediate layers (2, 5, 8, and 11) and concatenated to form a $D_f = 3072$-dimensional representation per token. The front-camera frames are resized to $224 \times 448$, which gives a grid of $H \times W = 16 \times 32$ tokens, and the features are standardized per channel with precomputed statistics. With V-JEPA 2.1-L, we extract features from $L=4$ intermediate layers (5, 11, 17, and 23), giving $D_f = 4096$, from frames resized to $256 \times 512$, which gives a grid of $16 \times 32$ tokens. Its two-frame tubelets produce one feature step per two frames (1\,Hz), so the model uses $N_c = 2$ context and $N_p = 4$ future steps for the same $2$\,s context and $4$\,s horizon, and each action token concatenates the two $0.5$\,s actions of its step. The autoencoder $\mathcal{E}_\phi, \mathcal{D}_\psi$ has two transformer blocks per side with a hidden dimension of $1536$, $6$ attention heads, and spatial Rotary Position Embeddings (RoPE), and a bottleneck dimension of $C = 256$. As in~\citep{karypidis2025dinoforesight, karypidis2026latent}, the predictor has $12$ blocks of width $1152$ and $8$ attention heads. Each block applies bidirectional temporal attention across frames (context and future tokens attend to each other), spatial attention within a frame, and a SwiGLU feed-forward layer, with RMSNorm, QK-normalization per head, and spatiotemporal RoPE. 

The predictor is conditioned on the noise level $t$ and on the ego status via adaLN-zero. The actions are normalized with the mean and standard deviation of the future actions of navtrain, and projected by two-layer MLPs with a hidden dimension of $512$. In total, \ours has approximately $0.4$B trainable parameters, excluding the frozen visual encoder. The model uses $N_c = 4$ context frames and predicts $N_p = 8$ future frames and actions at intervals of $0.5\,\mathrm{s}$  (with DINOv2-B), which covers the $4\,\mathrm{s}$ planning horizon in a single pass. We sample $t$ with $\text{logit}(t) \sim \mathcal{N}(-2, 1.5^2)$, clip $1 - t$ to a minimum of $0.05$ in the velocity targets, and use a past-action dropout probability of $p = 0.5$. The model is trained for $20$ epochs on navtrain, i.e., $26{,}600$ optimizer steps, on 4 nodes (16 GPUs) with AdamW~\citep{loshchilov2018decoupled} ($\beta = (0.9, 0.95)$, weight decay $0.2$), an effective batch size of $64$, a peak learning rate of $6.4 \times 10^{-4}$ with a cosine schedule and a linear warmup over the first $10\%$ of the steps, gradient clipping at $1.0$, a dropout of $0.1$ in the predictor, and bfloat16 mixed precision. At inference, a single forward step is used.

\parag{Configurations.}
The main results for \ours\ (\autoref{tab:navsim} and \autoref{tab:closed_loop}) use the configuration above, averaged over three training seeds. The ablations of \autoref{tab:ablation_repr}--\autoref{tab:ablation_mask} and \autoref{tab:supp_latent_probes}--\autoref{tab:ablation_dim}
use single runs of an earlier version of this configuration, before final adjustments of the training setup; within each table, all variants share the same configuration, so the comparisons are controlled.

\parag{\oursplus.}
\oursplus is trained jointly on navtrain and on a random 25\% subset of the clips of PhysicalAI-AV~\citep{nvidia_physical_ai_av_2025} (excluding the clips of the AlpaSim Physical AI validation scenes), with the V-JEPA 2.1-L encoder. The samples of a batch are drawn from PhysicalAI-AV and NAVSIM with a ratio of 25/75, and training lasts 60k steps at the same batch size of 64 on 8 nodes (32 GPUs), which corresponds to 15k steps of PhysicalAI-AV samples and 45k steps of NAVSIM samples, i.e., about 34 epochs of navtrain. The PhysicalAI-AV windows use the same frame spacing of $0.5\,\mathrm{s}$ as NAVSIM, the actions are normalized with the navtrain statistics, and the validation split remains NAVSIM.

\parag{Driving-adapted encoder.}
For the driving-adapted encoder of \autoref{tab:ablation_backbone} ($\dagger$), we use the encoder of the released WA-JEPA~\citep{wang2026wa} checkpoint. Although the paper describes it as V-JEPA~2, the released code and checkpoint use V-JEPA~2.1-L, so the comparison in \autoref{tab:ablation_backbone} isolates driving adaptation at a fixed backbone. WA-JEPA adapts it with four cameras at $256 \times 512$, whereas \ours uses the front camera only.

\subsection{Relation to Latent-Foresight}
\label{sec:suppl:lf}

\ours builds on Latent-Foresight~\citep{karypidis2026latent}, a latent world model that forecasts frozen VFM features in a space learned jointly with its predictor (\autoref{tab:lf_vs_ours}). \ours turns foresight into action. It adds an ego-action stream, generated together with the future scene, and lets the action loss reach the tokenizer, so that the latent space is learned not only to predict the scene but to act in it. The resulting model plans in a single forward pass and achieves strong closed-loop driving performance, showing that a latent world model on frozen, general-purpose features can serve directly as a policy. This opens the way to world-action models that inherit the progress of VFMs without adapting them, and that learn from driving demonstrations alone.

\section{Limitations}
\label{sec:suppl:limitations}

\ours is deliberately minimal: one front camera, a driving command, and imitation learning without annotations. This leaves clear headroom. Its strong closed-loop results with a single camera suggest further gains from multi-camera input, which would also widen its limited field of view, and the preliminary route-conditioned model (\autoref{sec:suppl:full:odyssey}) already improves long-route driving. Trained by imitation only, \ours remains behind methods with planning-score supervision on navhard; closed-loop fine-tuning and such supervision are complementary to its learned latent space. Finally, \ours is generative, yet all main results use a single sample: selecting the best of ten samples with the PDMS reaches $93.72$ PDMS, against $91.26$ for one sample (\autoref{sec:suppl:steps}). This oracle is an upper bound, but a learned scorer~\cite{kirby2026driving} that ranks the sampled futures could turn part of this diversity into better plans.

\end{document}